\documentclass[twoside,11pt]{article}

\usepackage[preprint]{jmlr2e}

\usepackage{amsmath,amsfonts}
\usepackage{mathrsfs}
\usepackage[title]{appendix}
\usepackage{xcolor}
\usepackage{textcomp}
\usepackage{manyfoot}
\usepackage{booktabs}
\usepackage{algorithm}
\usepackage{algorithmicx}
\usepackage{algpseudocode}
\usepackage{listings}
\usepackage{siunitx}
\usepackage{longtable,tabularx}
\usepackage{comment}
\usepackage{upgreek}
\usepackage{kotex}
\usepackage{multirow}
\usepackage{makecell}
\usepackage{setspace}
\usepackage{mathtools}
\usepackage{float}
\usepackage{enumitem}
\usepackage{subcaption}
\usepackage{xparse}
\usepackage{adjustbox}
\usepackage{rotating}
\usepackage{lastpage}
\usepackage{tikz}
\usepackage{pdflscape}
\usetikzlibrary{arrows.meta,calc,fit,backgrounds}

\usepackage{cleveref}

\makeatletter
\@rot@twosidefalse
\def\rot@LR{0}
\makeatother

\makeatletter
\let\c@theorem\relax
\let\c@corollary\relax
\let\c@proposition\relax
\let\c@lemma\relax
\let\c@assumption\relax
\let\c@example\relax
\let\c@remark\relax
\let\c@definition\relax
\makeatother

\newtheorem{theorem}{Theorem}%
\newtheorem{corollary}{Corollary}%
\newtheorem{proposition}{Proposition}%
\newtheorem{lemma}{Lemma}
\newtheorem{assumption}{Assumption}
\newtheorem{example}{Example}%
\newtheorem{remark}{Remark}%
\newtheorem{definition}{Definition}%

\newcommand{\bs}[1]{\boldsymbol{#1}}

\NewDocumentCommand{\interior}{o m}{\operatorname{int} \IfValueT{#1}{_{#1}}\left(#2\right)}
\NewDocumentCommand{\closure}{o m}{\operatorname{cl} \IfValueT{#1}{_{#1}}\left(#2\right)}
\NewDocumentCommand{\res}{o m m g}{\mathrm{Res}^{#1}_{#2,#3} \IfValueT{#4}{\left(#4\right)}}
\NewDocumentCommand{\aff}{m}{\operatorname{aff} \IfValueT{#1}\left(#1\right)}
\NewDocumentCommand{\relint}{m}{\operatorname{relint} \IfValueT{#1}\left(#1\right)}
\jmlrheading{0}{2026}{1-\pageref{LastPage}}{}{}{}{Juho Bae and Navid Azizan}
\ShortHeadings{Hard Constraints and Neural Network Expressivity}{Bae and Azizan}
\firstpageno{1}

\begin{document}

\title{
When Does Constraint Enforcement Preserve Expressivity?
%Hard Constraints and Expressivity in Neural Networks
%Constraint Enforcement and Expressivity in Neural Networks
%Hard Constraints and Neural Network Expressivity
%Constraining and Expressivity in Neural Networks
%Hard-Constraining and Expressivity in Neural Networks
% On the Expressivity of Neural Networks under Hard Constraints
% On the Operators for Hard-Constraining Neural Networks
}

\author{\name Juho Bae \email juhobae@mit.edu
    \AND
    \name Navid Azizan \email azizan@mit.edu\\
%    \addr Laboratory for Information and Decision Systems (LIDS)\\
    Massachusetts Institute of Technology\\
%    Cambridge, MA, 02139, USA
}

\maketitle

\begin{abstract}%   <- trailing '%' for backward compatibility of .sty file
    Many approaches for constraining the output of neural networks rely on a modular design in which a raw neural network backbone provides approximation power and a correction layer enforces constraints. Existing methods employ this design to handle a wide range of constraints, from affine and quadratic to linear matrix inequalities and general nonlinear constraints. While some architectures implement the correction in closed form, others handle it through iterative updates that progressively reduce constraint violations, particularly when a single-step correction is computationally difficult. We develop a unified theory of correction operators between function spaces to characterize when correction-based architectures preserve expressivity and when they fail to do so. We prove that corrected networks inherit universal approximation of feasible targets from the raw class under verifiable conditions on the correction operator or the geometry of the feasible set. For iterative corrections, we establish universal approximation guarantees at arbitrary iteration count and identify conditions under which approximation-error bounds for the raw class transfer to the corrected class with an iteration-independent factor. Consequently, one can choose a sufficient backbone approximation accuracy according to the desired overall approximation accuracy, independently of the iteration count. Applying the theory to a broad range of existing architectures yields previously unavailable universal approximation guarantees and recovers established ones. Furthermore, we establish a fundamental limitation of the modular design principle. This limitation applies to prescribed Lipschitz bounds, monotonicity, convexity, and certain ODE/PDE solution classes. Any correction that relies only on the raw function's local behavior and enforces feasibility on the entire space of continuous functions must map every raw function to the same feasible function.
\end{abstract}

% \begin{keywords}
% \end{keywords}

%
\section{Introduction}\label{sec:intro}
%
% Intro
Neural networks are increasingly used to model physical systems and approximate solutions to constrained decision-making problems. In these settings, predictive accuracy alone is insufficient, but predictions must also satisfy physical laws, feasibility/safety conditions, or other prescribed requirements. Penalizing constraint violations during training can encourage compliance, but does not by itself guarantee satisfaction on different inputs. This motivates \emph{hard-constrained} neural architectures, which enforce constraints by construction rather than relying solely on the training objective. A key challenge is to obtain these guarantees while retaining the expressive power to approximate the feasible functions of interest.

A common approach is to augment an otherwise unconstrained neural network with a correction layer (also referred to as ``projection layer'' or ``repair layer'') that modifies its outputs to satisfy the constraints. These constructions embody a modular design principle: \emph{the raw network provides approximation power, while the correction is responsible for constraint enforcement.} This separation allows a general-purpose backbone to be coupled with a constraint-specific module, without redesigning the backbone itself for each constraint. However, the expressive power of the raw network does not automatically carry over to the corrected model. The validity of this division of responsibility is therefore a question in its own right: \emph{when can approximation and constraint enforcement be delegated to separate modules without sacrificing the ability to approximate feasible targets?}

\begin{figure}[t]
\centering
\begingroup%
\linespread{1}\selectfont%
\makeatletter%
\newcommand{\CLref}[2]{\@ifundefined{r@#1}{#2}{\ref{#1}}}%
\makeatother%
%
% Editable headings.
\providecommand{\ConstraintLandscapeOutputHeading}{Output-value constraints}%
\providecommand{\ConstraintLandscapeDifferentialHeading}{Differential constraints}%
\providecommand{\ConstraintLandscapeCrossInputHeading}{Cross-input relations}%
%
% Editable section links, with standalone fallbacks.
\providecommand{\ConstraintLandscapeUASection}{\CLref{sec:ua_characterization}{3}}%
\providecommand{\ConstraintLandscapeIterationSection}{\CLref{sec:finite_iter_methods}{4}}%
\providecommand{\ConstraintLandscapeMethodsSection}{\CLref{sec:existing_methods}{5}}%
\providecommand{\ConstraintLandscapeEquicontSection}{\CLref{subsec:equicontinuous_feasible_classes}{6.1}}%
\providecommand{\ConstraintLandscapeShapeSection}{\CLref{subsec:shape_constraints}{6.2}}%
\providecommand{\ConstraintLandscapeAppendix}{\CLref{app:additional_ua_verifications}{A}}%
\definecolor{CLBlue}{RGB}{24,67,117}%
\definecolor{CLRed}{RGB}{155,45,42}%
\definecolor{CLInk}{RGB}{43,48,54}%
%
% Spacing controls. The surrounding layout adapts to the rendered text.
\providecommand{\CLHeadingDescriptionGap}{3mm}%
\providecommand{\CLDescriptionExamplesGap}{3.5mm}%
\providecommand{\CLExamplesDividerGap}{3.2mm}%
\providecommand{\CLDividerResultGap}{2mm}%
\providecommand{\CLCardBottomPadding}{2.5mm}%
\providecommand{\CLCollapseGap}{4.5mm}%
\begin{tikzpicture}[
  x=1cm,y=1cm,
  every node/.style={
    font=\sffamily\fontsize{9}{12}\selectfont,
    text=CLInk,align=left,inner sep=0pt,outer sep=0pt,
    execute at begin node=\hyphenpenalty10000
  },
  clcard/.style={
    draw=black!45,line width=.6pt,rounded corners=2pt,
    inner sep=0pt,outer sep=.3pt
  },
  clheading/.style={
    anchor=north west,
    font=\sffamily\bfseries\fontsize{10}{13}\selectfont,
    text width=4.31cm
  },
  clsubdesc/.style={
    anchor=north west,
    font=\sffamily\fontsize{8.4}{12.5}\selectfont,
    text width=4.31cm
  },
  clexamples/.style={
    anchor=north west,
    font=\sffamily\fontsize{8.7}{13.5}\selectfont,
    text width=4.31cm
  },
  clresult/.style={
    anchor=north west,
    font=\sffamily\fontsize{7.35}{10.8}\selectfont,
    text width=4.31cm
  },
  clrowfit/.style={inner sep=0pt,outer sep=0pt},
  clbranch/.style={draw=black!50,line width=.75pt},
  clsharedlink/.style={
    draw=CLRed!85!black,dashed,line width=.7pt,
    -{Latex[length=1.7mm,width=1.3mm]},shorten >=.7pt
  }
]

\node[
  font=\sffamily\bfseries\fontsize{12}{14}\selectfont,
  align=center,anchor=south
] (clroot) at (0,0) {Constraints on learned functions};

% Headings: retain the existing three-column positions.
\node[clheading,text=CLBlue] (clvheading) at (-7.15,-1.10)
  {\strut\ConstraintLandscapeOutputHeading\strut};
\node[clheading] (cldheading) at (-2.15,-1.10)
  {\strut\ConstraintLandscapeDifferentialHeading\strut};
\node[clheading] (clpheading) at (2.85,-1.10)
  {\strut\ConstraintLandscapeCrossInputHeading\strut};

% Descriptions follow the actual bottom of their own headings.
\node[clsubdesc] (clvdesc)
  at ([yshift=-\CLHeadingDescriptionGap]clvheading.south west)
  {\strut Admissible values at each input\strut};
\node[clsubdesc] (clddesc)
  at ([yshift=-\CLHeadingDescriptionGap]cldheading.south west)
  {\strut Relations involving function values and their derivatives\strut};
\node[clsubdesc] (clpdesc)
  at ([yshift=-\CLHeadingDescriptionGap]clpheading.south west)
  {\strut Relations among function values at different inputs\strut};

% Examples follow the actual bottom of the descriptions, not a fixed y.
\node[clexamples] (clvexamples)
  at ([yshift=-\CLDescriptionExamplesGap]clvdesc.south west) {
  \strut$f(s)\in C(s)$\\[1pt]
  Affine / quadratic\\
  Conic / LMI / Manifolds \strut
};
\node[clexamples] (cldexamples)
  at ([yshift=-\CLDescriptionExamplesGap]clddesc.south west) {
  \strut Prescribed Lipschitz bounds\\
  ODEs / PDEs\strut
};
\node[clexamples] (clpexamples)
  at ([yshift=-\CLDescriptionExamplesGap]clpdesc.south west) {
  \strut Monotonicity\\
  Convexity\strut
};

% Place the three separators below the deepest example block.
\node[clrowfit,fit=(clvexamples)(cldexamples)(clpexamples)]
  (clbodyrow) {};
\coordinate (cldivider)
  at ([yshift=-\CLExamplesDividerGap]clbodyrow.south);
\coordinate (clresulttop)
  at ([yshift=-\CLDividerResultGap]cldivider);
\foreach \head in {clvheading,cldheading,clpheading} {
  \draw[black!22,line width=.45pt]
    (\head.west |- cldivider) -- ++(4.31,0);
}

% Results: wording retained from the latest version.
\node[clresult,text=CLBlue] (clvresult)
  at (clvheading.west |- clresulttop) {
  \strut UA: \S\,\ConstraintLandscapeUASection
  \quad Iterative methods: \S\,\ConstraintLandscapeIterationSection\\
  Applications: \S\,\ConstraintLandscapeMethodsSection;
  App.\,\ConstraintLandscapeAppendix\strut
};
\node[clresult,text=CLRed] (cldresult)
  at (cldheading.west |- clresulttop) {
  \strut Lipschitzness and ODE/PDE regularity can induce collapse:
  \S\,\ConstraintLandscapeEquicontSection\strut
};
\node[clresult,text=CLRed] (clpresult)
  at (clpheading.west |- clresulttop) {
  \strut Monotonicity / convexity: \S\,\ConstraintLandscapeShapeSection\strut
};

% All cards end below the deepest result block, so increased line spacing
% or different font metrics cannot leave text outside a fixed-height card.
\node[clrowfit,fit=(clvresult)(cldresult)(clpresult)]
  (clfooterrow) {};
\coordinate (clbottom)
  at ([yshift=-\CLCardBottomPadding]clfooterrow.south);
\foreach \prefix/\head in {clv/clvheading,cld/cldheading,clp/clpheading} {
  \coordinate (\prefix nw)
    at ([xshift=-2.25mm,yshift=2.45mm]\head.north west);
  \coordinate (\prefix se)
    at ([xshift=2.25mm]\head.east |- clbottom);
}

% Background rectangles fit the measured content rather than a guessed height.
\begin{pgfonlayer}{background}
  \node[clcard,fill=blue!3,fit=(clvnw)(clvse)]  (clvalues) {};
  \node[clcard,fill=black!2,fit=(cldnw)(cldse)] (cldiff) {};
  \node[clcard,fill=red!3,fit=(clpnw)(clpse)]   (clpairs) {};
\end{pgfonlayer}

% Root-to-branch connectors.
\draw[clbranch] (clroot.south) -- (0,-.43);
\draw[clbranch] (clvalues.north |- 0,-.43)
  -- (clpairs.north |- 0,-.43);
\foreach \card in {clvalues,cldiff,clpairs} {
  \draw[clbranch] (\card.north |- 0,-.43) -- (\card.north);
}

% Collapse box centered beneath Branches 2 and 3.
% A positive gap is measured FROM the current card bottoms.
\node[
  draw=CLRed!75!black,line width=.75pt,rounded corners=2pt,
  fill=red!1,align=center,text width=7cm,
  minimum height=1.42cm,inner xsep=6pt,inner ysep=6pt,
  font=\sffamily\fontsize{7.8}{11.5}\selectfont,
  anchor=north,outer sep=.375pt
] (clcollapse)
  at ($ (cldiff.south)!0.5!(clpairs.south) + (0,-\CLCollapseGap) $) {
  \textbf{Collapse of local hard-feasible corrections}\\[3pt]
  $\mathcal{T}(h)=q_{\star}$ \quad for every raw function $h$
};

% Lower-left note: aligned with the collapse-box center.
\node[
  align=left,text=black!65,text width=4.31cm,
  font=\sffamily\fontsize{7.75}{11.5}\selectfont,
  anchor=west
] (clnote) at (clvheading.west |- clcollapse.center) {
  The branches are neither mutually exclusive nor exhaustive.
};

% Both arrows run straight DOWN and terminate at the box's top boundary.
% No intermediate bend or separate arrow label is needed.
\draw[clsharedlink]
  (cldiff.south) -- (cldiff.south |- clcollapse.north);
\draw[clsharedlink]
  (clpairs.south) -- (clpairs.south |- clcollapse.north);

\end{tikzpicture}%
\endgroup
\caption{Constraint landscape and corresponding theoretical results. The three branches represent non-mutually-exclusive constraint formulations. We establish universal approximation guarantees for output-value constraints and identify structural limitations of local hard-feasible corrections for selected differential and cross-input constraints.}
\label{fig:constraint_landscape}
\end{figure}
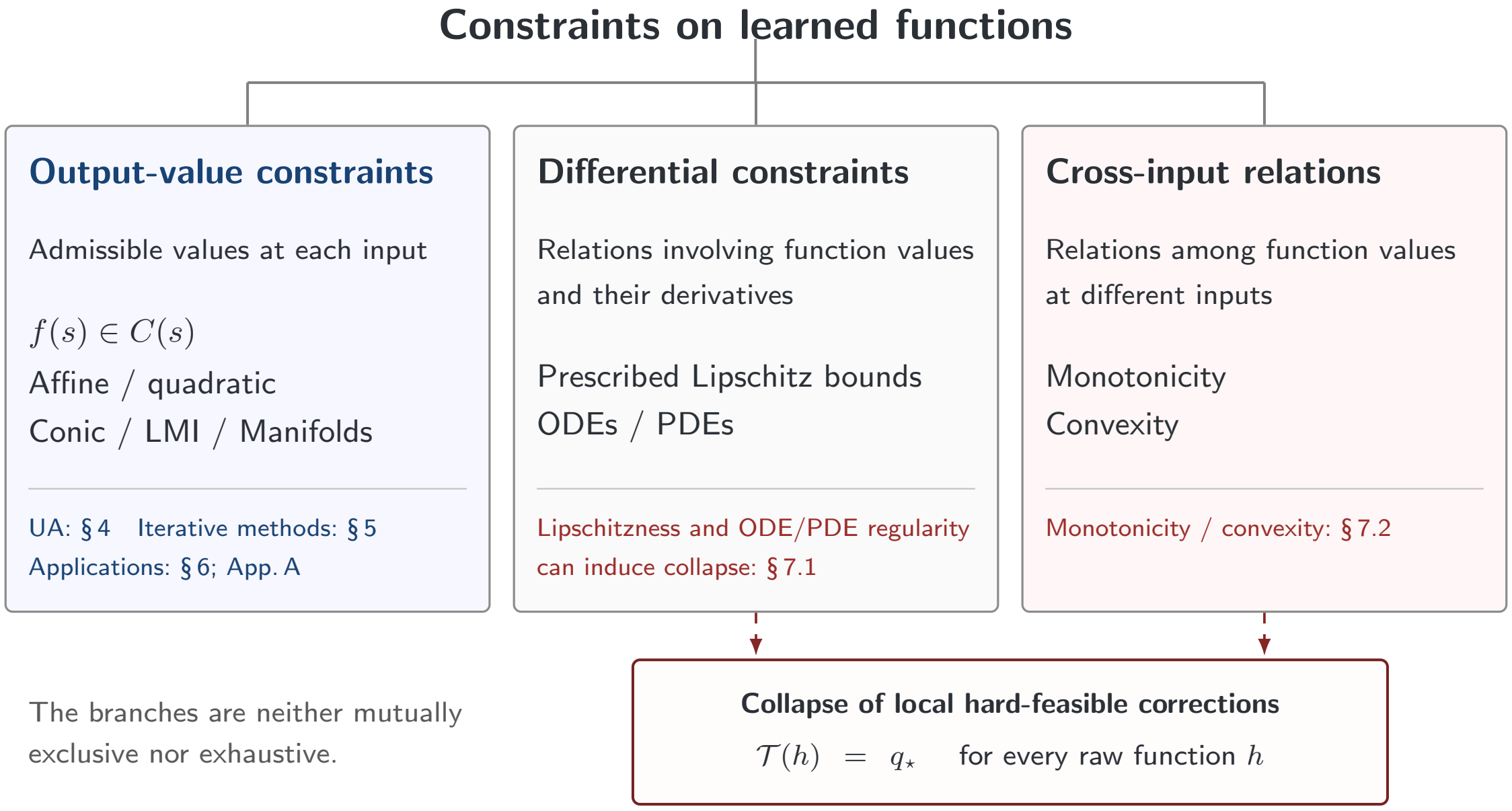

This modular principle has motivated a variety of corrections tailored to \emph{output-value constraints}, which prescribe admissible outputs $f(s)\in C(s)$ at each input $s$ (Figure~\ref{fig:constraint_landscape}). Examples include coordinate completion for affine equalities in ACnet~\citep{beucler2021enforcing}, orthogonal projection in KKT-hPINN~\citep{chen2024physics}, and radial clipping for combinations of affine, convex quadratic, second-order-cone (SOC), and linear-matrix-inequality (LMI) constraints in RAYEN~\citep{tordesillas2023rayen}. Although these constructions enforce their respective constraints, their original analyses did not establish whether they universally approximate feasible targets. HardNet~\citep{min2024} provides such guarantees for its input-dependent affine and convex correction mechanisms. Alongside work on approximation guarantees, recent approaches employ \emph{iterative corrections} to address broader constraint classes when direct correction is difficult or costly to compute. These include LMI-Net for input-dependent LMIs~\citep{tang2026lmi}, and HardNet++ and FSNet for nonlinear equalities and inequalities~\citep{goertzen2026hardnetpp,nguyen2026fsnet}. Their practical implementations terminate after finitely many correction steps and may leave residual constraint violations even when convergence to feasibility is guaranteed in the limit.

A different line of work encodes constraints directly in the network's weights, layers, or functional representation. For prescribed Lipschitz bounds, \citet{anil2019sorting} combine norm-constrained weights with GroupSort activations, while \citet{wang2023direct} develop a direct parameterization of networks with guaranteed $\ell_2$-Lipschitz bounds. Similarly, monotonicity and convexity have been enforced through restrictions on network weights and activation functions, as in constrained monotonic neural networks~\citep{runje2023constrained} and input convex neural networks~\citep{amos2017input}. For ODE/PDE constraints, the requirement is that the represented function solve a prescribed differential equation, rather than merely satisfy initial or boundary conditions or be trained to reduce an equation residual. Equation-specific functional representations can enforce this requirement for certain classes of equations; for example, \citet{darbon2021some} construct architectures that exactly represent viscosity solutions of certain Hamilton--Jacobi equations. A more detailed discussion of related work, organized by constraint type, is provided in Section~\ref{sec:related_work}. 

% Related-work synthesis and transition to gap analysis.
These works incorporate constraint structure at different levels, from output corrections to constraint-aware parameterizations and combinations of the two. A broad range of constraint-enforcing architectures shares the modular design principle introduced above: coupling a raw neural network with a separate correction mechanism. The diversity of these constructions under the shared principle motivates examining the expressivity of this shared design principle beyond individual architectures.
% However, a general understanding of when this separation preserves approximation power, and of the structural limitations of this design principle across different constraint families, remains lacking. We investigate both questions through a function-space operator perspective.
% We analyze this shared principle through a function-space operator framework, bringing coordinate completion, projection, clipping, and iterative correction into a common approximation-theoretic treatment. We examine how the correction, the raw approximation class, and the feasible target class jointly determine whether approximation power is preserved.
%
\subsection{Our Approach and Contributions}
Despite these advances, a general understanding of when this modular separation preserves approximation power and where its structural limitations arise across different constraint families remains lacking. Existing universal approximation guarantees for correction-based architectures such as HardNet~(\cite{min2024}) are established for particular constructions. These results do not, by themselves, provide a common criterion for assessing whether other correction mechanisms preserve approximation power, leaving the expressivity of many existing methods without formal guarantees. Even if universal approximation was established for all these methods, the fundamental limits of this modular design principle are still unknown. In particular, while several differential and cross-input constraints have been addressed through constraint-aware parameterizations, it remains unclear whether the modular principle can extend to such constraints without sacrificing expressivity.

To investigate these questions, we formalize correction as an operator between function spaces. Let $\mathcal{N}$ be a class of raw neural networks $h:S\to\mathbb{R}^m$. A correction operator $\mathcal{T}$ acts between function spaces, mapping each $h$ to a corrected function $\mathcal{T}(h)$ and yielding the model class $\mathcal{T}(\mathcal{N})$. This also covers iterative methods: $\mathcal{T}$ can represent the entire procedure that maps $h$ to the function obtained after a prescribed finite number of correction steps. 
% Although several existing works establish approximation guarantees for their particular correction mechanisms, these method-specific results do not provide a common criterion for assessing other constructions, many of which remain without formal expressivity guarantees. Moreover, they do not clarify how approximation power behaves under repeated correction or how far the same modular design principle can extend to other constraint families. We address these gaps by identifying both the conditions under which modular correction preserves approximation power and its structural limitations.

\paragraph{Contribution 1.}
Given a raw neural network class $\mathcal{N}$ with the universal approximation property, we \emph{characterize when the corrected class $\mathcal{T}(\mathcal{N})$ also universally approximates the feasible target class, i.e., the functions in the raw approximation space that satisfy the prescribed constraints.} More specifically, we show that under continuity of $\mathcal{T}$, this holds if and only if the feasible target class is contained in the closure of the operator's image. We complement this characterization with verifiable sufficient conditions based on operator properties or feasible-set geometry. For output value constraints $f(s) \in C(s)$ with nonempty closed $C(s)$, we also establish the existence of pointwise corrections that hard-enforce the constraint while preserving universal approximation.

\paragraph{Contribution 2.}
For iterative corrections, \emph{we (i) establish universal approximation guarantees at each fixed iteration count and (ii) identify conditions under which approximation-error bounds for the raw class transfer to corrected models with an iteration-independent factor.} This distinction is particularly important for iterative corrections. Universal approximation at each fixed iteration count guarantees that a sufficiently large backbone network can achieve any prescribed accuracy. However, it does not rule out the possibility that the required backbone size grows without bound as the number of correction steps increases. For preconditioned-gradient corrections, we establish conditions under which constraint-violation bounds decay exponentially while approximation-error amplification remains bounded independently of the iteration count. Consequently, the backbone's required approximation accuracy can be determined from the desired accuracy of the corrected model, independently of the number of correction steps. This decouples the sufficient raw approximation budget from the correction iteration budget.

Applying our theory in Contributions 1 and 2 to a broad range of existing constraint-enforcing methods, we establish previously unavailable universal approximation guarantees and recover known ones within a unified framework. Our analyses also cover iterative corrections beyond the preconditioned-gradient setting, such as LMI-Net~\citep{tang2026lmi}. Tables~\ref{tab:noniterative_methods} and~\ref{tab:iterative_methods} summarize these analyses for non-iterative and iterative corrections, respectively.

\paragraph{Contribution 3.}
We further establish a structural limitation of the modular design principle by identifying settings in which separating approximation and constraint enforcement necessarily sacrifices expressivity. We consider local corrections defined on the entire $C(S;\mathbb{R}^m)$, where \emph{local correction} means that raw functions that agree on an open region have corrected functions that agree there as well. \emph{We prove that, for the constraints we identify, any local correction operator that enforces constraints to the entire $C(S;\mathbb{R}^m)$ is necessarily a constant map.} In other words, any such correction must map all raw functions to the same function, and thus expressivity is completely lost. Such constraints include prescribed Lipschitz bounds, monotonicity, convexity, and selected ODE/PDE solution classes. 

% These results provide an \emph{a posteriori} structural explanation for the architectural limitations avoided by existing parameterization-based approaches to enforcing Lipschitz continuity, monotonicity, and convexity.
These impossibility results shed light on the architectural choices of existing approaches to enforcing Lipschitz continuity, monotonicity, and convexity, providing an a posteriori structural explanation for why these approaches encode constraints directly into network parameters or layers rather than through local output corrections, as exemplified by \citet{wang2023direct}, \citet{runje2023constrained}, and \citet{amos2017input}. To retain an expressive correction-based architecture for these constraints, one must instead restrict the raw function class or employ a nonlocal correction. We revisit an existing monotonicity construction to illustrate the former possibility.

The remainder of the paper is organized as follows. Section~\ref{sec:related_work} reviews related work, and Section~\ref{sec:setup} introduces the setup. Sections~\ref{sec:ua_characterization} and~\ref{sec:finite_iter_methods} develop the approximation-preservation theory and analysis of iterative corrections, respectively. Section~\ref{sec:existing_methods} applies these results to existing architectures. Section~\ref{sec:rigidity} establishes the limitations of local hard-feasible corrections. Section~\ref{sec:conclusion} concludes the paper, and Appendix~\ref{app:additional_ua_verifications} provides further method-specific verifications.
\begin{table}[p]
\centering
\begingroup
\setlength{\tabcolsep}{3pt}
\renewcommand{\arraystretch}{1.04}
\fontsize{9}{10.5}\selectfont
\begin{tabularx}{\textwidth}{@{}
  >{\raggedright\arraybackslash}p{0.16\textwidth}
  >{\raggedright\arraybackslash}p{0.17\textwidth}
  >{\raggedright\arraybackslash}p{0.30\textwidth}
  >{\raggedright\arraybackslash}X@{}}
\toprule
\textbf{Method} & \textbf{Constraints} &
\textbf{Universal approximation and error bounds} &
\textbf{Scope and qualifications} \\
\midrule

\multicolumn{4}{@{}l}{\textit{Coordinate completion}} \\
\addlinespace[2pt]

ACnet\par\citeyearpar{beucler2021enforcing}
& Affine equalities; nonlinear equalities via a prescribed homeomorphism
& \textbf{UA preserved} for the affine and prescribed nonlinear formulations; finite $L$ in the affine case.
  \par Thm.~\ref{thm:acnet_ua}.
& Fixed coordinate permutation; invertible $A_r(s)$
  and bounded completion coefficients;
  prescribed homeomorphism for nonlinear equalities. \\
\midrule

\multicolumn{4}{@{}l}{\textit{Projection-based corrections}} \\
\addlinespace[2pt]

HardNet\par\citeyearpar{min2024}
& Affine two-sided inequalities; convex feasible sets
& \textbf{UA preserved} for both variants. Aff: $L=\sup\limits_s\kappa_2(A_s)$; Cvx: $L=1$.
  \par Thm.~\ref{thm:pointwise_verification};
  App.~\ref{app:projection_corrections}.
& Aff: continuous full-row-rank $A_s$.
  Cvx: exact projection onto nonempty closed convex sets. \\
\addlinespace[3pt]

KKT-hPINN\par\citeyearpar{chen2024physics}
& Affine equalities
& \textbf{UA preserved}; $L=1$.
  \par Thm.~\ref{thm:kkt_hpinn_ua}.
& Full row rank of $B$. \\
\addlinespace[3pt]

Learning Stable Deep Dynamics\par\citeyearpar{manek2019learning}
& Lyapunov decrease
& \textbf{UA preserved}; $L=1$.
  \par Thm.~\ref{thm:pointwise_verification};
  App.~\ref{app:projection_corrections}.
& Fixed admissible $V$; centered dense nominal class
  and a continuous feasible reference. \\
\addlinespace[3pt]

CoILS\par\citeyearpar{min2023}
& Controlled Lyapunov decrease
& \textbf{UA preserved} for both exact and regularized variants; $L=2$.
  \par Cor.~\ref{cor:F_lip}; Prop.~\ref{prop:coils_ua};
  Thm.~\ref{thm:reference_image_characterization} (regularized).
& Fixed admissible $V,k$ and centered raw class.
  Hard feasibility is not guaranteed for the regularized variant. \\
\addlinespace[3pt]

CAffNet\par\citeyearpar{zhao2026caffnet}
& Affine inequalities
& \textbf{UA preserved}; $L=1$ for the analyzed subfamily.
  \par Thm.~\ref{thm:pointwise_verification};
  Prop.~\ref{prop:caffnet_ua}.
& Full enumeration, Euclidean selection,
  and auxiliary output $w_\phi\equiv0$. \\
\midrule

\multicolumn{4}{@{}l}{\textit{Clipping-based corrections}} \\
\addlinespace[2pt]

C-DGM\par\citeyearpar{stoian2024realistic}
& Fixed affine inequalities, including strict signs
& \textbf{UA preserved.}
  \par Cor.~\ref{cor:hard_feas_exact_cont};
  Prop.~\ref{prop:cdgm_target_continuity}.
& Exact arithmetic; finite satisfiable compiled system;
  bounded feasibility-preserving endpoint nudges. \\
\addlinespace[3pt]

RAYEN\par\citeyearpar{tordesillas2023rayen}
& Fixed convex set: affine, convex quadratic, SOC, LMI
& \textbf{UA preserved.}
  \par Thms.~\ref{thm:semi_open_exact} and~\ref{thm:rayen_ua}.
& Valid affine-hull reduction
  and an interior point in the reduced feasible set. \\
\midrule

\multicolumn{4}{@{}l}{\textit{Output blending and switching}} \\
\addlinespace[2pt]

DecisionRuleNet\par\citeyearpar{constanteflores2025enforcing}
& Affine equalities and inequalities
& \textbf{UA preserved.}
  \par Thm.~\ref{thm:semi_open_exact};
  Prop.~\ref{prop:decisionrule_equality_space}.
& Continuous constraint data; full-row-rank equality matrix;
  fixed feasible safe rule; semi-open reduced feasible class. \\
\addlinespace[3pt]

ECO (ideal indicator)\par\citeyearpar{goertzen2025eco}
& Quadratic energy sublevel sets
& \textbf{UA preserved.}
  \par Thms.~\ref{thm:semi_open_exact} and~\ref{thm:eco_indicator_ua}.
& Fixed finite grid and certificate;
  positive continuous energy bound.
  The finite-steepness sigmoid is outside this result. \\
\bottomrule
\end{tabularx}

\captionsetup{
  font=footnotesize,
  justification=justified,
  singlelinecheck=false
}
\caption{Universal approximation (UA) guarantees for non-iterative
correction methods, grouped by the mechanisms emphasized in our analyses.
Each conclusion applies to the specified variant under the assumptions
of the cited result; key qualifications are listed in the final column.
Where reported, $L$ bounds the correction operator's approximation-error
amplification factor (Definition~\ref{def:lipschitz_notions}(ii)).}
\label{tab:noniterative_methods}
\endgroup
\end{table}

\begin{table}[p]
\centering
\begingroup
\setlength{\tabcolsep}{3pt}
\renewcommand{\arraystretch}{1.04}
\fontsize{9}{10.5}\selectfont
\begin{tabularx}{\textwidth}{@{}
  >{\raggedright\arraybackslash}p{0.16\textwidth}
  >{\raggedright\arraybackslash}p{0.17\textwidth}
  >{\raggedright\arraybackslash}p{0.30\textwidth}
  >{\raggedright\arraybackslash}X@{}}
\toprule
\textbf{Method} & \textbf{Constraints} &
\textbf{Universal approximation and error bounds} &
\textbf{Scope and qualifications} \\
\midrule

HardNet++\par\citeyearpar{goertzen2026hardnetpp}
& Nonlinear equalities and two-sided inequalities
& \textbf{UA preserved} for every finite $K$ and at the limit; $K$-uniform error bound, geometric violation decay, and a hard-feasible limit.
  \par Thms.~\ref{thm:preconditioned_gradient_corrections}
  and~\ref{thm:hardnetpp_quantitative_ua}.
& Uniform global smoothness/PL of the residual energy;
  bounded constraint Jacobian; $\varepsilon>\ell/2$. \\
\addlinespace[4pt]

SnareNet\par\citeyearpar{chu2026snarenet}
& Nonlinear equalities and two-sided inequalities
& \textbf{UA preserved} for every finite $K$ and at the limit; $K$-uniform error bound, geometric violation decay, and a hard-feasible limit.
  \par Thm.~\ref{thm:hardnetpp_quantitative_ua}
  with $\varepsilon=\lambda$.
& Zero relaxation;
  uniform global smoothness/PL of the residual energy;
  bounded constraint Jacobian; $\lambda>\ell/2$. \\
\addlinespace[4pt]

FSNet\par\citeyearpar{nguyen2026fsnet}
& Nonlinear equalities and inequalities
& \textbf{UA preserved} for every finite $K$ and at the limit; $K$-uniform error bound, geometric violation decay, and a hard-feasible limit.
  \par Thms.~\ref{thm:preconditioned_gradient_corrections}
  and~\ref{thm:fsnet_quantitative_ua}.
& Specified fixed-step GD formulation;
  uniform global smoothness/PL of the residual energy;
  $0<\eta<2/\ell$. \\
\addlinespace[4pt]

DC3\par\citeyearpar{donti2021dc3}
& Affine equalities and inequalities
& \textbf{UA preserved} for every finite $K$ and at the limit; $K$-uniform error bound and a hard-feasible limit.
  \par Prop.~\ref{prop:dc3_affine_ua} (UA and limit);
  Thm.~\ref{thm:preconditioned_gradient_corrections}
  (rates under uniform Hoffman bound).
& Affine completion representing all solutions of the equalities,
  zero momentum, uniform matrix bounds, and an admissible step.
  Uniform Hoffman is needed only for rates. \\
\addlinespace[4pt]

LMI-Net\par\citeyearpar{tang2026lmi}
& Linear matrix inequalities
& \textbf{UA preserved} for every finite $K$; $L_K=O(K)$. Under qualification, the limit is hard feasible and preserves UA with $L=1$.
  \par Prop.~\ref{prop:lmi_finite_limit};
  Thm.~\ref{thm:pointwise_verification} (limit).
& Finite steps use $Z_0=E_s(u)$ and a bounded linear part.
  Actual limit: normal-cone qualification; Slater suffices. \\
\addlinespace[4pt]

$\Pi$net\par\citeyearpar{grontas2026pinet}
& Convex feasible sets; scalar box in the counterexample
& \textbf{UA preserved} for the intended projection and, under qualification, for the iteration limit; $L=1$.
  \textbf{UA fails} for the specified finite-$K$ realization despite hard feasibility.
  \par Thm.~\ref{thm:pointwise_verification} (projection); Prop.~\ref{prop:pinet_finite_counterexample}.
& Projection: nonempty closed convex sets and a continuous feasible reference.
  Iteration limit: the original paper's splitting qualification.
  Counterexample: zero splitting-state initialization,
  $\sigma>0$, fixed $0<\omega<1$. \\
\addlinespace[4pt]

LinSATNet\par\citeyearpar{wang2023linsatnet}
& Positive linear constraints in $[0,1]^m$
& \textbf{UA preserved} for the solution map of the entropic program and, at every fixed $K$, for the specified equality-normalization scheme.
  \par Cor.~\ref{cor:full_domain_reference};
  Lem.~\ref{lem:linsat_entropic_lift};
  Cor.~\ref{cor:linsat_finite_equalities}.
& The fixed marginal polytope projects onto the prescribed feasible set $C$.
  For finite $K$, the layer normalizes columns first, all equalities share
  the second row, and $C\cap(0,1)^m\ne\emptyset$. \\
\bottomrule
\end{tabularx}

\captionsetup{
  font=footnotesize,
  justification=justified,
  singlelinecheck=false
}
\caption{Approximation results for iterative corrections and their intended or limiting operators, including a counterexample to universal approximation (UA) for $\Pi$net at finite iterations. An intended correction operator is the mathematical map that the iterative procedure is designed to compute, such as a projection or an optimization solution map. Iteration counts are denoted by $K$. Fixed-$K$ UA, iteration-independent approximation-error bounds, and hard feasibility are distinct conclusions. Each result applies to the specified formulation under the cited assumptions; key qualifications are listed in the final column. Where reported, $L_K$ and $L$ bound the approximation-error amplification factors of the corresponding correction operators (Definition~\ref{def:lipschitz_notions}(ii)).}
\label{tab:iterative_methods}
\endgroup
\end{table}
\section{Related Work}\label{sec:related_work}
This section reviews hard-constraining neural architectures in greater detail, following the representative constraint families summarized in Figure~\ref{fig:constraint_landscape}: output-value constraints, differential constraints, and cross-input relations. We organize the discussion by constraint type rather than enforcement mechanism, considering correction-based methods as well as constructions that encode constraints in the network's weights, layers, or functional representation. We conclude with examples from different applications that illustrate how the constraint formulation depends on what is learned and what is directly enforced.

\paragraph{Output-value constraints}
Correction-based architectures exploit different aspects of the constraint structure. ACnet enforces affine equalities by completing dependent output coordinates~\citep{beucler2021enforcing}, whereas KKT-hPINN orthogonally projects raw predictions onto affine equality sets~\citep{chen2024physics}. Constrained deep generative models (C-DGM) enforce affine inequalities through sequential clipping of output coordinates~\citep{stoian2024realistic}. RAYEN uses radial clipping to enforce combinations of affine, convex quadratic, SOC, and LMI constraints, avoiding the need to compute an orthogonal projection at each network evaluation~\citep{tordesillas2023rayen}. The original analyses of ACnet, KKT-hPINN, and RAYEN leave universal approximation guarantees unresolved. HardNet~\citep{min2024} uses a closed-form, pseudoinverse-based correction for input-dependent affine inequalities and metric projection for convex constraints. CAffNet~\citep{zhao2026caffnet} enforces affine inequalities by constructing candidate corrections from subsets of the constraints and selecting a feasible candidate. Both works establish universal approximation guarantees for their respective architectures, although the analyses are confined to the particular constructions and feasible target classes analyzed in the respective works. Our approximation results for these non-iterative corrections are summarized in Table~\ref{tab:noniterative_methods}.

Other methods compute corrections through iterative procedures, particularly when direct correction is difficult or costly to compute. DC3 combines equality completion with gradient-based updates to reduce inequality violations~\citep{donti2021dc3}. LMI-Net employs Douglas--Rachford splitting for input-dependent linear matrix inequalities~\citep{tang2026lmi}. For nonlinear equality and inequality constraints, HardNet++ uses damped local-linearization updates~\citep{goertzen2026hardnetpp}, while FSNet minimizes a constraint-violation objective starting from the raw prediction~\citep{nguyen2026fsnet}. SnareNet combines a regularized Newton correction layer with adaptive constraint relaxation during training~\citep{chu2026snarenet}. We however note that for these works, exact feasibility is not guaranteed at finite iteration counts, but convergence to the feasible set in the limit is often established. Table~\ref{tab:iterative_methods} summarizes the method-specific analyses in Section~\ref{sec:existing_methods} and Appendix~\ref{app:iterative_corrections}. 
% \clearpage
%
\paragraph{Differential constraints}
For prescribed Lipschitz bounds, \citet{anil2019sorting} combine norm-constrained weights with GroupSort activations and establish uniform approximation of scalar-valued $1$-Lipschitz functions. This guarantee applies under their specified layerwise norm constraints. \citet{wang2023direct} develop a direct parameterization of fully connected and convolutional networks with guaranteed $\ell_2$-Lipschitz bounds. Their parameterization covers the weights satisfying a semidefinite-programming-based Lipschitz certificate. These constructions enforce the regularity requirement through the network's weights and layers, rather than by correcting the outputs of an unrestricted backbone.

For differential equations, equation-specific functional representations can ensure satisfaction of the governing equation itself. \citet{darbon2021some} construct neural architectures that realize the Lax--Oleinik representation formula and exactly represent viscosity solutions of certain Hamilton--Jacobi equations, under restrictions on the convex Hamiltonian and initial data. Neural Conservation Laws~\citep{richterpowell2022neural} uses divergence-free space--time representations to jointly parameterize a density $\rho$ and a velocity field $v$ satisfying the continuity equation $\partial_t\rho+\nabla_x\cdot(\rho v)=0$ by construction. Here the equation is enforced on the jointly represented pair $(\rho,v)$. In both cases, exact equation satisfaction is built into the functional representation.

\paragraph{Cross-input relations}
Cross-input relations couple function values across distinct inputs, as in monotonicity and convexity. Input convex neural networks (ICNNs) guarantee convexity with respect to selected inputs through restrictions on network weights and activation functions~\citep{amos2017input}. For ICNNs, \citet{chen2018optimal} establish uniform approximation guarantees for Lipschitz convex functions on compact domains. For monotonicity, \citet{runje2023constrained} combine weight-sign constraints with tailored activation functions and prove universal approximation for continuous monotone functions on compact domains. \citet{sartor2025advancing} extend such guarantees to additional activation and weight-sign configurations. These approaches incorporate the desired constraint into the neural parameterization, with approximation guarantees established within the corresponding constrained target classes.

A complementary approach combines a restricted backbone with a correction layer. \citet{nolte2023expressive} begin with a Lipschitz-constrained network and add a linear residual connection to enforce monotonicity. With a suitable backbone, the resulting architecture also universally approximates the corresponding class of monotone Lipschitz functions. This construction illustrates how restricting the raw function class can enable enforcement of a cross-input constraint through a local operator.

\paragraph{Constraint formulations in applications}
The application domain or desired system property does not, by itself, determine the constraint family. The formulation depends on what is learned and what is directly enforced. For example, in large-scale economic dispatch, \citet{chen2024e2elr} propose a closed-form correction enforcing power balance and reserve requirements. These are output-value constraints on dispatch decisions, whereas transmission thermal limits are treated as soft constraints. In dynamical-system modeling, ECO learns time-stepping maps for chaotic dynamics and uses energy-based dissipativity conditions to ensure bounded rollouts~\citep{goertzen2025eco}. Its correction enforces an energy sublevel constraint on the predicted next-state vector, rather than exact satisfaction of the governing PDE. Lyapunov-based dynamics models similarly enforce stability through certificate inequalities~\citep{manek2019learning,min2023}. For a fixed certificate $V$ and $\alpha>0$, the decrease condition $\nabla V(x)^\top f(x)\leq-\alpha V(x)$ is an affine inequality in the vector-field value $f(x)$. The corresponding feasible target class is therefore specified by the chosen certificate. In manifold neural ODEs, geometric constraints can instead be imposed on the learned vector field before integration~\citep{lou2020neural,elamvazhuthi2026geometry}. On a smooth manifold $M$ without boundary, tangency requires $f(x)\in T_xM$ at each $x\in M$, which is an output-value constraint on the vector field. Constraining a learned vector field and then integrating the resulting dynamics is distinct from correcting a raw trajectory model to satisfy a prescribed differential equation.

\section{Setup and Motivation}\label{sec:setup}
Throughout this paper, $S$ denotes the input domain, which is a nonempty compact subset of $\mathbb{R}^n$, and the output space is $\mathbb{R}^m$. The set of all continuous (resp. bounded, absolutely continuous) functions from $S$ to $\mathbb{R}^m$ is denoted by $C(S;\mathbb{R}^m)$ (resp. $B(S;\mathbb{R}^m)$, $AC(S;\mathbb{R}^n)$). The set of functions with continuous derivatives up to order $k$ is denoted by $C^k(S;\mathbb{R}^m)$. Throughout the paper, any function space $\mathcal{X}$ is assumed to be equipped with a norm $\|\cdot\|$ that induces a topology on $\mathcal{X}$. All topological notions on $\mathcal{X}$, such as continuity, density, closure, and interior, are understood with respect to this specified norm. The $L^p$ norms are denoted as $\|\cdot\|_p$. If it is not stated otherwise, the norm $\|\cdot\|$ is assumed to be the standard Euclidean norm. Closure and interior with respect to the topology of $\mathcal{X}$ are denoted by $\closure[\mathcal{X}]{\cdot}$ and $\interior[\mathcal{X}]{\cdot}$, respectively. The open ball in $\mathcal{X}$ centered at $f$ with radius $r$ is denoted by $B_{\mathcal{X}}(f,r)$, and deleted neighborhoods are denoted by $B_{\mathcal{X}}'(f,r) \coloneqq B_{\mathcal{X}}(f,r)\setminus\{f\}$. Distance from a point $x \in \mathcal{X}$ to a nonempty set $\mathcal{A} \subset \mathcal{X}$ is defined as $\operatorname{dist}_{\mathcal{X}}(x,\mathcal{A}) \coloneqq \inf\limits_{y \in \mathcal{A}} \|x - y\|$. Affine hull and relative interior of a set are denoted by $\aff{\cdot}$ and $\relint{\cdot}$, respectively.

While general normed function spaces are considered in this paper, some statements assume supremum norm topology on $\mathcal{X}$, defined as follows. Fix an arbitrary norm $\|\cdot\|_\star$ on $\mathbb{R}^m$. For any $f \in \mathcal{X}: S \to \mathbb{R}^m$, define $\|f\|_{\infty,\star} \coloneqq \sup\limits_{s\in S}\|f(s)\|_\star$ whenever the right-hand side is finite. When $\mathcal{X}$ is said to be equipped with the supremum norm, this means the norm $\|\cdot\|_{\infty,\star}$ and its induced topology. Since $\mathbb{R}^m$ is finite-dimensional, the induced supremum-norm topology is independent of the particular choice of $\|\cdot\|_\star$.
\begin{definition}[Joint restriction map]
    Let $\mathcal{A}$ be a class of functions from $S$ to $\mathbb{R}^m$. For any subset $U\subseteq S$, we write $\mathcal{A}\vert_U \coloneqq \left\{a\vert_U : a\in\mathcal{A}\right\}$ for the class of restrictions to $U$ of functions in $\mathcal{A}$. For subsets $U,V\subseteq S$, define the joint restriction map $\operatorname{Res}^{\mathcal{A}}_{U,V}: \mathcal{A} \to \mathcal{A}\vert_U\times\mathcal{A}\vert_V$ by
    \begin{equation}
        \res[\mathcal{A}]{U}{V}{a} \coloneqq \bigl(a\vert_U,a\vert_V\bigr).
    \end{equation}
\end{definition}
By definition, a pair $(f_U, g_V)\in\mathcal{A}\vert_U\times\mathcal{A}\vert_V$ belongs to $\operatorname{Im}\Bigl(\res[\mathcal{A}]{U}{V}\Bigr)$ if and only if the two local restrictions admit a common global extension to $S$ belonging to $\mathcal{A}$.
\begin{definition}[Pointwise-locality and germ-locality]\label{def:localities}
    Let $\mathcal{X}$ and $\mathcal{Y}$ be function spaces consisting of maps from $S$ to $\mathbb{R}^m$, and let $\mathcal{T}:\mathcal{X}\to\mathcal{Y}$ be an operator.
    \begin{enumerate}[label=(\roman*)]
        \item $\mathcal{T}$ is said to be \textbf{pointwise-local} if for every $x\in S$ and every $f,g\in\mathcal{X}$,
              \begin{equation}
                  f(x)=g(x)
                  \quad\Longrightarrow\quad
                  (\mathcal{T} f)(x)=(\mathcal{T} g)(x).
              \end{equation}
              Equivalently, the corrected value at $x$ depends only on the value of the original function at $x$.

        \item $\mathcal{T}$ is said to be \textbf{germ-local} if for every relatively open set $U$ in $S$ and every $f,g\in\mathcal{X}$,
              \begin{equation}
                  f\vert_U=g\vert_U
                  \quad\Longrightarrow\quad
                  (\mathcal{T} f)\vert_U=(\mathcal{T} g)\vert_U.
              \end{equation}
              Equivalently, the value $(\mathcal{T} f)(x)$ depends only on the germ of $f$ at $x$.
    \end{enumerate}
    It is easy to notice that pointwise-locality implies germ-locality, but the converse is false.
\end{definition}

We next introduce two operator properties that will be used throughout this paper. These are not standing assumptions on every operator considered. Rather, each result will state which of these properties are assumed and which are derived. This distinction will be important later, especially for iterative correction procedures.
\begin{definition}[Hard feasibility and exactness properties]\label{def:hard-feasibility-exactness}
    Let $(\mathcal{X},\|\cdot\|_{\mathcal{X}})$ and $(\mathcal{Y},\|\cdot\|_{\mathcal{Y}})$ be normed function spaces with
    $\mathcal{X}\subset\mathcal{Y}$. Let $\mathcal{F}_{\mathcal{Y}}\subset\mathcal{Y}$ denote the class of functions that satisfy any prescribed constraints and define $\mathcal{F}_{\mathcal{X}} \coloneqq \mathcal{F}_{\mathcal{Y}}\cap\mathcal{X}$. We call $\mathcal{F}_{\mathcal{X}}$ the \emph{feasible target class}. For an operator $\mathcal{T}:\mathcal{X}\to\mathcal{Y}$, we say that:
    \begin{enumerate}[label=(\roman*)]
        \item $\mathcal{T}$ is \textbf{feasible-valued}, or satisfies \textbf{hard feasibility} with respect to $\mathcal{F}_{\mathcal{Y}}$, if $\mathcal{T}(\mathcal{X})\subset \mathcal{F}_{\mathcal{Y}}$.
        \item $\mathcal{T}$ is said to be \textbf{$\mathcal{F}_{\mathcal{X}}$-exact}, or exact on the feasible target class $\mathcal{F}_{\mathcal{X}}$, if $\mathcal{T}(f)=f$ for all $f\in\mathcal{F}_{\mathcal{X}}$.
    \end{enumerate}
    The exactness condition is imposed only on $\mathcal{F}_{\mathcal{X}}$, since $\mathcal{T}$ is defined on $\mathcal{X}$ and need not be defined on all of $\mathcal{F}_{\mathcal{Y}}$.
\end{definition}
%
% {\col{In the previous pairwise-constraint note, locality was understood in the broader germ-local sense. Under that locality notion, we showed that for certain pairwise constraints, such as Lipschitz continuity and contraction metric decrease, there is no germ-local operator that is both feasible-valued and $\mathcal{F}$-exact. Since pointwise-local operators are a subclass of germ-local operators, those negative results also rule out pointwise-local, feasible-valued and $\mathcal{F}$-exact operators for the pairwise constraints considered there.}}
Although the notations $\mathcal{X}$, $\mathcal{Y}$, $\mathcal{F}_{\mathcal{Y}}$, and $\mathcal{F}_{\mathcal{X}}$ in Definition~\ref{def:hard-feasibility-exactness} are fixed in this way, we repeat the relevant ambient setup in the formal statements hereafter so that each result can be read and applied independently.

It is noteworthy that multiple prior works on hard-constraining neural networks can be viewed as $\mathcal{F}_{\mathcal{X}}$-exact pointwise-local correction operators. This motivates us to treat these prior works at a higher level of abstraction, particularly given that many of them leave universal approximation properties as an open question. We introduce the following definitions and a lemma to facilitate this treatment.
\begin{definition}[Lipschitzness notions]\label{def:lipschitz_notions}
    Let $(\mathcal{X},\|\cdot\|_{\mathcal{X}})$ and $(\mathcal{Y},\|\cdot\|_{\mathcal{Y}})$ be normed function spaces with $\mathcal{X}\subset\mathcal{Y}$. Let $\mathcal{F}_{\mathcal{Y}}\subset\mathcal{Y}$ be the set of functions in the codomain satisfying prescribed constraints, and define $\mathcal{F}_{\mathcal{X}} \coloneqq \mathcal{F}_{\mathcal{Y}} \cap \mathcal{X}$. Let $\mathcal{T}: \mathcal{X} \to \mathcal{Y}$ be an operator.
    \begin{enumerate}[label=(\roman*)]
        \item The operator $\mathcal{T}$ is said to be \emph{globally Lipschitz from $\mathcal{X}$ to $\mathcal{Y}$} if there exists $L<\infty$ such that
              \begin{equation}
                  \left\|\mathcal{T}(h_1)-\mathcal{T}(h_2)\right\|_{\mathcal{Y}}
                  \leq L\left\|h_1-h_2\right\|_{\mathcal{X}},
                  \qquad \forall h_1,h_2\in\mathcal{X}.
              \end{equation}
        \item The operator $\mathcal{T}$ is said to be \emph{$\mathcal{F}_{\mathcal{X}}$-relatively Lipschitz from $\mathcal{X}$ to $\mathcal{Y}$} if there exists $L<\infty$ such that
              \begin{equation}
                  \left\|\mathcal{T}(h)-f\right\|_{\mathcal{Y}}
                  \leq L\left\|h-f\right\|_{\mathcal{X}},
                  \qquad \forall h\in\mathcal{X},\ \forall f\in\mathcal{F}_{\mathcal{X}}.
              \end{equation}
    \end{enumerate}
\end{definition}
\begin{lemma}[Implication relationships]\label{lem:implications}
    Let $(\mathcal{X},\|\cdot\|_{\mathcal{X}})$ and $(\mathcal{Y},\|\cdot\|_{\mathcal{Y}})$ be normed function spaces with $\mathcal{X} \subset \mathcal{Y}$. Let $\mathcal{F}_{\mathcal{Y}} \subset \mathcal{Y}$ be set of functions in the codomain satisfying prescribed constraints, and define $\mathcal{F}_{\mathcal{X}} \coloneqq \mathcal{F}_{\mathcal{Y}} \cap \mathcal{X}$. Let $\mathcal{T}: \mathcal{X} \to \mathcal{Y}$ be an operator.
    \begin{enumerate}[label=(\roman*)]
        \item \label{lem_implication_item:1}If $\mathcal{T}$ is $\mathcal{F}_{\mathcal{X}}$-relatively Lipschitz from $\mathcal{X}$ to $\mathcal{Y}$, then $\mathcal{T}$ is $\mathcal{F}_{\mathcal{X}}$-exact and is continuous at every $f\in\mathcal{F}_{\mathcal{X}}$ as a map $\mathcal{X} \to \mathcal{Y}$.
        \item \label{lem_implication_item:2}If $\mathcal{T}$ is globally Lipschitz from $\mathcal{X}$ to $\mathcal{Y}$ and is $\mathcal{F}_{\mathcal{X}}$-exact, then $\mathcal{T}$ is $\mathcal{F}_{\mathcal{X}}$-relatively Lipschitz from $\mathcal{X}$ to $\mathcal{Y}$.
    \end{enumerate}
\end{lemma}
\begin{proof}
    For~\ref{lem_implication_item:1}, let $L<\infty$ be an $\mathcal{F}_{\mathcal{X}}$-relative Lipschitz constant. Taking $h=f\in\mathcal{F}_{\mathcal{X}}$ gives
    \[
        \left\|\mathcal{T}(f)-f\right\|_{\mathcal{Y}}
        \leq
        L\left\|f-f\right\|_{\mathcal{X}}
        =0,
    \]
    and hence $\mathcal{T}(f)=f$ for every $f\in\mathcal{F}_{\mathcal{X}}$. Now fix $f\in\mathcal{F}_{\mathcal{X}}$ and let $h_k\to f$ in $\mathcal{X}$. Since $\mathcal{T}(f)=f$, we have
    \[
        \left\|\mathcal{T}(h_k)-\mathcal{T}(f)\right\|_{\mathcal{Y}}
        =
        \left\|\mathcal{T}(h_k)-f\right\|_{\mathcal{Y}}
        \leq
        L\left\|h_k-f\right\|_{\mathcal{X}}
        \to 0.
    \]
    Thus, $\mathcal{T}$ is continuous at $f$ as a map from $\mathcal{X}$ to $\mathcal{Y}$.

    For~\ref{lem_implication_item:2}, let $L<\infty$ be a global Lipschitz constant of $\mathcal{T}$ from $\mathcal{X}$ to $\mathcal{Y}$. For any $h\in\mathcal{X}$ and $f\in\mathcal{F}_{\mathcal{X}}$, $\mathcal{F}_{\mathcal{X}}$-exactness gives $\mathcal{T}(f)=f$, and hence
    \[
        \left\|\mathcal{T}(h)-f\right\|_{\mathcal{Y}}
        =
        \left\|\mathcal{T}(h)-\mathcal{T}(f)\right\|_{\mathcal{Y}}
        \leq
        L\left\|h-f\right\|_{\mathcal{X}}.
    \]
    Thus, $\mathcal{T}$ is $\mathcal{F}_{\mathcal{X}}$-relatively Lipschitz from $\mathcal{X}$ to $\mathcal{Y}$.
\end{proof}
\begin{definition}[Target-to-reference-image excess] \label{def:reference_image_excess}
    Let $\left(\mathcal{X},\left\|\cdot\right\|_{\mathcal{X}}\right)$ and $\left(\mathcal{Y},\left\|\cdot\right\|_{\mathcal{Y}}\right)$ be normed function spaces with $\mathcal{X}\subset\mathcal{Y}$. Let $\mathcal{F}_{\mathcal{Y}}\subset\mathcal{Y}$ be the set of feasible functions in the codomain, and define the feasible target class $\mathcal{F}_{\mathcal{X}} \coloneqq \mathcal{F}_{\mathcal{Y}}\cap\mathcal{X}$. Let $\mathcal{T}:\mathcal{X}\to\mathcal{Y}$ be an operator and let $\mathcal{D}\subset\mathcal{X}$ be a nonempty reference set. For $f\in\mathcal{F}_{\mathcal{X}}$, define the target-to-reference-image distance by
    \begin{equation}
        \rho_{\mathcal{T}}^{\mathcal{D}}(f) \coloneqq \operatorname{dist}_{\mathcal{Y}}\left(f,\mathcal{T}\left(\mathcal{D}\right)\right).
    \end{equation}
    Since the distance to a set equals the distance to its closure, an equivalent definition can be given as $\rho_{\mathcal{T}}^{\mathcal{D}}(f) \coloneqq \operatorname{dist}_{\mathcal{Y}}\left(f,\closure[\mathcal{Y}]{\mathcal{T}\left(\mathcal{D}\right)}\right)$.
    
    For a nonempty subset $\mathcal{A}\subset\mathcal{F}_{\mathcal{X}}$, define the
    target-to-reference-image excess by
    \begin{equation}
        \rho_{\mathcal{T}}^{\mathcal{D}}(\mathcal{A})
        \coloneqq
        \sup\limits_{f\in\mathcal{A}}
        \rho_{\mathcal{T}}^{\mathcal{D}}(f).
    \end{equation}
\end{definition}
\section{Characterization of Universal Approximation Preservation} \label{sec:ua_characterization}
We now present (i) under what conditions applying a correction operator preserves the ability of a raw neural network class to approximate feasible targets, and (ii) when such universal approximation-preserving operators exist. From here onward, the set of feasible functions in the codomain is denoted by $\mathcal{F}_{\mathcal{Y}}\subset \mathcal{Y}$, while the feasible target class actually approximated is $\mathcal{F}_{\mathcal{X}}\coloneqq \mathcal{F}_{\mathcal{Y}}\cap \mathcal{X}$. We first develop the operator-side theory: we characterize universal approximation preservation under continuous operators, and derive a hierarchy of increasingly verifiable sufficient conditions for universal approximation preservation. These results are complemented by an existence result. We then present a distinct feasible-set-side route based on semi-openness.
\subsection{Operator-side Characterization and Existence}\label{subsec:operator_side_conditions}
Many existing works on hard-constraining neural networks propose \emph{pointwise-local} correction operators that are exact on their feasible target classes. However, we prove that neither locality nor exactness is the essential feature behind preservation of universal approximation. Instead, the fundamental criterion is whether the image of the correction operator is rich enough to cover the feasible targets after taking closure in the codomain topology. We formalize this idea in Theorem~\ref{thm:reference_image_characterization}.

The intuition is as follows. Consider a fixed reference set $\mathcal{D}\subset\mathcal{X}$ on which the operator is continuous. If we denote the set of raw neural networks by $\mathcal{N}\subset\mathcal{X}$ which is dense in $\mathcal{X}$, any reference function $d\in\mathcal{D}$ can be approximated by raw neural networks. Continuity then implies that $\mathcal{T}(d)$ can be approximated by the corrected neural networks in $\mathcal{T}\left(\mathcal{N}\right)$. Thus, if the feasible target class is contained in the closure of $\mathcal{T}\left(\mathcal{D}\right)$, then the corrected neural network class approximates those targets. The \emph{target-to-reference-image excess} introduced in Definition~\ref{def:reference_image_excess} quantifies the ``uncontainedness'' of the feasible target class in the closure of $\mathcal{T}\left(\mathcal{D}\right)$, and hence quantifies the approximation gap between the corrected neural network class and the feasible target class.
\begin{theorem}[Characterization under continuity] \label{thm:reference_image_characterization}
    Let $\left(\mathcal{X},\left\|\cdot\right\|_{\mathcal{X}}\right)$ and $\left(\mathcal{Y},\left\|\cdot\right\|_{\mathcal{Y}}\right)$ be normed function spaces with $\mathcal{X}\subset\mathcal{Y}$. Let $\mathcal{F}_{\mathcal{Y}}\subset\mathcal{Y}$ be the set of feasible functions in the codomain, and define the feasible target class $\mathcal{F}_{\mathcal{X}} \coloneqq \mathcal{F}_{\mathcal{Y}}\cap\mathcal{X}$. Let $\mathcal{N}\subset\mathcal{X}$ be dense in $\mathcal{X}$. Let $\mathcal{D}\subset\mathcal{X}$ be a nonempty reference set, and suppose that the operator $\mathcal{T}:\mathcal{X}\to\mathcal{Y}$ is continuous at every $d\in\mathcal{D}$ as a map $\mathcal{X}\to\mathcal{Y}$. Then the following statements~\ref{thm_reference_image_characterization_item:i}--\ref{thm_reference_image_characterization_item:iv} hold.
    \begin{enumerate}[label=(\roman*),ref=(\roman*)]
        \item \label{thm_reference_image_characterization_item:i} The closed image of the reference set is contained in the closure of the corrected neural network class:
        \begin{equation}
            \closure[\mathcal{Y}]{\mathcal{T}\left(\mathcal{D}\right)}
            \subset
            \closure[\mathcal{Y}]{\mathcal{T}\left(\mathcal{N}\right)}.
        \end{equation}

        \item \label{thm_reference_image_characterization_item:ii} For every nonempty target subset $\mathcal{A}\subset\mathcal{F}_{\mathcal{X}}$,
        \begin{equation}
            \sup\limits_{f\in\mathcal{A}}
            \operatorname{dist}_{\mathcal{Y}}
            \left(
                f,
                \closure[\mathcal{Y}]{\mathcal{T}\left(\mathcal{N}\right)}
            \right)
            \leq
            \rho_{\mathcal{T}}^{\mathcal{D}}(\mathcal{A}).
        \end{equation}

        \item \label{thm_reference_image_characterization_item:iii}
        \begin{equation}
            \rho_{\mathcal{T}}^{\mathcal{D}}(\mathcal{A})=0 \quad\Longrightarrow\quad \mathcal{A} \subset \closure[\mathcal{Y}]{\mathcal{T}\left(\mathcal{N}\right)}.
        \end{equation}

        \item \label{thm_reference_image_characterization_item:iv} If $\mathcal{A}\subset\mathcal{D}$, then
        \begin{equation}
            \rho_{\mathcal{T}}^{\mathcal{D}}(\mathcal{A})
            \leq
            \sup\limits_{f\in\mathcal{A}}
            \left\|\mathcal{T}(f)-f\right\|_{\mathcal{Y}},
        \end{equation}
        and hence
        \begin{equation}
            \sup\limits_{f\in\mathcal{A}}
            \operatorname{dist}_{\mathcal{Y}}
            \left(
                f,
                \closure[\mathcal{Y}]{\mathcal{T}\left(\mathcal{N}\right)}
            \right)
            \leq
            \sup\limits_{f\in\mathcal{A}}
            \left\|\mathcal{T}(f)-f\right\|_{\mathcal{Y}}.
        \end{equation}
    \end{enumerate}

    Moreover, suppose that
    \begin{equation}
        \mathcal{T}\left(\mathcal{N}\right)
        \subset
        \closure[\mathcal{Y}]{\mathcal{T}\left(\mathcal{D}\right)}
    \end{equation}
    holds. Then the following statements~\ref{thm_reference_image_characterization_item:v}--\ref{thm_reference_image_characterization_item:vii} hold.
    \begin{enumerate}[label=(\roman*),ref=(\roman*),start=5]
        \item \label{thm_reference_image_characterization_item:v} The closures of the images coincide:
        \begin{equation}
            \closure[\mathcal{Y}]{\mathcal{T}\left(\mathcal{N}\right)}
            =
            \closure[\mathcal{Y}]{\mathcal{T}\left(\mathcal{D}\right)}.
        \end{equation}

        \item \label{thm_reference_image_characterization_item:vi} For every nonempty target subset $\mathcal{A}\subset\mathcal{F}_{\mathcal{X}}$,
        \begin{equation}
            \sup\limits_{f\in\mathcal{A}}
            \operatorname{dist}_{\mathcal{Y}}
            \left(
                f,
                \closure[\mathcal{Y}]{\mathcal{T}\left(\mathcal{N}\right)}
            \right)
            =
            \rho_{\mathcal{T}}^{\mathcal{D}}(\mathcal{A}).
        \end{equation}

        \item \label{thm_reference_image_characterization_item:vii}For every nonempty target subset $\mathcal{A}\subset\mathcal{F}_{\mathcal{X}}$,
        \begin{equation}
            \mathcal{A}
            \subset
            \closure[\mathcal{Y}]{\mathcal{T}\left(\mathcal{N}\right)}
            \qquad
            \Longleftrightarrow
            \qquad
            \rho_{\mathcal{T}}^{\mathcal{D}}(\mathcal{A})=0.
        \end{equation}
    \end{enumerate}
\end{theorem}
\begin{proof}
    We first prove (i). Fix $d\in\mathcal{D}$. Since $\mathcal{N}$ is dense in $\mathcal{X}$ and $d\in\mathcal{X}$, there exists a sequence $\hat{f}_j\in\mathcal{N}$ such that $\hat{f}_j\to d$ in $\mathcal{X}$. By continuity of $\mathcal{T}$ at $d$ as a map $\mathcal{X}\to\mathcal{Y}$, $\mathcal{T}\left(\hat{f}_j\right) \to \mathcal{T}(d)$ in $\mathcal{Y}$. Thus, it follows that $\mathcal{T}(d) \in \closure[\mathcal{Y}]{\mathcal{T}\left(\mathcal{N}\right)}$, and since $d\in\mathcal{D}$ was arbitrary, $\mathcal{T}\left(\mathcal{D}\right) \subset \closure[\mathcal{Y}]{\mathcal{T}\left(\mathcal{N}\right)}$. Taking $\mathcal{Y}$-closures gives $\closure[\mathcal{Y}]{\mathcal{T}\left(\mathcal{D}\right)} \subset \closure[\mathcal{Y}]{\mathcal{T}\left(\mathcal{N}\right)}$.

    We next prove~\ref{thm_reference_image_characterization_item:ii}. Let $\mathcal{A}\subset\mathcal{F}_{\mathcal{X}}$ be nonempty. The inclusion in~\ref{thm_reference_image_characterization_item:i} implies that, for every $f\in\mathcal{A}$,
    \begin{equation}
        \operatorname{dist}_{\mathcal{Y}}
        \left(
            f,
            \closure[\mathcal{Y}]{\mathcal{T}\left(\mathcal{N}\right)}
        \right)
        \leq
        \operatorname{dist}_{\mathcal{Y}}
        \left(
            f,
            \closure[\mathcal{Y}]{\mathcal{T}\left(\mathcal{D}\right)}
        \right)
        =
        \rho_{\mathcal{T}}^{\mathcal{D}}(f).
    \end{equation}
    Taking supremum over $f\in\mathcal{A}$ gives
    \begin{equation}
        \sup\limits_{f\in\mathcal{A}}
        \operatorname{dist}_{\mathcal{Y}}
        \left(
            f,
            \closure[\mathcal{Y}]{\mathcal{T}\left(\mathcal{N}\right)}
        \right)
        \leq
        \rho_{\mathcal{T}}^{\mathcal{D}}(\mathcal{A}).
    \end{equation}
    This proves~\ref{thm_reference_image_characterization_item:ii}. Statement~\ref{thm_reference_image_characterization_item:iii} follows immediately from~\ref{thm_reference_image_characterization_item:ii}, since the left-hand side is a supremum of nonnegative quantities and $\closure[\mathcal{Y}]{\mathcal{T}\left(\mathcal{N}\right)}$ is closed.

    We now prove~\ref{thm_reference_image_characterization_item:iv}. Suppose $\mathcal{A}\subset\mathcal{D}$. Then, for every $f\in\mathcal{A}$, we have $f\in\mathcal{D}$ and hence
    \begin{equation}
        \mathcal{T}(f)
        \in
        \mathcal{T}\left(\mathcal{D}\right)
        \subset
        \closure[\mathcal{Y}]{\mathcal{T}\left(\mathcal{D}\right)}.
    \end{equation}
    Therefore, by the definition of distance to a set,
    \begin{equation}
        \rho_{\mathcal{T}}^{\mathcal{D}}(f)
        =
        \operatorname{dist}_{\mathcal{Y}}
        \left(
            f,
            \closure[\mathcal{Y}]{\mathcal{T}\left(\mathcal{D}\right)}
        \right)
        \leq
        \left\|f-\mathcal{T}(f)\right\|_{\mathcal{Y}}.
    \end{equation}
    Taking supremum over $f\in\mathcal{A}$ gives
    \begin{equation}
        \rho_{\mathcal{T}}^{\mathcal{D}}(\mathcal{A})
        \leq
        \sup\limits_{f\in\mathcal{A}}
        \left\|\mathcal{T}(f)-f\right\|_{\mathcal{Y}}.
    \end{equation}
    Combining this inequality with~\ref{thm_reference_image_characterization_item:ii} proves the final bound in~\ref{thm_reference_image_characterization_item:iv}.

    We now move to~\ref{thm_reference_image_characterization_item:v}. The assumption $\mathcal{T}\left(\mathcal{N}\right) \subset \closure[\mathcal{Y}]{\mathcal{T}\left(\mathcal{D}\right)}$ implies $\closure[\mathcal{Y}]{\mathcal{T}\left(\mathcal{N}\right)} \subset \closure[\mathcal{Y}]{\mathcal{T}\left(\mathcal{D}\right)}$. Combining this with~\ref{thm_reference_image_characterization_item:i} yields $\closure[\mathcal{Y}]{\mathcal{T}\left(\mathcal{N}\right)} = \closure[\mathcal{Y}]{\mathcal{T}\left(\mathcal{D}\right)}$, which proves~\ref{thm_reference_image_characterization_item:v}.

    Statement~\ref{thm_reference_image_characterization_item:vi} follows directly from~\ref{thm_reference_image_characterization_item:v} and the definition of $\rho_{\mathcal{T}}^{\mathcal{D}}(\mathcal{A})$. Finally, since $\closure[\mathcal{Y}]{\mathcal{T}\left(\mathcal{N}\right)}$ is closed,~\ref{thm_reference_image_characterization_item:vi} implies~\ref{thm_reference_image_characterization_item:vii}.
\end{proof}
\begin{corollary} \label{cor:full_domain_reference}
    In the setting of Theorem~\ref{thm:reference_image_characterization}, suppose $\mathcal{D}=\mathcal{X}$ and $\mathcal{T}$ is continuous on all of $\mathcal{X}$. Then,
    \begin{equation}
        \mathcal{F}_{\mathcal{X}}
        \subset
        \closure[\mathcal{Y}]{\mathcal{T}\left(\mathcal{N}\right)}
        \qquad
        \Longleftrightarrow
        \qquad
        \rho_{\mathcal{T}}^{\mathcal{X}}\left(\mathcal{F}_{\mathcal{X}}\right)=0.
    \end{equation}
\end{corollary}
\begin{proof}
    If $\mathcal{D}=\mathcal{X}$, then $\mathcal{T}\left(\mathcal{N}\right) \subset \mathcal{T}\left(\mathcal{X}\right) \subset \closure[\mathcal{Y}]{\mathcal{T}\left(\mathcal{X}\right)} = \closure[\mathcal{Y}]{\mathcal{T}\left(\mathcal{D}\right)}$. Thus, the condition $\mathcal{T}\left(\mathcal{N}\right) \subset \closure[\mathcal{Y}]{\mathcal{T}\left(\mathcal{D}\right)}$ in Theorem~\ref{thm:reference_image_characterization} is automatically satisfied. The claim follows from item \textup{(vii)} of Theorem~\ref{thm:reference_image_characterization} with $\mathcal{A} = \mathcal{F}_{\mathcal{X}}$.
\end{proof}
Corollary~\ref{cor:full_domain_reference} gives the intrinsic operator-side characterization: under continuity on the full approximation space, universal approximation is preserved if and only if the feasible target class is contained in $\closure[\mathcal{Y}]{\mathcal{T}\left(\mathcal{X}\right)}$ (i.e., the operator's image covers the feasible targets up to closure). This statement does not require locality, exactness, or hard feasibility. However, directly verifying zero excess can be difficult to carry out. We therefore turn to more verifiable sufficient conditions.
\begin{corollary}[Hard feasibility, exactness, and target class continuity] \label{cor:hard_feas_exact_cont}
    Let $(\mathcal{X},\|\cdot\|_{\mathcal{X}})$ and $(\mathcal{Y},\|\cdot\|_{\mathcal{Y}})$ be normed function spaces with $\mathcal{X}\subset \mathcal{Y}$. Let $\mathcal{F}_{\mathcal{Y}}\subset \mathcal{Y}$ be the set of feasible functions in the codomain, and define the feasible target class $\mathcal{F}_{\mathcal{X}}\coloneqq \mathcal{F}_{\mathcal{Y}}\cap \mathcal{X}$. Let $\mathcal{N}\subset \mathcal{X}$ be a raw neural network class dense in $\mathcal{X}$. Suppose that an operator $\mathcal{T}:\mathcal{X} \to \mathcal{Y}$ is hard feasible with respect to $\mathcal{F}_{\mathcal{Y}}$, $\mathcal{F}_{\mathcal{X}}$-exact, and is continuous at every $f\in \mathcal{F}_{\mathcal{X}}$ as a map $\mathcal{X}\to \mathcal{Y}$. Then
    \begin{equation}
        \mathcal{T}(\mathcal{N})\subset \mathcal{F}_{\mathcal{Y}} \quad \text{and} \quad \mathcal{F}_{\mathcal{X}} \subset \closure[\mathcal{Y}]{\mathcal{T}(\mathcal{N})}.
    \end{equation}
    Equivalently, $\mathcal{T}\left(\mathcal{N}\right)$ universally approximates the feasible target class $\mathcal{F}_{\mathcal{X}}$ in the topology of $\mathcal{Y}$, while its outputs lie in the larger feasible class $\mathcal{F}_{\mathcal{Y}}$ (i.e., the constraints are satisfied by construction).
\end{corollary}
\begin{proof}
    Hard feasibility immediately gives $\mathcal{T}(\mathcal{N})\subset \mathcal{F}_{\mathcal{Y}}$. If $\mathcal{F}_{\mathcal{X}}=\emptyset$, the approximation claim is trivial. Otherwise, apply Theorem~\ref{thm:reference_image_characterization} with $\mathcal{D} = \mathcal{F}_{\mathcal{X}}$. By $\mathcal{F}_{\mathcal{X}}$-exactness, $\mathcal{T}\left(\mathcal{F}_{\mathcal{X}}\right) = \mathcal{F}_{\mathcal{X}}$ and hence $\rho_{\mathcal{T}}^{\mathcal{F}_{\mathcal{X}}}\left(\mathcal{F}_{\mathcal{X}}\right) = 0$. Item~\ref{thm_reference_image_characterization_item:iii} of Theorem~\ref{thm:reference_image_characterization} then gives $\mathcal{F}_{\mathcal{X}} \subset \closure[\mathcal{Y}]{\mathcal{T}\left(\mathcal{N}\right)}$.
\end{proof}
The preceding corollary corresponds to the choice $\mathcal{D}=\mathcal{F}_{\mathcal{X}}$ in Theorem~\ref{thm:reference_image_characterization}. This choice only requires continuity at feasible target functions, rather than continuity on all of $\mathcal{X}$. In return, the conclusion is obtained from a sufficient condition: exactness forces $\mathcal{T}\left(\mathcal{F}_{\mathcal{X}}\right) = \mathcal{F}_{\mathcal{X}}$, and hence the target-to-reference-image excess with reference set $\mathcal{F}_{\mathcal{X}}$ is zero. This exactness-based condition is often much easier to verify than the excess condition in Corollary~\ref{cor:full_domain_reference}. The next corollary gives a stronger condition that implies exactness and continuity.
\begin{corollary}[Hard feasibility and $\mathcal{F}_{\mathcal{X}}$-relative Lipschitzness] \label{cor:F_lip}
    Let $(\mathcal{X},\|\cdot\|_{\mathcal{X}})$ and $(\mathcal{Y},\|\cdot\|_{\mathcal{Y}})$ be normed function spaces with $\mathcal{X}\subset \mathcal{Y}$. Let $\mathcal{F}_{\mathcal{Y}}\subset \mathcal{Y}$ be the set of feasible functions in the codomain, and define the feasible target class $\mathcal{F}_{\mathcal{X}}\coloneqq \mathcal{F}_{\mathcal{Y}}\cap \mathcal{X}$. Let $\mathcal{N}\subset \mathcal{X}$ be dense in $\mathcal{X}$. Suppose that an operator $\mathcal{T}:\mathcal{X}\to \mathcal{Y}$ is hard feasible with respect to $\mathcal{F}_{\mathcal{Y}}$, and is $\mathcal{F}_{\mathcal{X}}$-relatively Lipschitz from $\mathcal{X}$ to $\mathcal{Y}$. Then
    \begin{equation}
        \mathcal{T}(\mathcal{N})\subset \mathcal{F}_{\mathcal{Y}} \quad \text{and} \quad \mathcal{F}_{\mathcal{X}}\subset \closure[\mathcal{Y}]{\mathcal{T}(\mathcal{N})}.
    \end{equation}
\end{corollary}
\begin{proof}
    By Lemma~\ref{lem:implications}, $\mathcal{F}_{\mathcal{X}}$-relative Lipschitzness from $\mathcal{X}$ to $\mathcal{Y}$ implies $\mathcal{F}_{\mathcal{X}}$-exactness and continuity at every $f\in\mathcal{F}_{\mathcal{X}}$ as a map $\mathcal{X}\to\mathcal{Y}$. Together with hard feasibility, all hypotheses of Corollary~\ref{cor:hard_feas_exact_cont} are satisfied. This proves the claim.
\end{proof}
Even stronger sufficient conditions than $\mathcal{F}_{\mathcal{X}}$-relative Lipschitzness can be obtained by combining hard feasibility with the conditions in item~\ref{lem_implication_item:2} of Lemma~\ref{lem:implications}.

\paragraph{Pointwise verification.} While the conditions in Corollaries~\ref{cor:hard_feas_exact_cont} and~\ref{cor:F_lip} allow to circumvent the need of checking target-to-reference-image excess, they are still operator-level conditions on $\mathcal{T}$ as a map between function spaces. The next result gives a more direct verification method for \emph{pointwise output-value constraints}: constraints for which feasibility is specified by assigning to each input $s\in S$ a set $C(s)\subset\mathbb{R}^m$ of feasible output values, so that a function $g$ is feasible when $g(s)\in C(s)$ for every $s\in S$. With an additional assumption that the correction rule is pointwise-local, the infinite-dimensional operator-side conditions reduce to a finite-dimensional inequality.
\begin{theorem}[Pointwise-local correction for pointwise output-value constraints] \label{thm:pointwise_verification}
    For each $s\in S$, let $C(s)\subset\mathbb{R}^m$ be a nonempty set of feasible output values. Fix an arbitrary norm $\|\cdot\|_\star$ on $\mathbb{R}^m$, and let $\mathcal{X}\subset \mathcal{Y}\subset B\left(S;\mathbb{R}^m\right)$ be function spaces equipped with the supremum norm $\|\cdot\|_{\infty,\star}$. Define
    \begin{equation}
        \mathcal{F}_{\mathcal{Y}} \coloneqq \left\{g\in\mathcal{Y}:g(s)\in C(s),\ \forall s\in S\right\},
    \end{equation}
    and the feasible target class $\mathcal{F}_{\mathcal{X}} \coloneqq \mathcal{F}_{\mathcal{Y}}\cap\mathcal{X}$. Let $\mathcal{N}\subset\mathcal{X}$ be dense in $\mathcal{X}$ with respect to $\|\cdot\|_{\infty,\star}$.

    Suppose there exists a correction rule $\Pi:S\times\mathbb{R}^m\to\mathbb{R}^m$ which induces a well-defined operator $\mathcal{T}_\Pi:\mathcal{X}\to\mathcal{Y}$ by
    \begin{equation}
        (\mathcal{T}_\Pi h)(s)=\Pi(s,h(s)).\footnote{Here, $s$ is not an additional input to the function-space operator $\mathcal{T}_\Pi$; it is the evaluation variable of the output function $\mathcal{T}_\Pi h$.}
    \end{equation}
    Assume that
    \begin{equation}
        \Pi(s,y)\in C(s),
        \qquad
        \forall s\in S,\ \forall y\in\mathbb{R}^m,
    \end{equation}
    and that there exists $L<\infty$ such that
    \begin{equation}
        \left\|\Pi(s,y)-z\right\|_\star
        \leq
        L\left\|y-z\right\|_\star,
        \qquad
        \forall s\in S,\ \forall y\in\mathbb{R}^m,\ \forall z\in C(s).
    \end{equation}
    Then
    \begin{equation}
        \mathcal{T}_\Pi(\mathcal{N})\subset\mathcal{F}_{\mathcal{Y}} \quad \text{and} \quad \mathcal{F}_{\mathcal{X}} \subset \closure[\mathcal{Y}]{\mathcal{T}_\Pi(\mathcal{N})}.
    \end{equation}
    Equivalently, every function in $\mathcal{F}_{\mathcal{X}}$ can be approximated arbitrarily well by the corrected outputs $\mathcal{T}_\Pi(\mathcal{N})$ with respect to the $\mathcal{Y}$-topology. Moreover, $\mathcal{T}_\Pi$ is pointwise-local, and therefore germ-local.
\end{theorem}
\begin{proof}
    For every $h\in\mathcal{X}$ and $s\in S$, $\left(\mathcal{T}_\Pi h\right)(s)=\Pi(s,h(s))\in C(s)$. Hence, $\mathcal{T}_\Pi h\in\mathcal{F}_{\mathcal{Y}}$, and in particular $\mathcal{T}_\Pi\left(\mathcal{N}\right)\subset\mathcal{F}_{\mathcal{Y}}$.

    Next, we verify $\mathcal{F}_{\mathcal{X}}$-relative Lipschitzness from $\mathcal{X}$ to $\mathcal{Y}$. Let $h\in\mathcal{X}$ and $f\in\mathcal{F}_{\mathcal{X}}$. Since $f(s)\in C(s)$ for every $s\in S$, the pointwise relative Lipschitz condition gives
    \begin{equation}
        \left\|(\mathcal{T}_\Pi h)(s)-f(s)\right\|_\star = \left\|\Pi(s,h(s))-f(s)\right\|_\star \leq L\left\|h(s)-f(s)\right\|_\star.
    \end{equation}
    Taking supremum over $s\in S$, and using that both $\mathcal{X}$ and $\mathcal{Y}$ are equipped with the same supremum norm, we obtain
    \begin{equation}
        \left\|\mathcal{T}_\Pi h-f\right\|_{\mathcal{Y}}
        =
        \left\|\mathcal{T}_\Pi h-f\right\|_{\infty,\star}
        \leq
        L\left\|h-f\right\|_{\infty,\star}
        =
        L\left\|h-f\right\|_{\mathcal{X}}.
    \end{equation}
    Corollary~\ref{cor:F_lip} therefore implies $\mathcal{F}_{\mathcal{X}} \subset \closure[\mathcal{Y}]{\mathcal{T}_\Pi(\mathcal{N})}$.

    It remains to verify locality. If $h(s)=g(s)$, then
    \begin{equation}
        (\mathcal{T}_\Pi h)(s)
        =
        \Pi(s,h(s))
        =
        \Pi(s,g(s))
        =
        (\mathcal{T}_\Pi g)(s).
    \end{equation}
    Hence, $\mathcal{T}_\Pi$ is pointwise-local. It follows immediately from the definition that pointwise-locality implies germ-locality.
\end{proof}
In the special case $\mathcal{X}=\mathcal{Y}=C\left(S;\mathbb{R}^m\right)$, Theorem~\ref{thm:pointwise_verification} states that the corrected class is dense in the entire feasible class. In the larger-codomain case, for instance $\mathcal{X}=C(S;\mathbb{R}^m)$ and $\mathcal{Y}=B(S;\mathbb{R}^m)$, it does not claim that $\mathcal{T}_\Pi(\mathcal{N})$ is dense in the entire space $\mathcal{F}_{\mathcal{Y}}$, which may contain discontinuous functions. It only claims that the intended target class $\mathcal{F}_{\mathcal{X}}=\mathcal{F}_{\mathcal{Y}}\cap\mathcal{X}$ is contained in the $\mathcal{Y}$-closure of $\mathcal{T}_\Pi(\mathcal{N})$. Thus, the functions being approximated remain in the raw approximation space, while the corrected approximants may live in the larger codomain.

In Theorem~\ref{thm:pointwise_verification}, let us refer to the finite-dimensional condition
\begin{equation}
    \left\|\Pi(s,y)-z\right\|_\star
    \leq
    L\left\|y-z\right\|_\star,
    \qquad
    \forall s\in S,\ \forall y\in\mathbb{R}^m,\ \forall z\in C(s),
\end{equation}
as \textbf{pointwise relative Lipschitzness}\footnote{We call this condition \emph{pointwise relative Lipschitzness} because the comparison is made at each fixed input $s$ against feasible output values $z\in C(s)$.} of $\Pi$ with respect to the feasible output-value sets $C(s)$.  This condition is often easier to check than the $\mathcal{F}_{\mathcal{X}}$-relative Lipschitzness of $\mathcal{T}_\Pi$, which is an operator-level condition.
\begin{remark}[Quantitative preservation of approximation bounds] \label{rem:quantitative_approximation}
    Although pointwise relative Lipschitzness is not necessary for universal approximation preservation, any such correction rule possesses a favorable consequence\textemdash{}particularly in quantitative control of approximation error beyond the dense-class setting. In the setting of Theorem~\ref{thm:pointwise_verification}, substituting $y=h(s)$ and $z=f(s)$ and taking supremum over $s\in S$ gives
    \begin{equation} \label{eq:relative_lip_individual_approximation}
        \|\mathcal{T}_\Pi h-f\|_{\mathcal{Y}}\leq L\|h-f\|_{\mathcal{X}}, \qquad \forall h\in\mathcal{X},\ \forall f\in\mathcal{F}_{\mathcal{X}}.
    \end{equation}
    Consequently, for any nonempty raw class $\mathcal{H}\subseteq\mathcal{X}$, taking infimum over $h\in\mathcal{H}$ yields
    \begin{equation} \label{eq:relative_lip_class_approximation}
        \operatorname{dist}_{\mathcal{Y}}\left(f,\mathcal{T}_\Pi(\mathcal{H})\right)\leq L\operatorname{dist}_{\mathcal{X}}(f,\mathcal{H}), \qquad \forall f\in\mathcal{F}_{\mathcal{X}}.
    \end{equation}
    Note that no density assumption on $\mathcal{H}$ is needed, and that the right-hand side of \eqref{eq:relative_lip_class_approximation} is the approximation error of the raw class scaled by $L$. This relates the approximation accuracy of the corrected class to that of the raw class $\mathcal{H}$, which may consist of networks with a fixed architecture or a prescribed parameter budget.

    For example, consider ReLU networks approximating $\alpha$-H\"older functions on $[0,1]^n$ as described above. Standard results suggest supremum-norm error $O(P^{-\alpha/n})$~\citep[Proposition~1]{yarotsky2018optimal} where $P$ counts weights and biases. Let us denote the set of such networks as $\mathcal{H}_P$. Since $L$ is independent of $P$, any approximation-error upper bound for $\mathcal{H}_P$ transfers to $\mathcal{T}_\Pi(\mathcal{H}_P)$ up to the same factor $L$, i.e., for constants $M_f,r>0$ independent of $P$,
    \begin{equation} \label{eq:relative_lip_parameter_rate}
        \operatorname{dist}_{\mathcal{X}}(f,\mathcal{H}_P)\leq M_fP^{-r}
        \quad\Longrightarrow\quad
        \operatorname{dist}_{\mathcal{Y}}\left(f,\mathcal{T}_\Pi(\mathcal{H}_P)\right)\leq LM_fP^{-r}.
    \end{equation}
    Thus, the correction does not worsen the approximation-rate upper bound with respect to the raw parameter budget. A budget $P>(LM_f/\rho)^{1/r}$ suffices for corrected accuracy $\rho>0$, retaining the same $\rho^{-1/r}$ scaling as the sufficient raw budget obtained from the original bound. In Section~\ref{sec:finite_iter_methods}, we examine whether this approximation control can be maintained uniformly over iterative application of operators.
\end{remark}

A stronger yet familiar sufficient condition is uniform Lipschitzness in the output argument together with exactness: if, for some $L<\infty$,
\begin{equation}
    \left\|\Pi(s,y_1)-\Pi(s,y_2)\right\|_\star \leq L\left\|y_1-y_2\right\|_\star, \qquad \forall s\in S,\ \forall y_1,y_2\in\mathbb{R}^m,
\end{equation}
and
\begin{equation}
    \Pi(s,z)=z, \qquad \forall s\in S,\ \forall z\in C(s),
\end{equation}
then, for every $z\in C(s)$,
\begin{equation}
    \left\|\Pi(s,y)-z\right\|_\star = \left\|\Pi(s,y)-\Pi(s,z)\right\|_\star \leq L\left\|y-z\right\|_\star.
\end{equation}
Hence, uniform pointwise Lipschitzness and pointwise exactness together imply pointwise relative Lipschitzness.

The implication chain can be summarized as follows:
\begin{align}
        & \left[
        \begin{array}{c}
            \Pi(s,\cdot)\ \textrm{is uniformly Lipschitz in its second argument} \\
            \Pi(s,z)=z\quad \forall z\in C(s)
        \end{array}
        \right] \\
        & \qquad\Longrightarrow\quad \textrm{pointwise relative Lipschitzness of }\Pi \\
        & \qquad\Longrightarrow\quad \mathcal{F}_{\mathcal{X}}\textrm{-relative Lipschitzness of }\mathcal{T}_\Pi:\mathcal{X}\to\mathcal{Y} \\
        & \qquad\Longrightarrow\quad \mathcal{T}_\Pi\textrm{ is continuous at every }f\in\mathcal{F}_{\mathcal{X}} \textrm{ as a map }\mathcal{X}\to\mathcal{Y} \textrm{ and is }\mathcal{F}_{\mathcal{X}}\textrm{-exact}.
\end{align}
The second implication follows by taking the supremum over $s\in S$: for every $h\in\mathcal{X}$ and $f\in\mathcal{F}_{\mathcal{X}}$, we have $f(s)\in C(s)$ for all $s$, and hence
\begin{equation}
    \left\|\mathcal{T}_\Pi h-f\right\|_{\mathcal{Y}}
    \leq
    L\left\|h-f\right\|_{\mathcal{X}},
\end{equation}
because $\mathcal{X}$ and $\mathcal{Y}$ are equipped with the same supremum norm in Theorem~\ref{thm:pointwise_verification}. The last implication is Lemma~\ref{lem:implications}.

Combining the feasibility condition
\begin{equation}
    \Pi(s,y)\in C(s),
    \qquad
    \forall s\in S,\ \forall y\in\mathbb{R}^m,
\end{equation}
(which implies $\mathcal{T}_\Pi(\mathcal{X})\subset\mathcal{F}_{\mathcal{Y}}$) with any of the conditions in the implication hierarchy yields
\begin{equation}
    \mathcal{T}_\Pi(\mathcal{N})\subset\mathcal{F}_{\mathcal{Y}} \quad \text{and} \quad \mathcal{F}_{\mathcal{X}} \subset \closure[\mathcal{Y}]{\mathcal{T}_\Pi(\mathcal{N})}.
\end{equation}

\paragraph{Existence for pointwise output-value constraints.} The preceding results verify universal approximation preservation for a given correction operator. We next ask whether an operator satisfying the conditions of Theorem~\ref{thm:pointwise_verification} necessarily exists. When the corrected outputs are allowed to belong to $B(S;\mathbb{R}^m)$ and the sets of feasible output values $C(s)$ are nonempty and closed, a nearest-point selection gives an affirmative answer.
\begin{theorem}\label{thm:closed_pointwise_existence}
    For each $s\in S$, let $C(s)\subseteq\mathbb{R}^m$ be a nonempty closed set of feasible output values. Fix an arbitrary norm $\|\cdot\|_\star$ on $\mathbb{R}^m$, and let $\mathcal{X}\coloneqq C(S;\mathbb{R}^m)$ and $\mathcal{Y}\coloneqq B(S;\mathbb{R}^m)$, where both spaces are equipped with the supremum norm $\|\cdot\|_{\infty,\star}$. Define
    \begin{equation}
        \mathcal{F}_{\mathcal{Y}}\coloneqq\left\{g\in\mathcal{Y}:g(s)\in C(s),\ \forall s\in S\right\},\qquad \mathcal{F}_{\mathcal{X}}\coloneqq\mathcal{F}_{\mathcal{Y}}\cap\mathcal{X},
    \end{equation}
    and suppose $\mathcal{F}_{\mathcal{Y}}$ is nonempty. Let $\mathcal{N}\subseteq\mathcal{X}$ be dense in $\mathcal{X}$.

    Then there exists a correction rule $\Pi:S\times\mathbb{R}^m\to\mathbb{R}^m$ inducing a pointwise-local operator
    \begin{equation}
        \mathcal{T}_\Pi:\mathcal{X}\to\mathcal{Y},\qquad (\mathcal{T}_\Pi h)(s)\coloneqq\Pi(s,h(s)),
    \end{equation}
    such that $\mathcal{T}_\Pi$ is hard feasible with respect to $\mathcal{F}_{\mathcal{Y}}$ and $\mathcal{T}_\Pi(\mathcal{N})$ universally approximates $\mathcal{F}_{\mathcal{X}}$ in the $\mathcal{Y}$-topology.
\end{theorem}
\begin{proof}
    Since $C(s)$ is nonempty and closed, and $\mathbb{R}^m$ is finite-dimensional, the distance from every $y\in\mathbb{R}^m$ to $C(s)$ is attained with a minimizer in $C(s)$. Hence, for each $y$, choose $\pi_s(y) \in \operatorname*{argmin}\limits_{w\in C(s)}\|y-w\|_\star$. For every $z\in C(s)$, it follows that $\|\pi_s(y)-y\|_\star=\operatorname{dist}(y,C(s))\leq\|y-z\|_\star$. By the triangle inequality,
    \begin{equation}
        \|\pi_s(y)-z\|_\star\leq\|\pi_s(y)-y\|_\star+\|y-z\|_\star\leq2\|y-z\|_\star
    \end{equation}
    Fix one such nearest-point selection $\pi_s$ for each $s\in S$, and define $\Pi(s,y)\coloneqq\pi_s(y)$.
    
    Now choose $f_0\in\mathcal{F}_{\mathcal{Y}}$. For every $h\in\mathcal{X}$ and every $s\in S$, we have $f_0(s)\in C(s)$, and hence
    \begin{equation}
        \|(\mathcal{T}_\Pi h)(s)-f_0(s)\|_\star\leq2\|h(s)-f_0(s)\|_\star.
    \end{equation}
    Since $h$ and $f_0$ are bounded, the right-hand side is uniformly bounded over $s\in S$. Hence, the induced operator $\mathcal{T}_\Pi$ takes values in $\mathcal{Y}=B(S;\mathbb{R}^m)$, and is a well-defined operator from $\mathcal{X}$ to $\mathcal{Y}$. Moreover, since $\pi_s$ takes values in $C(s)$, hard-feasibility is satisfied.

    Therefore, Theorem~\ref{thm:pointwise_verification} applies with $L=2$, and yields $\mathcal{F}_{\mathcal{X}}\subseteq\closure[\mathcal{Y}]{\mathcal{T}_\Pi(\mathcal{N})}$.
\end{proof}
The construction in Theorem~\ref{thm:closed_pointwise_existence} gives a quantitative existence guarantee beyond universal approximation. Since its pointwise relative Lipschitz constant may be chosen as $L=2$, Remark~\ref{rem:quantitative_approximation} yields
\begin{equation} \label{eq:existence_class_approximation}
    \operatorname{dist}_{\mathcal{Y}}\left(f,\mathcal{T}_\Pi(\mathcal{H})\right)\leq 2\operatorname{dist}_{\mathcal{X}}(f,\mathcal{H}), \qquad \forall f\in\mathcal{F}_{\mathcal{X}},
\end{equation}
for every nonempty raw class $\mathcal{H}\subseteq\mathcal{X}$, without requiring density. The factor $2$ is independent of the raw class, the output dimension, and the geometry of $C(s)$. Thus, the construction preserves any available raw approximation bound up to the universal factor $2$, independently of the raw parameter budget. In particular, whenever an algebraic parameter--accuracy bound is available, its exponent is preserved as explained in Remark~\ref{rem:quantitative_approximation}.

The existence result in Theorem~\ref{thm:closed_pointwise_existence}, however, does not provide a concrete construction that is computationally tractable or architecturally realizable. While there exist prior works that construct a correction rule through a nearest-point projection~(\cite{manek2019learning,min2023}), the optimization problem $\operatorname*{argmin}\limits_{w\in C(s)}\|y-w\|_\star$ is generally intractable. Thus, it should be interpreted as a theoretical existence result asserting that \emph{for pointwise output-value constraints, hard-enforcing itself does not create fundamental obstruction in universal approximation}. However, in Section~\ref{sec:rigidity}, we present multiple instances of constraints which hard-enforcing by pointwise corrections causes obstruction in universal approximation.
\subsection{Semi-open Feasible Sets} \label{subsec:semi_open_feasible}
The preceding subsection developed operator-side conditions for preservation of universal approximation, and existence of a pointwise-local correction operator satisfying those conditions. In that route, a feasible target $f_\star\in\mathcal{F}_{\mathcal{X}}$ is approximated as $f_\star \approx \mathcal{T}\left(\hat{f}\right)$, where $\hat{f} \in \mathcal{N}$ is not necessarily feasible. Thus, universal approximation is achieved by $\mathcal{T}\left(\mathcal{N}\right) = \mathcal{T}\left(\mathcal{N} \cap \mathcal{F}_{\mathcal{X}}\right) \cup \mathcal{T}\left(\mathcal{N} \setminus \mathcal{F}_{\mathcal{X}}\right)$ where the latter term is the contribution from originally infeasible approximants. Thus, universal approximation may rely on outputs obtained by correcting originally infeasible raw approximants, and properties of the correction operator away from the feasible class, such as ambient continuity, relative Lipschitzness, or pointwise error bounds, enter the analysis.

This subsection considers a different route. Instead of relying on the correction of infeasible approximants, we ask whether the raw neural network class already contains enough feasible functions. Since the raw network class $\mathcal{N}$ is already dense in $\mathcal{X}$, suppose that the raw networks that are already feasible, $\mathcal{N}\cap\mathcal{F}_{\mathcal{X}}$, are themselves dense in the feasible target class. Assume also that the correction operator is exact on $\mathcal{F}_{\mathcal{X}}$. A tempting intuition is the following: the set of raw networks that are already feasible\textemdash{}which remains unaltered by the correction operator\textemdash{}might be sufficient for universally approximating the feasible target class $\mathcal{F}_{\mathcal{X}}$. If this were true, then exactness alone would suffice, and the operator's behavior outside $\mathcal{F}_{\mathcal{X}}$ would be irrelevant for universal approximation.

This intuition is not valid for an arbitrary feasible class because density of $\mathcal{N}$ in $\mathcal{X}$ does not by itself imply density of $\mathcal{N}\cap\mathcal{F}_{\mathcal{X}}$ in $\mathcal{F}_{\mathcal{X}}$. However, when we can impose geometric conditions on the feasible class, this intuition can become valid, and exactness alone suffices for universal approximation. The purpose of this subsection is to identify such geometric condition on the feasible target class that guarantees the density of $\mathcal{N}\cap\mathcal{F}_{\mathcal{X}}$ in $\mathcal{F}_{\mathcal{X}}$. 

The condition we identify is semi-openness of the feasible target class. This is most relevant for inequality-type constraints whose feasible classes have a nontrivial ambient interior, such as positivity, box constraints, or pointwise inequalities with a Slater-type margin. In contrast, equality constraints and lower-dimensional feasible sets typically have empty ambient interior, so the operator-side conditions from the previous subsection remain the more relevant route for those settings.
\begin{definition} \label{def:semi_open_feasible}
    Let $\left(\mathcal{X},\|\cdot\|_{\mathcal{X}}\right)$ and $\left(\mathcal{Y},\|\cdot\|_{\mathcal{Y}}\right)$ be normed function spaces with $\mathcal{X}\subset\mathcal{Y}$. Let $\mathcal{F}_{\mathcal{Y}}\subset\mathcal{Y}$ be the set of feasible functions in the codomain, and define the feasible target class $\mathcal{F}_{\mathcal{X}}\coloneqq \mathcal{F}_{\mathcal{Y}}\cap \mathcal{X}$. The feasible target class is said to be \emph{semi-open in $\mathcal{X}$} if
    \begin{equation}
        \mathcal{F}_{\mathcal{X}} \subset \closure[\mathcal{X}]{\interior[\mathcal{X}]{\mathcal{F}_{\mathcal{X}}}}.
    \end{equation}
    In other words, every function in $\mathcal{F}_{\mathcal{X}}$ can be approximated arbitrarily well, in the topology of $\mathcal{X}$, by functions lying in the interior of $\mathcal{F}_{\mathcal{X}}$.
\end{definition}
\begin{lemma} \label{lem:semi_open}
    Under the assumptions of Definition~\ref{def:semi_open_feasible}, let $\mathcal{N}\subset\mathcal{X}$ be dense in $\mathcal{X}$. If $\mathcal{F}_{\mathcal{X}}$ is semi-open in $\mathcal{X}$, then $\mathcal{N}\cap\mathcal{F}_{\mathcal{X}}$ is dense in $\mathcal{F}_{\mathcal{X}}$ with respect to the topology of $\mathcal{X}$. %In other words, already-feasible functions in $\mathcal{N}$ are sufficient for universally approximating the feasible target class $\mathcal{F}_{\mathcal{X}}$ in the $\mathcal{X}$-topology.
\end{lemma}
\begin{proof}
    Fix $f_\star\in\mathcal{F}_{\mathcal{X}}$ and $\varepsilon>0$. Since $\mathcal{F}_{\mathcal{X}}$ is semi-open in $\mathcal{X}$, we have $f_\star \in \closure[\mathcal{X}]{\interior[\mathcal{X}]{\mathcal{F}_{\mathcal{X}}}}$. Hence, there exists $g\in\interior[\mathcal{X}]{\mathcal{F}_{\mathcal{X}}}$ such that $\left\|g-f_\star\right\|_{\mathcal{X}}<\frac{\varepsilon}{2}$. Since $g\in\interior[\mathcal{X}]{\mathcal{F}_{\mathcal{X}}}$, there exists $r>0$ such that $B_{\mathcal{X}}(g,r) \subset \interior[\mathcal{X}]{\mathcal{F}_{\mathcal{X}}} \subset \mathcal{F}_{\mathcal{X}}$. By density of $\mathcal{N}$ in $\mathcal{X}$, choose $\hat{f}\in\mathcal{N}$ such that $\left\|\hat{f} - g\right\|_{\mathcal{X}} < \min\left\{r,\frac{\varepsilon}{2}\right\}$. Then $\hat{f}\in B_{\mathcal{X}}(g,r)\subset\mathcal{F}_{\mathcal{X}}$, so $\hat{f}\in\mathcal{N}\cap\mathcal{F}_{\mathcal{X}}$. Moreover,
    \begin{equation}
        \left\|\hat{f}-f_\star\right\|_{\mathcal{X}} \leq \left\|\hat{f}-g\right\|_{\mathcal{X}} + \left\|g-f_\star\right\|_{\mathcal{X}} < \varepsilon.
    \end{equation}
    Thus, $\mathcal{N}\cap\mathcal{F}_{\mathcal{X}}$ is dense in $\mathcal{F}_{\mathcal{X}}$ with respect to the topology of $\mathcal{X}$.
\end{proof}
%
% The continuity assumption in Theorem~\ref{thm:semi_open_feasible_image} is weaker than ambient continuity of $\mathcal{T}$ at feasible target functions. It only requires continuity of the restricted map $\mathcal{T}|_{\mathcal{F}_{\mathcal{X}}}: \mathcal{F}_{\mathcal{X}}\to\mathcal{Y}$, where $\mathcal{F}_{\mathcal{X}}$ carries the subspace topology inherited from $\mathcal{X}$. This condition is implied if $\mathcal{T}$ is continuous at every $f\in\mathcal{F}_{\mathcal{X}}$ as a map $\mathcal{X}\to\mathcal{Y}$, since the inclusion $\mathcal{F}_{\mathcal{X}}\hookrightarrow\mathcal{X}$ is continuous by definition of the subspace topology.
%
\begin{theorem}[Universal approximation by already-feasible networks] \label{thm:semi_open_exact}
    Let $\left(\mathcal{X},\left\|\cdot\right\|_{\mathcal{X}}\right)$ and $\left(\mathcal{Y},\left\|\cdot\right\|_{\mathcal{Y}}\right)$ be normed function spaces with $\mathcal{X}\subset\mathcal{Y}$, and assume that the inclusion map $\iota:\mathcal{X}\hookrightarrow\mathcal{Y}$ is continuous. Let $\mathcal{F}_{\mathcal{Y}}\subset\mathcal{Y}$ be the set of feasible functions in the codomain, and define the feasible target class $\mathcal{F}_{\mathcal{X}} \coloneqq \mathcal{F}_{\mathcal{Y}}\cap\mathcal{X}$. Let $\mathcal{N}\subset\mathcal{X}$ be dense in $\mathcal{X}$, and suppose $\mathcal{F}_{\mathcal{X}}$ is semi-open in $\mathcal{X}$. If an operator $\mathcal{T}:\mathcal{X}\to\mathcal{Y}$ is $\mathcal{F}_{\mathcal{X}}$-exact, then
    \begin{equation}
        \mathcal{F}_{\mathcal{X}}
        \subset
        \closure[\mathcal{Y}]{\mathcal{N}\cap\mathcal{F}_{\mathcal{X}}} \subset \closure[\mathcal{Y}]{\mathcal{T}\left(\mathcal{N}\right)}.
    \end{equation}
    Hence, already-feasible subclass $\mathcal{N}\cap\mathcal{F}_{\mathcal{X}}$ and the corrected class $\mathcal{T}\left(\mathcal{N}\right)$ universally approximate $\mathcal{F}_{\mathcal{X}}$ in the $\mathcal{Y}$-topology respectively. Consequently, if $\mathcal{T}$ is feasible-valued with respect to $\mathcal{F}_{\mathcal{Y}}$, then the corrected class $\mathcal{T}\left(\mathcal{N}\right)$ is feasible by construction and universally approximates $\mathcal{F}_{\mathcal{X}}$ in the $\mathcal{Y}$-topology.
\end{theorem}
\begin{proof}
    If $\mathcal{F}_{\mathcal{X}}=\emptyset$, the approximation claims are trivial. Assume $\mathcal{F}_{\mathcal{X}}\neq\emptyset$.

    By Lemma~\ref{lem:semi_open}, the set $\mathcal{N}\cap\mathcal{F}_{\mathcal{X}}$ is dense in $\mathcal{F}_{\mathcal{X}}$ with respect to the topology of $\mathcal{X}$. Hence, for every $f\in\mathcal{F}_{\mathcal{X}}$, there exists a sequence $\hat{f}_j\in\mathcal{N}\cap\mathcal{F}_{\mathcal{X}}$ such that $\hat{f}_j\to f$ in $\mathcal{X}$. Since the inclusion map $\iota:\mathcal{X}\hookrightarrow\mathcal{Y}$ is continuous, this convergence also implies $\hat{f}_j\to f$ in $\mathcal{Y}$. Therefore, $\mathcal{F}_{\mathcal{X}} \subset \closure[\mathcal{Y}]{\mathcal{N}\cap\mathcal{F}_{\mathcal{X}}}$. Since $\mathcal{T}$ is $\mathcal{F}_{\mathcal{X}}$-exact, we have
    \begin{equation}
        \mathcal{N}\cap\mathcal{F}_{\mathcal{X}} = \mathcal{T}\left(\mathcal{N}\cap\mathcal{F}_{\mathcal{X}}\right) \subset \mathcal{T}\left(\mathcal{N}\right).
    \end{equation}
    Taking $\mathcal{Y}$-closures gives
    \begin{equation}
        \closure[\mathcal{Y}]{\mathcal{N}\cap\mathcal{F}_{\mathcal{X}}}
        =
        \closure[\mathcal{Y}]{\mathcal{T}\left(\mathcal{N}\cap\mathcal{F}_{\mathcal{X}}\right)}
        \subset
        \closure[\mathcal{Y}]{\mathcal{T}\left(\mathcal{N}\right)}.
    \end{equation}
    Combining the preceding inclusion proves
    \begin{equation}
        \mathcal{F}_{\mathcal{X}} \subset \closure[\mathcal{Y}]{\mathcal{N}\cap\mathcal{F}_{\mathcal{X}}} = \closure[\mathcal{Y}]{\mathcal{T}\left(\mathcal{N}\cap\mathcal{F}_{\mathcal{X}}\right)} \subset \closure[\mathcal{Y}]{\mathcal{T}\left(\mathcal{N}\right)}.
    \end{equation}

    The final claim follows trivially.
\end{proof}
\begin{remark}
    Exactness on $\mathcal{F}_{\mathcal{X}}$ is a simple sufficient condition that yields $\mathcal{N}\cap\mathcal{F}_{\mathcal{X}} \subset \mathcal{T}\left(\mathcal{N}\right)$, but it is not necessary. If the image of the already-feasible subclass under $\mathcal{T}$ is dense in $\mathcal{F}_{\mathcal{X}}$, then the same universal approximation conclusion follows even when $\mathcal{T}$ does not fix feasible functions. Moreover, when $\mathcal{F}_{\mathcal{X}}$ is semi-open in $\mathcal{X}$, the continuity assumption in Theorem~\ref{thm:reference_image_characterization} stated as a map $\mathcal{X} \to \mathcal{Y}$ can be relaxed to the continuity with respect to the subspace topology of $\mathcal{F}_{\mathcal{X}}$. Exactness is a special case of this more general variant, where the restriction $\mathcal{T}|_{\mathcal{F}_{\mathcal{X}}}$ is continuous as a map $\mathcal{F}_{\mathcal{X}}\to\mathcal{Y}$ since it is identity. We do not elaborate more on this direction here, because the case with exactness is the one relevant to the constructions considered in this work.
\end{remark}
\begin{example} \label{ex:relu_semi_open}
    Let $\mathcal{X} = \mathcal{Y} = C(S;\mathbb{R}^m)$ be equipped with the supremum norm, and let $\ell\in \mathcal{X}$. Consider the feasible class
    \begin{equation}
        \mathcal{F}_\ell \coloneqq \left\{ f\in \mathcal{X}: f(s)\geq \ell(s),\ \forall s\in S \right\},
    \end{equation}
    where the inequality is understood componentwise. This class is semi-open in $\mathcal{X}$ because for every $f\in\mathcal{F}_\ell$, the functions $f_k \coloneqq f+k^{-1}\mathbf{1}$ belong to $\operatorname{int}_{\mathcal{X}}(\mathcal{F}_\ell)$ and converge uniformly to $f$, where $\mathbf{1}$ denotes the constant function equal to 1. A straightforward way of hard-enforcing the lower bound $\ell$ is to apply the ReLU operator as:
    \begin{equation}
        (T_\ell h)(s) \coloneqq \ell(s) + \operatorname{ReLU}\bigl(h(s)-\ell(s)\bigr).
    \end{equation}
    It is easy to see that $T_\ell$ is feasible-valued and $\mathcal{F}_\ell$-exact. Hence, Theorem~\ref{thm:semi_open_exact} implies that applying this correction preserves universal approximation over $\mathcal{F}_\ell$.

    Although $T_\ell$ is uniformly Lipschitz as a map from $\mathcal{X}$ to itself and is therefore covered by Theorem~\ref{thm:pointwise_verification}, Theorem~\ref{thm:semi_open_exact} shows that its behavior on infeasible inputs is not needed for the approximation conclusion since already-feasible functions in the raw network class are sufficient for universal approximation.
\end{example}
\section{Expressivity of Iterative Corrections} \label{sec:finite_iter_methods}
We now extend the operator framework to corrections implemented through a finite number of iterative updates. At a fixed input $s$, such a procedure takes the raw output $h(s)\in\mathbb{R}^m$, possibly introduces auxiliary variables, and iterates a map of the form $\Phi_s:\mathcal{Z}\times\mathbb{R}^m\to\mathcal{Z}$, where $\mathcal{Z}$ is the space of auxiliary variables. For a prescribed number of iterations $K$, the iterates start from a fixed $z_0\in\mathcal{Z}$ and are updated by applying $\Phi_s$ repeatedly:
\begin{equation}
    z_{i+1} = \Phi_s\left(z_i,h(s)\right),
    \qquad
    i=0,1,\ldots,K-1.
\end{equation}
The corrected output is obtained from the final iterate $z_K$ and the raw output $h(s)$ through a prescribed map $\Psi_s:\mathcal{Z}\times\mathbb{R}^m\to\mathbb{R}^m$. For each $K\in\mathbb{N}$, let $\Pi_K:S\times\mathbb{R}^m\to\mathbb{R}^m$ denote the pointwise input--output map of this procedure, consisting of $K$ updates of $\Phi_s$ followed by evaluation of $\Psi_s$. The corresponding function-space operator is defined by
\begin{equation} \label{eq:finite_iter_operator_def}
    \left(\mathcal{T}_K h\right)(s)
    \coloneqq \Pi_K(s,h(s))
    = \Psi_s(z_K,h(s)),
    \qquad h\in\mathcal{X},\quad s\in S,
\end{equation}
whenever the resulting output belongs to $\mathcal{Y}$ for every $h\in\mathcal{X}$. Let us further refer to the operator defined in~\eqref{eq:finite_iter_operator_def} as \emph{iterative correction operator} with $K$ iterations. Increasing $K$ often improves constraint satisfaction but increases computation, forming a trade-off between feasibility and costs for inference and training. From the operator viewpoint, an iterative correction gives a family of pointwise operators
\begin{equation}
    \mathcal{T}_K:\mathcal{X}\to\mathcal{Y}, \qquad K \in \mathbb{N}.
\end{equation}
The main distinction from the operators considered in the previous sections is hard feasibility: a fixed number of iterations may not satisfy the hard feasibility condition $\mathcal{T}_K\left(\mathcal{X}\right) \subseteq \mathcal{F}_{\mathcal{Y}}$ in general. Instead, the expected behavior is usually asymptotic, where constraint violation decreases as $K$ increases, and an ideal limiting operator may be feasible-valued. We therefore quantify both approximation error and constraint violation under pointwise output-value constraints. We first introduce the quantities used in these estimates.
% 
% The failure of hard feasibility at finite iterations can be structural. Suppose, for example, that each $\mathcal{T}_K$ maps $\mathcal{X}$ to itself, is injective, and is $\mathcal{F}_{\mathcal{X}}$-exact. Then $\mathcal{T}_K^{-1}\bigl(\mathcal{F}_{\mathcal{Y}}\bigr) = \mathcal{F}_{\mathcal{X}}$ for all $K\in\mathbb{N}$. Indeed, if $\mathcal{T}_K h\in\mathcal{F}_{\mathcal{Y}}$, then $f\coloneqq\mathcal{T}_K h$ belongs to $\mathcal{F}_{\mathcal{Y}}\cap\mathcal{X} =\mathcal{F}_{\mathcal{X}}$. Exactness gives $\mathcal{T}_K f=f=\mathcal{T}_K h$, and injectivity implies $h=f\in\mathcal{F}_{\mathcal{X}}$. The reverse inclusion follows directly from exactness. Thus, such corrections cannot make an infeasible raw function exactly feasible after any finite number of iterations, even though they may reduce its constraint violation. Examples arise from finite compositions of pointwise gradient updates on nonnegative constraint-violation objectives that vanish at feasible outputs: if their gradients are uniformly $L$-Lipschitz and the fixed step size satisfies $0<\eta<1/L$, then these compositions are injective and exact, provided that the updates preserve $\mathcal{X}$. Exemplary works that employ gradient-based correction include DC3~(\cite{donti2021dc3}) and the theoretical formulation of FSNet~(\cite{nguyen2026fsnet}).
%
\begin{definition} \label{def:feasibility_violation}
    For each $s\in S$, let $C(s)\subseteq\mathbb{R}^m$ be a nonempty closed set of feasible output values. Fix an arbitrary norm $\|\cdot\|_\star$ on $\mathbb{R}^m$, and let $\mathcal{X}\subseteq\mathcal{Y}\subseteq B\left(S;\mathbb{R}^m\right)$ be function spaces equipped with the supremum norm $\|\cdot\|_{\infty,\star}$. Define
    \begin{equation}
        \mathcal{F}_{\mathcal{Y}} \coloneqq \left\{g\in\mathcal{Y}:g(s)\in C(s),\ \forall s\in S\right\}, \qquad \mathcal{F}_{\mathcal{X}} \coloneqq \mathcal{F}_{\mathcal{Y}}\cap\mathcal{X},
    \end{equation}
    and suppose that $\mathcal{F}_{\mathcal{X}}$ is nonempty. For $g\in\mathcal{Y}$ and $\varepsilon\geq 0$, let us define the followings:
    \begin{equation} 
        \nu(g) \coloneqq \sup\limits_{s\in S} \operatorname{dist}\left(g(s),C(s)\right) \quad \text{and} \quad \mathcal{F}_{\mathcal{Y}}^{\varepsilon} \coloneqq \left\{g\in\mathcal{Y}:\nu(g)\leq\varepsilon\right\}.
    \end{equation}
    Since each $C(s)$ is closed, $\nu(g)=0$ if and only if $g\in\mathcal{F}_{\mathcal{Y}}$, and hence $\mathcal{F}_{\mathcal{Y}}^0=\mathcal{F}_{\mathcal{Y}}$.
\end{definition}
Since $\mathcal{F}_{\mathcal{Y}}$ is nonempty, one may choose $f_0\in\mathcal{F}_{\mathcal{Y}}$ and write $\nu(g)\leq\|g-f_0\|_{\infty,\star}<\infty$ for every $g\in\mathcal{Y}$. Thus, $\nu$ is finite-valued. Moreover, the point-to-set distance is $1$-Lipschitz, so
\begin{equation}
    |\nu(g_1)-\nu(g_2)| \leq \|g_1-g_2\|_{\infty,\star}, \qquad \forall g_1,g_2\in\mathcal{Y}.
\end{equation}
Consequently, $\nu$ is Lipschitz continuous and each $\mathcal{F}_{\mathcal{Y}}^{\varepsilon}$ is closed in $\mathcal{Y}$. We note that $\nu$ measures pointwise violations and need not coincide with the function-space distance $\operatorname{dist}_{\mathcal{Y}}(g,\mathcal{F}_{\mathcal{Y}})$.
\begin{definition} \label{def:raw_approximation_profile}
    In the setting of Definition~\ref{def:feasibility_violation}, let $\mathcal{H}\subseteq\mathcal{X}$ be a nonempty class of functions. Let us define 
    \begin{equation} \label{eq:raw_approximation_profile_def}
        e_{\mathcal{H}}(f) \coloneqq \operatorname{dist}_{\mathcal{X}}(f,\mathcal{H}) = \inf\limits_{h\in\mathcal{H}}\|h-f\|_{\infty,\star}, \qquad f\in\mathcal{F}_{\mathcal{X}},
    \end{equation}
    and
    \begin{equation} \label{eq:raw_violation_radius_def}
        R_{\mathcal{H}} \coloneqq \sup\limits_{h\in\mathcal{H}}\nu(h) \in [0,\infty].
    \end{equation}
    Although $\nu(h)$ is finite for each $h\in\mathcal{H}$, $R_{\mathcal{H}}$ may be infinite.
\end{definition}

For an iterative correction $(\mathcal{T}_K h)(s)=\Pi_K(s,h(s))$, we seek constants $L_K,\beta_K\in[0,\infty)$ such that
\begin{equation} \label{eq:finite_iter_pointwise_bounds}
        \|\Pi_K(s,y)-z\|_\star \leq L_K\|y-z\|_\star \quad \text{and} \quad \operatorname{dist}\left(\Pi_K(s,y),C(s)\right)\leq \beta_K\operatorname{dist}\left(y,C(s)\right),
\end{equation}
uniformly over $s\in S$, $y\in\mathbb{R}^m$, and $z\in C(s)$. Whenever $\Pi_K$ induces a well-defined operator $\mathcal{T}_K:\mathcal{X}\to\mathcal{Y}$, these estimates imply, for any nonempty class $\mathcal{H}\subseteq\mathcal{X}$ and $f\in\mathcal{F}_{\mathcal{X}}$,
\begin{equation} \label{eq:finite_iter_class_bounds}
        \operatorname{dist}_{\mathcal{Y}}\left(f,\mathcal{T}_K(\mathcal{H})\right) \leq L_K e_{\mathcal{H}}(f) \quad \text{and} \quad \sup\limits_{h\in\mathcal{H}}\nu(\mathcal{T}_K h) \leq \beta_K R_{\mathcal{H}},
\end{equation}
where the second bound is stated for $R_{\mathcal{H}}<\infty$. Indeed, substituting $y=h(s)$ and $z=f(s)$ into~\eqref{eq:finite_iter_pointwise_bounds} and taking supremum over $s$ gives the corresponding individual-function bounds, and taking infimum and supremum over $h\in\mathcal{H}$ then yields~\eqref{eq:finite_iter_class_bounds}, respectively.

The first inequality in~\eqref{eq:finite_iter_pointwise_bounds} is pointwise relative Lipschitzness with respect to the feasible output-value sets $C(s)$. As explained in Remark~\ref{rem:quantitative_approximation}, $L_K$ controls the transfer of raw approximation bounds to the corrected class, whereas $\beta_K$ controls the remaining distance to the feasible sets relative to the initial violation.

These two effects need not improve together as the iteration count increases. A corrected output can move closer to $C(s)$ while moving farther from a particular feasible target $z\in C(s)$, even when the correction rule does not alter already-feasible values. Consequently, an estimate on violation-decay alone does not provide a bound on approximation-error amplification. Our analysis therefore examines how the correction dynamics determine both $L_K$ and $\beta_K$, with particular attention to whether violation decay can be achieved while keeping the approximation-error amplification uniformly bounded in $K$.

\paragraph{Preconditioned-gradient corrections.}
A natural way to reduce constraint violation is to apply an optimization layer that minimizes a nonnegative violation energy whose zero set coincides with the feasible set. We consider corrections that initialize this minimization at the raw output and take gradient steps multiplied by positive-definite matrices. This form includes the gradient-descent formulation of FSNet~\citep{nguyen2026fsnet} and, after rewriting its damped local-linearization update, HardNet++~\citep{goertzen2026hardnetpp}. The following theorem derives the bounds in~\eqref{eq:finite_iter_pointwise_bounds} from uniform smoothness, a Polyak--\L{}ojasiewicz condition, and spectral bounds on the preconditioners.
\begin{theorem} \label{thm:preconditioned_gradient_corrections}
    For each $s\in S$, let $V_s:\mathbb{R}^m\to[0,\infty)$ be continuously differentiable and satisfy $V_s^{-1}(0)=C(s)\neq\emptyset$. Suppose there exist constants $0<\mu<\ell<\infty$, independent of $s$, such that
    \begin{equation} \label{eq:pg_smoothness_pl}
        \|\nabla V_s(u)-\nabla V_s(v)\|_2 \leq \ell\|u-v\|_2 \quad \text{and} \quad \|\nabla V_s(u)\|_2^2 \geq 2\mu V_s(u),
    \end{equation}
    for every $s\in S$ and $u,v\in\mathbb{R}^m$. For each integer $k\geq0$, let $B_k:S\times\mathbb{R}^m\to\mathbb{R}^{m\times m}$ be a prescribed symmetric matrix-valued map satisfying
    \begin{equation} \label{eq:pg_spectral_bounds}
        aI_m\preceq B_k(s,u)\preceq bI_m, \qquad 0<a\leq b<\frac{2}{\ell},
    \end{equation}
    uniformly over $k\geq0$, $s\in S$, and $u\in\mathbb{R}^m$. For a raw value $y\in\mathbb{R}^m$, define
    \begin{equation} \label{eq:pg_iteration}
        y_0=y, \qquad y_{k+1}=y_k-B_k(s,y_k)\nabla V_s(y_k), \qquad \Pi_K(s,y)\coloneqq y_K.
    \end{equation}
    Set
    \begin{equation} \label{eq:pg_constants}
        c\coloneqq\min\left\{a-\frac{\ell a^2}{2},b-\frac{\ell b^2}{2}\right\}, \qquad q\coloneqq1-2\mu c, \qquad A\coloneqq\frac{b}{c}\sqrt{\frac{\ell}{\mu}}.
    \end{equation}
    Then $c>0$, $q\in(0,1)$, and, for every $K\in\mathbb{N}$, $s\in S$, $y\in\mathbb{R}^m$, and $z\in C(s)$,
    \begin{equation} \label{eq:pg_pointwise_conclusions}
        \begin{aligned}
            V_s\left(\Pi_K(s,y)\right) &\leq q^K V_s(y), \\
            \|\Pi_K(s,y)-z\|_2 &\leq (1+A)\|y-z\|_2, \\
            \operatorname{dist}\left(\Pi_K(s,y),C(s)\right) &\leq Aq^{K/2}\operatorname{dist}\left(y,C(s)\right).
        \end{aligned}
    \end{equation}
    Moreover, the limit $\Pi_\infty(s,y)\coloneqq\lim\limits_{K\to\infty}\Pi_K(s,y)$ exists, belongs to $C(s)$, and satisfies
    \begin{equation} \label{eq:pg_limit_error}
        \|\Pi_K(s,y)-\Pi_\infty(s,y)\|_2 \leq Aq^{K/2}\operatorname{dist}\left(y,C(s)\right).
    \end{equation}
    In particular,~\eqref{eq:finite_iter_pointwise_bounds} holds with
    \begin{equation} \label{eq:pg_transfer_constants}
        L_K=1+A, \qquad \beta_K=Aq^{K/2}.
    \end{equation}
    Whenever the correction rules induce well-defined operators $\mathcal{T}_K:\mathcal{X}\to\mathcal{Y}$ in the setting of Definition~\ref{def:feasibility_violation} with $\|\cdot\|_\star=\|\cdot\|_2$, the inequalities in~\eqref{eq:finite_iter_class_bounds} follow with these constants.
\end{theorem}
\begin{proof}
    The function $t\mapsto t-\ell t^2/2$ is positive on $(0,2/\ell)$ and has maximum $1/(2\ell)$. Hence $0<c\leq1/(2\ell)$, and $0<\mu<\ell$ implies $q\in(0,1)$.

    Fix $s\in S$ and $y\in\mathbb{R}^m$, and write $V_k\coloneqq V_s(y_k)$, $g_k\coloneqq\nabla V_s(y_k)$, and $B_k\coloneqq B_k(s,y_k)$. By smoothness and~\eqref{eq:pg_iteration},
    \begin{equation} \label{eq:pg_descent}
        \begin{aligned}
            V_{k+1}
            &\leq V_k-g_k^\top B_k g_k+\frac{\ell}{2}\|B_k g_k\|_2^2 \\
            &=V_k-g_k^\top\left(B_k-\frac{\ell}{2}B_k^2\right)g_k \\
            &\leq V_k-c\|g_k\|_2^2.
        \end{aligned}
    \end{equation}
    The last inequality follows because every eigenvalue of $B_k$ lies in $[a,b]$, and the concave function $t\mapsto t-\ell t^2/2$ attains its minimum over this interval at an endpoint. Combining~\eqref{eq:pg_descent} with the Polyak--\L{}ojasiewicz inequality yields
    \begin{equation} \label{eq:pg_energy_decay}
        V_{k+1}\leq (1-2\mu c)V_k=qV_k, \qquad V_k\leq q^k V_0.
    \end{equation}
    This proves the first inequality in~\eqref{eq:pg_pointwise_conclusions}.

    We next bound the length of the correction trajectory. If $V_k=0$, then $y_k$ is a global minimizer of the differentiable nonnegative function $V_s$, so $g_k=0$ and all subsequent iterates equal $y_k$. For an index with $V_k>0$,~\eqref{eq:pg_descent} and the Polyak--\L{}ojasiewicz inequality give
    \begin{equation} \label{eq:pg_square_root_descent}
        \begin{aligned}
            \sqrt{V_k}-\sqrt{V_{k+1}}
            &=\frac{V_k-V_{k+1}}{\sqrt{V_k}+\sqrt{V_{k+1}}} \\
            &\geq\frac{c\|g_k\|_2^2}{2\sqrt{V_k}}
            \geq c\sqrt{\frac{\mu}{2}}\|g_k\|_2.
        \end{aligned}
    \end{equation}
    Since $\|y_{k+1}-y_k\|_2=\|B_k g_k\|_2\leq b\|g_k\|_2$, it follows that
    \begin{equation} \label{eq:pg_step_length}
        \|y_{k+1}-y_k\|_2\leq\frac{b}{c}\sqrt{\frac{2}{\mu}}\left(\sqrt{V_k}-\sqrt{V_{k+1}}\right).
    \end{equation}
    This inequality also holds when $V_k=0$. Summing over $k=K,\ldots,J-1$ for integers $J>K\geq0$ gives
    \begin{equation} \label{eq:pg_finite_path_length}
        \sum_{k=K}^{J-1}\|y_{k+1}-y_k\|_2\leq\frac{b}{c}\sqrt{\frac{2}{\mu}}\left(\sqrt{V_K}-\sqrt{V_J}\right)\leq\frac{b}{c}\sqrt{\frac{2}{\mu}}\sqrt{V_K}.
    \end{equation}
    Thus the trajectory has finite total length and is Cauchy. Denote its limit by $y_\infty$. Since $V_k\to0$ and $V_s$ is continuous, $V_s(y_\infty)=0$, so $y_\infty\in C(s)$.

    Next, fix any $z\in C(s)$. Since $V_s(z)=0$ and $\nabla V_s(z)=0$, smoothness implies
    \begin{equation}
        V_s(y)\leq V_s(z)+\nabla V_s(z)^\top(y-z)+\frac{\ell}{2}\|y-z\|_2^2=\frac{\ell}{2}\|y-z\|_2^2.
    \end{equation}
    Taking infimum over $z\in C(s)$ yields
    \begin{equation} \label{eq:pg_initial_energy_distance}
        V_0\leq\frac{\ell}{2}\operatorname{dist}\left(y,C(s)\right)^2.
    \end{equation}
    Letting $J\to\infty$ in~\eqref{eq:pg_finite_path_length} and using~\eqref{eq:pg_energy_decay} and~\eqref{eq:pg_initial_energy_distance}, we obtain
    \begin{equation} \label{eq:pg_tail_length}
        \begin{aligned}
            \sum_{k=K}^{\infty}\|y_{k+1}-y_k\|_2
            &\leq\frac{b}{c}\sqrt{\frac{2}{\mu}}\sqrt{V_K} \\
            &\leq\frac{b}{c}\sqrt{\frac{2}{\mu}}q^{K/2}\sqrt{V_0} \\
            &\leq Aq^{K/2}\operatorname{dist}\left(y,C(s)\right).
        \end{aligned}
    \end{equation}
    Because $y_\infty\in C(s)$,
    \begin{equation}
        \operatorname{dist}\left(y_K,C(s)\right)\leq\|y_K-y_\infty\|_2\leq\sum_{k=K}^{\infty}\|y_{k+1}-y_k\|_2,
    \end{equation}
    which proves the last inequality in~\eqref{eq:pg_pointwise_conclusions} and~\eqref{eq:pg_limit_error}. Finally, using~\eqref{eq:pg_tail_length} with $K=0$, for every $z\in C(s)$ we have
    \begin{equation}
        \begin{aligned}
            \|y_K-z\|_2
            &\leq\|y-z\|_2+\sum_{k=0}^{K-1}\|y_{k+1}-y_k\|_2 \\
            &\leq\|y-z\|_2+A\operatorname{dist}\left(y,C(s)\right)
            \leq(1+A)\|y-z\|_2.
        \end{aligned}
    \end{equation}
    This proves the second inequality in~\eqref{eq:pg_pointwise_conclusions}. The remaining conclusions follow from~\eqref{eq:finite_iter_class_bounds}.
\end{proof}
Theorem~\ref{thm:preconditioned_gradient_corrections} gives an exponential decay bound on feasibility violation while keeping the amplification of approximation-error independent of $K$. Whenever $\mathcal{T}_K:\mathcal{X}\to\mathcal{Y}$ is well-defined, any raw class $\mathcal{N}\subseteq\mathcal{X}$ that is dense in $\mathcal{X}$ satisfies $\mathcal{F}_{\mathcal{X}}\subseteq\closure[\mathcal{Y}]{\mathcal{T}_K(\mathcal{N})}$ for every $K\in\mathbb{N}$, by~\eqref{eq:finite_iter_class_bounds}. Thus, for any nonempty raw class $\mathcal{H}$ with $R_{\mathcal{H}}<\infty$, every corrected output has violation at most $Aq^{K/2}R_{\mathcal{H}}$.

For the limiting rule, define $(\mathcal{T}_\infty h)(s)\coloneqq\Pi_\infty(s,h(s))$. Its output is bounded because choosing $f_0\in\mathcal{F}_{\mathcal{X}}$ gives $\|\mathcal{T}_\infty h-f_0\|_{\infty,2}\leq(1+A)\|h-f_0\|_{\infty,2}$. Moreover,~\eqref{eq:pg_limit_error} yields
\begin{equation} \label{eq:pg_operator_limit_error}
    \|\mathcal{T}_K h-\mathcal{T}_\infty h\|_{\infty,2}\leq Aq^{K/2}\nu(h), \qquad h\in\mathcal{X}.
\end{equation}
If $\mathcal{Y}$ is closed in $B(S;\mathbb{R}^m)$ under the supremum norm and each $\mathcal{T}_K$ takes values in $\mathcal{Y}$, then $\mathcal{T}_\infty$ also takes values in $\mathcal{Y}$. In this case, $\mathcal{T}_\infty$ is hard feasible and $\mathcal{F}_{\mathcal{X}}$-relatively Lipschitz with constant $1+A$, so Corollary~\ref{cor:F_lip} gives universal approximation preservation for the limiting correction as well.

\begin{remark}[Feasibility, computation, and expressivity]
    Theorem~\ref{thm:preconditioned_gradient_corrections} separates the dependence of the approximation and feasibility guarantees on the iteration count. Whenever the induced operators are well-defined in the function-space setting above, its bounds give
    \begin{equation} \label{eq:pg_uniform_approximation_interpretation}
        \sup\limits_{K\in\mathbb{N}}\|\mathcal{T}_K h-f\|_{\infty,2}\leq(1+A)\|h-f\|_{\infty,2}
        \quad \text{and} \quad
        \nu(\mathcal{T}_K h)\leq Aq^{K/2}\nu(h),
    \end{equation}
    for every $h\in\mathcal{X}$ and $f\in\mathcal{F}_{\mathcal{X}}$. Thus, additional correction steps tighten the feasibility bound without introducing an iteration-dependent penalty in the approximation guarantee. In particular, \emph{the raw approximation accuracy sufficient to guarantee a prescribed corrected accuracy can be chosen independently of $K$.}

    This uniformity is stronger than universal approximation at each fixed iteration count. Indeed, for every nonempty raw class $\mathcal{H}\subseteq\mathcal{X}$,
    \begin{equation} \label{eq:pg_same_approximant_uniform_bound}
        \inf\limits_{h\in\mathcal{H}}\sup\limits_{K\in\mathbb{N}}\|\mathcal{T}_K h-f\|_{\infty,2}\leq(1+A)e_{\mathcal{H}}(f), \qquad f\in\mathcal{F}_{\mathcal{X}}.
    \end{equation}
    Consequently, if $\mathcal{N}$ is dense in $\mathcal{X}$, then for each feasible target and prescribed positive accuracy, a single raw network can be selected whose corrected outputs achieve that accuracy simultaneously for every $K$. More generally, approximation bounds for a fixed-capacity raw class are preserved up to the same $K$-independent factor.

    This uniformity is particularly relevant when jointly choosing the raw network capacity and the correction budget. Increasing $K$ already trades additional computation for a tighter feasibility bound, thus a growing amplification factor of approximation-error would couple this choice to the raw parameter budget as well. For example, a direct stepwise estimate of~\eqref{eq:pg_iteration} gives $\|y_{k+1}-z\|_2\leq(1+b\ell)\|y_k-z\|_2$ for $z\in C(s)$, since $\nabla V_s(z)=0$. Composing these estimates yields the factor $(1+b\ell)^K$.

    For instance, let $\mathcal{H}_P$ consist of raw networks with at most $P$ trainable parameters, and suppose that $e_{\mathcal{H}_P}(f)\leq M_fP^{-r}$ with constants $M_f,r>0$ independent of $P$ and $K$, as in Remark~\ref{rem:quantitative_approximation}. The stepwise bound would give the sufficient budget $P>\bigl((1+b\ell)^K M_f/\rho\bigr)^{1/r}$ for corrected accuracy $\rho>0$, introducing an exponential dependence on $K$ into this bound. By contrast,~\eqref{eq:pg_same_approximant_uniform_bound} yields
    \begin{equation} \label{eq:pg_uniform_parameter_rate}
        \inf\limits_{h\in\mathcal{H}_P}\sup\limits_{K\in\mathbb{N}}\|\mathcal{T}_K h-f\|_{\infty,2}\leq(1+A)M_fP^{-r}.
    \end{equation}
    Hence, a single raw parameter budget $P>\bigl((1+A)M_f/\rho\bigr)^{1/r}$ suffices to select one raw network whose corrected outputs achieve accuracy $\rho$ for every $K$.

    Thus, with the correction method and their uniform constants held fixed, and up to the approximation bound presented here, \emph{the raw parameter budget sufficient for a prescribed approximation accuracy can be fixed independently of the iteration count used to tighten the feasibility guarantee}. We however note that the cost of evaluating additional correction steps and their effect on parameter optimization remain separate.
\end{remark}
\begin{remark}[Adaptive stopping] \label{rem:adaptive_stopping}
    Conclusions of Theorem~\ref{thm:preconditioned_gradient_corrections} also apply to correction procedures whose iteration counts depend on the input and the raw prediction. Under the same setting, let $\mathcal{Y}=B(S;\mathbb{R}^m)$ and $\|\cdot\|_\star=\|\cdot\|_2$. Set $\Pi_0(s,y)=y$, let $\kappa:S\times\mathbb{R}^m\to\{0,1,\ldots\}$ assign a finite iteration count to every $(s,y)$, and define
    \begin{equation} \label{eq:pg_adaptive_operator}
        \left(\widehat{\mathcal{T}}_\kappa h\right)(s) \coloneqq \Pi_{\kappa(s,h(s))}(s,h(s)).
    \end{equation}
    Applying the second inequality in~\eqref{eq:pg_pointwise_conclusions} at $K=\kappa(s,h(s))$, which also holds trivially at $K=0$, and taking supremum over $s\in S$ gives
    \begin{equation} \label{eq:pg_adaptive_relative_bound}
        \left\|\widehat{\mathcal{T}}_\kappa h-f\right\|_{\infty,2}
        \leq (1+A)\|h-f\|_{\infty,2},
        \qquad h\in\mathcal{X},\quad f\in\mathcal{F}_{\mathcal{X}}.
    \end{equation}
    Since $\mathcal{F}_{\mathcal{X}}\neq\emptyset$, comparison with any fixed $f_0\in\mathcal{F}_{\mathcal{X}}$ also shows that every corrected output is bounded. Thus, $\widehat{\mathcal{T}}_\kappa:\mathcal{X}\to\mathcal{Y}$ is well-defined and $\mathcal{F}_{\mathcal{X}}$-relatively Lipschitz with the same constant $1+A$. Taking infimum over any nonempty raw class $\mathcal{H}\subseteq\mathcal{X}$ yields
    \begin{equation} \label{eq:pg_adaptive_class_bound}
        \operatorname{dist}_{\mathcal{Y}}
        \left(f,\widehat{\mathcal{T}}_\kappa(\mathcal{H})\right)
        \leq (1+A)e_{\mathcal{H}}(f),
        \qquad f\in\mathcal{F}_{\mathcal{X}}.
    \end{equation}
    In particular, if $\mathcal{N}\subseteq\mathcal{X}$ is dense in $\mathcal{X}$, then $\mathcal{F}_{\mathcal{X}}\subseteq\closure[\mathcal{Y}]{\widehat{\mathcal{T}}_\kappa(\mathcal{N})}$. The factor $1 + A$ is independent of the choice of the stopping rule $\kappa$ because the inequalities obtained in~\eqref{eq:pg_pointwise_conclusions} hold uniformly over all iteration counts.

    The upper bound on feasibility violation likewise applies for any stopping rule $\kappa$ as well. Since $A \geq 1$, the last inequality in~\eqref{eq:pg_pointwise_conclusions} also holds at $K=0$, and therefore
    \begin{equation} \label{eq:pg_adaptive_violation_bound}
        \nu\left(\widehat{\mathcal{T}}_\kappa h\right)
        \leq A\sup\limits_{s\in S}
        \left[
            q^{\kappa(s,h(s))/2}
            \operatorname{dist}\left(h(s),C(s)\right)
        \right],
        \qquad h\in\mathcal{X}.
    \end{equation}
    For example, for a tolerance $\tau>0$, the first inequality in~\eqref{eq:pg_pointwise_conclusions} implies that the stopping rule $\kappa_\tau(s,y)\coloneqq\min\{k\geq0:V_s(\Pi_k(s,y))\leq\tau\}$ returns a finite index for every $(s,y)$. Thus, the approximation guarantees above apply to such tolerance-based criterion as well.

    We note that the choice $\mathcal{Y}=B(S;\mathbb{R}^m)$ is crucial here. Even when the correction procedure preserves continuity of the raw function at every fixed iteration count, adaptive changes in the iteration count can introduce discontinuities in the corrected output as a function of $s$. Consequently, a conclusion with a smaller codomain such as $\mathcal{Y}=C(S;\mathbb{R}^m)$ requires a separate treatment.
\end{remark}
\section{Expressivity Analysis of Existing Methods} \label{sec:existing_methods}
We now apply the results in Sections~\ref{sec:ua_characterization} and~\ref{sec:finite_iter_methods} to representative methods from the correction families summarized in Tables~\ref{tab:noniterative_methods} and~\ref{tab:iterative_methods}. The analyses illustrate both the operator-continuity and semi-openness routes for establishing formal proofs of universal approximation properties. These routes need not be mutually exclusive. Additional method-specific analyses, including universal approximation verifications and a counterexample for an iterative correction, are provided in Appendix~\ref{app:additional_ua_verifications}. All approximation statements use a dense raw class in the specified function space and concern continuous feasible targets in the supremum norm. For iterative methods, approximation after a fixed finite number of corrections and hard feasibility of a limiting correction are stated separately.
\subsection{Coordinate Completion}
\paragraph{ACnet.~(\cite{beucler2021enforcing})}
\emph{ACnet} introduces a coordinate-completion layer for linear equality constraints of the form $C(s) \coloneqq \left\{y\in\mathbb{R}^m:A(s)y=b(s)\right\}$, where $A(s)\in\mathbb{R}^{r\times m}$ and $b(s)\in\mathbb{R}^r$ with $\operatorname{rank} A(s)=r<m$ for every $s\in S$. Thus, $C(s)$ is an affine subspace of dimension $m-r$. Suppose that, after a fixed permutation of the output coordinates, independent of $s$, one can write
\begin{equation}
    y=(y_d,y_r), \qquad A(s)=\left[A_d(s)\;A_r(s)\right],
\end{equation}
where $y_d\in\mathbb{R}^{m-r}$, $y_r\in\mathbb{R}^{r}$, and $A_r(s)\in\mathbb{R}^{r\times r}$ is invertible for every $s\in S$. Assume further that $A_r(s)^{-1}A_d(s)$ and $A_r(s)^{-1}b(s)$ are bounded on $S$. Then for each $s \in S$, $y_d$ may be chosen freely, whereas $y_r$ is uniquely determined by $y_d$ and the constraint. Accordingly, ACnet trains a neural network only for $y_d$, denoted as $\widehat{y}_{d,\theta}(s)$, and returns
\begin{equation}
    \widehat{y}_\theta(s) = \Gamma\!\left(s,\widehat{y}_{d,\theta}(s)\right), \qquad \Gamma(s,u)\coloneqq
    \begin{bmatrix}
        u\\[1mm]
        A_r(s)^{-1}
        \bigl(b(s)-A_d(s)u\bigr)
    \end{bmatrix}.
\end{equation}
We note that for each $s\in S$, the map $\Gamma(s,\cdot)$ is a bijection from $\mathbb{R}^{m-r}$ onto $C(s)$. The full completed prediction $\widehat{y}_\theta(s)$ enters the loss, so gradients propagate through the non-trainable completion layer during end-to-end training. In our operator notation, the corresponding correction rule is
\begin{equation}
    \Pi_{\mathrm{AC}}\left(s, \begin{bmatrix}u\\v\end{bmatrix}\right) \coloneqq \Gamma(s,u),
\end{equation}
which discards the second block of the raw output and replaces it with the unique feasible completion.

\medskip
\noindent\emph{Nonlinear equality constraints.}
The authors claim that their approach can be extended to nonlinear equality constraints of the form $c(s,y)=0$, which is valid under the assumption that one knows an explicit expression of a homeomorphism (and its inverse) that transforms the constraint into a linear form $A(s)z = b(s)$. Concretely, let $\widetilde{C}(s) \coloneqq \{y\in\mathbb{R}^m:c(s,y)=0\}$. Suppose that there are prescribed, explicitly computable maps $\psi,\rho:S\times\mathbb{R}^m\to\mathbb{R}^m$ such that the map
\begin{equation}
    \Psi:S\times\mathbb{R}^m\to S\times\mathbb{R}^m, \qquad \Psi(s,y) \coloneqq (s,\psi(s,y)),
\end{equation}
is a homeomorphism with inverse $\Psi^{-1}(s,z)=(s,\rho(s,z))$. Writing $\psi_s \coloneqq \psi(s,\cdot)$ and $\rho_s \coloneqq \rho(s,\cdot)$, assume further that $\psi_s\left(\widetilde C(s)\right)=C(s)$ for all $s \in S$. Suppose that the transformed linear system satisfies the rank and permutation assumptions above. The resulting architecture and the associated correction rule are then
\begin{equation}
    \widehat{y}_\theta(s) = \rho_s\!\left(\Gamma\!\left(s,\widehat z_{d,\theta}(s)\right)\right), \qquad \Pi_{\mathrm{AC}}^{\mathrm{NL}}(s,y) \coloneqq \rho_s\!\left(\Pi_{\mathrm{AC}}\bigl(s,\psi_s(y)\bigr)\right).
\end{equation}
In this setting, the nonlinear construction is a conjugation of the linear version by prescribed reparameterizations $\psi_s$ and $\rho_s$. The method presupposes these reparameterizations and does not provide a generic procedure for constructing them. We now prove that ACnet preserves universal approximation.
\begin{theorem}[Universal approximation preservation of ACnet] \label{thm:acnet_ua}
    Let $\mathcal{X} \coloneqq C(S;\mathbb{R}^m)$ and $\mathcal{Y} \coloneqq B(S;\mathbb{R}^m)$ both be equipped with the supremum norm. Let $\mathcal{T}_{\mathrm{AC}}, \mathcal{T}_{\mathrm{AC}}^{\mathrm{NL}}: \mathcal{X} \to \mathcal{Y}$ denote the pointwise operators induced by $\Pi_{\mathrm{AC}}$ and $\Pi_{\mathrm{AC}}^{\mathrm{NL}}$, respectively. For $\mathcal Z\in\{\mathcal{X},\mathcal{Y}\}$, define
    \begin{equation}
        \mathcal{F}_{\mathrm{lin}}^{\mathcal{Z}} \coloneqq \left\{f\in\mathcal{Z}: f(s)\in C(s),\ \forall s\in S\right\}, \qquad \mathcal{F}_{\mathrm{NL}}^{\mathcal{Z}} \coloneqq \left\{f\in\mathcal{Z}: f(s)\in\widetilde C(s),\ \forall s\in S\right\}.
    \end{equation}
    Let $\mathcal{N}\subset\mathcal{X}$ be dense in $\mathcal{X}$. Then both the linear and nonlinear versions of ACnet are hard feasible and preserve universal approximation:
    \begin{equation}
        \mathcal{T}_{\mathrm{AC}}(\mathcal{X}) \subseteq \mathcal{F}_{\mathrm{lin}}^{\mathcal{Y}},
        \quad
        \mathcal{F}_{\mathrm{lin}}^{\mathcal{X}} \subseteq \closure[\mathcal{Y}]{\bigl(\mathcal{T}_{\mathrm{AC}}(\mathcal{N})\bigr)},
        \quad
        \mathcal{T}_{\mathrm{AC}}^{\mathrm{NL}}(\mathcal{X}) \subseteq \mathcal{F}_{\mathrm{NL}}^{\mathcal{Y}},
        \quad
        \mathcal{F}_{\mathrm{NL}}^{\mathcal{X}} \subseteq \closure[\mathcal{Y}]{\bigl(\mathcal{T}_{\mathrm{AC}}^{\mathrm{NL}}(\mathcal{N})\bigr)}.
    \end{equation}
\end{theorem}
\begin{proof}
    For a raw approximant value $y=\left[u^\top\ v^\top\right]^\top\in\mathbb{R}^m$ and an already-feasible value $z=\left[z_d^\top\ z_r^\top\right]^\top\in C(s)$, the definition of $\Pi_{\mathrm{AC}}$ gives
    \begin{equation}
        \Pi_{\mathrm{AC}}(s,y)-z =
        \begin{bmatrix}
            I_{m-r}\\
            -A_r(s)^{-1}A_d(s)
        \end{bmatrix}
        (u-z_d).
        \label{eq:acnet_pointwise_error}
    \end{equation}
    From boundedness, we have
    \begin{equation}
        L_{\mathrm{AC}} \coloneqq \sup\limits_{s\in S} \left\|
            \begin{bmatrix}
                I_{m-r}\\
                -A_r(s)^{-1}A_d(s)
            \end{bmatrix}
        \right\|_2 < \infty,
    \end{equation}
    which implies
    \begin{equation}
        \|\Pi_{\mathrm{AC}}(s,y)-z\|_2 \leq L_{\mathrm{AC}}\|y-z\|_2.
    \end{equation}
    Moreover, $A(s)\Gamma(s,u)=b(s)$, so $\Pi_{\mathrm{AC}}$ is feasible-valued. Then the first conclusion follows directly from Theorem~\ref{thm:pointwise_verification}.

    For the nonlinear case, let $(\mathcal{P} h)(s) \coloneqq \psi_s(h(s))$ and $(\mathcal{R} h)(s) \coloneqq \rho_s(h(s))$. From continuity of $\psi$ and $\rho$, the operators $\mathcal{P}$ and $\mathcal{R}$ are continuous with respect to the supremum norm. Since $\mathcal{T}_{\mathrm{AC}}^{\mathrm{NL}} = \mathcal{R}\circ\mathcal{T}_{\mathrm{AC}}\circ\mathcal P$, continuity of $\mathcal{P}$, $\mathcal{R}$, and $\mathcal{T}_{\mathrm{AC}}$ on $\mathcal{F}_{\mathrm{lin}}^{\mathcal{X}}$ implies continuity of $\mathcal{T}_{\mathrm{AC}}^{\mathrm{NL}}$. Moreover, $\psi_s\left(\widetilde{C}(s)\right)=C(s)$ implies hard feasibility. Exactness with respect to $\mathcal{F}_{\mathrm{NL}}^{\mathcal{X}}$ follows from $\mathcal{T}_{\mathrm{AC}}^{\mathrm{NL}}f = \mathcal{R}\bigl(\mathcal{T}_{\mathrm{AC}}(\mathcal{P} f)\bigr) = \mathcal{R}(\mathcal{P} f) =f$. Then Corollary~\ref{cor:hard_feas_exact_cont} yields the final conclusion.
\end{proof}
The supplemental material of~\cite{beucler2021enforcing} additionally imposes nonnegativity constraints on the raw output of the neural network $\widehat{y}_{d,\theta}$ by applying ReLU activation functions before applying $\Gamma$. This is an instance of Example~\ref{ex:relu_semi_open}. Since $\Gamma$ leaves the block corresponding to $y_d$ unchanged, the composite layer with ReLU also preserves universal approximation.
\subsection{Projection-based Corrections}
\paragraph{KKT-hPINN.~(\cite{chen2024physics})}
\emph{KKT-hPINN} enforces linear equality constraints by orthogonally projecting a raw neural network prediction onto the feasible set associated with its input. In the notation of our setup, let $A\in\mathbb{R}^{r\times n}$, $B\in\mathbb{R}^{r\times m}$, and $b\in\mathbb{R}^{r}$ be fixed, with $\operatorname{rank} B=r\leq m$, and define
\begin{equation}
    C(s)\coloneqq\left\{y\in\mathbb{R}^{m}:As+By=b\right\},
    \qquad s\in S.
    \label{eq:kkt_hpinn_feasible_sets}
\end{equation}
The full row rank assumption implies that $BB^\top$ is invertible and that $C(s)$ is nonempty for every $s\in S$. Theorem~1 of~\cite{chen2024physics} derives the following correction rule from the KKT conditions of the associated equality-constrained quadratic program:
\begin{equation}
    \begin{aligned}
        \Pi_{\mathrm{KKT}}(s,y)
        &\coloneqq\operatorname*{arg\,min}_{z\in C(s)}
        \frac{1}{2}\|z-y\|_2^2\\
        &=y-B^\top(BB^\top)^{-1}(As+By-b).
    \end{aligned}
    \label{eq:kkt_hpinn_projection}
\end{equation}
Writing
\begin{equation}
    P\coloneqq I_m-B^\top(BB^\top)^{-1}B,
    \qquad
    q(s)\coloneqq B^\top(BB^\top)^{-1}(b-As),
    \label{eq:kkt_hpinn_affine_parts}
\end{equation}
the corrected prediction is $\widehat y_\theta(s)=P h_\theta(s)+q(s)$, where $h_\theta:S\to\mathbb{R}^m$ is the raw neural network. We now show that this construction preserves universal approximation.
\begin{theorem}[Universal approximation preservation of KKT-hPINN]
    \label{thm:kkt_hpinn_ua}
    In the setting above, let $\mathcal{X}\coloneqq C(S;\mathbb{R}^m)$ be equipped with the supremum norm $\|\cdot\|_{\infty,2}$, and define
    \begin{equation}
        \mathcal{F}_{\mathrm{KKT}}
        \coloneqq\left\{f\in\mathcal{X}:f(s)\in C(s),\ \forall s\in S\right\}.
    \end{equation}
    Let $\mathcal{N}\subseteq\mathcal{X}$ be dense in $\mathcal{X}$, and define $\mathcal{T}_{\mathrm{KKT}}:\mathcal{X}\to\mathcal{X}$ by
    \begin{equation}
        (\mathcal{T}_{\mathrm{KKT}}h)(s)
        \coloneqq\Pi_{\mathrm{KKT}}(s,h(s))
        =P h(s)+q(s).
    \end{equation}
    Then $\mathcal{T}_{\mathrm{KKT}}$ is pointwise-local, hard feasible, $\mathcal{F}_{\mathrm{KKT}}$-exact, and globally $1$-Lipschitz. Moreover,
    \begin{equation}
        \mathcal{T}_{\mathrm{KKT}}(\mathcal{X})
        =\mathcal{F}_{\mathrm{KKT}},
        \qquad
        \closure[\mathcal{X}]{\mathcal{T}_{\mathrm{KKT}}(\mathcal{N})}
        =\mathcal{F}_{\mathrm{KKT}}.
        \label{eq:kkt_hpinn_ua}
    \end{equation}
    For every $h\in\mathcal{X}$ and $f\in\mathcal{F}_{\mathrm{KKT}}$,
    \begin{equation}
        \|\mathcal{T}_{\mathrm{KKT}}h-f\|_{\infty,2}
        \leq\|h-f\|_{\infty,2}.
        \label{eq:kkt_hpinn_error_bound}
    \end{equation}
    Hence, KKT-hPINN preserves universal approximation without amplifying the approximation error bound of the raw class.
\end{theorem}
\begin{proof}
    Since $q$ is affine in $s$ and $P$ is fixed, $\mathcal{T}_{\mathrm{KKT}}$ maps $\mathcal{X}$ into itself. Its pointwise-locality follows from its definition. The identities $BP=0$ and $Bq(s)=b-As$ give
    \begin{equation}
        As+B\Pi_{\mathrm{KKT}}(s,y)=b,
        \qquad\forall s\in S,\ \forall y\in\mathbb{R}^m,
    \end{equation}
    proving hard feasibility. 
    
    The matrix $P$ is the orthogonal projector onto $\ker B$, and hence $\|P\|_2\leq1$. For any $s\in S$ and $z\in C(s)$, we have $Bz=b-As$, and therefore $q(s)=(I_m-P)z$. Consequently,
    \begin{equation}
        \Pi_{\mathrm{KKT}}(s,y)-z=P(y-z),
        \qquad
        \|\Pi_{\mathrm{KKT}}(s,y)-z\|_2
        \leq\|y-z\|_2.
        \label{eq:kkt_hpinn_pointwise_error}
    \end{equation}
    Taking $y=z$ proves exactness on feasible values and thus $\mathcal{F}_{\mathrm{KKT}}$-exactness. Together with hard feasibility, this gives $\mathcal{T}_{\mathrm{KKT}}(\mathcal{X})=\mathcal{F}_{\mathrm{KKT}}$. Taking $y=h(s)$ and $z=f(s)$ and taking the supremum over $s\in S$ yields~\eqref{eq:kkt_hpinn_error_bound}. Similarly, for any $h_1,h_2\in\mathcal{X}$,
    \begin{equation}
        \|\mathcal{T}_{\mathrm{KKT}}h_1-\mathcal{T}_{\mathrm{KKT}}h_2\|_{\infty,2}
        =\sup\limits_{s\in S}\|P(h_1(s)-h_2(s))\|_2
        \leq\|h_1-h_2\|_{\infty,2},
    \end{equation}
    so the induced operator is globally $1$-Lipschitz.

    Thus, Theorem~\ref{thm:pointwise_verification} applies with $\mathcal{Y}=\mathcal{X}$, $\mathcal{F}_{\mathcal{Y}}=\mathcal{F}_{\mathcal{X}}=\mathcal{F}_{\mathrm{KKT}}$, and $L=1$, giving $\mathcal{F}_{\mathrm{KKT}}\subseteq\closure[\mathcal{X}]{\mathcal{T}_{\mathrm{KKT}}(\mathcal{N})}$. Since the affine constraints are preserved under uniform limits, $\mathcal{F}_{\mathrm{KKT}}$ is closed in $\mathcal{X}$. Hard feasibility then gives the reverse inclusion, proving~\eqref{eq:kkt_hpinn_ua}.
\end{proof}
We note that the bound in~\eqref{eq:kkt_hpinn_error_bound} also applies to individual raw approximants from classes of fixed capacity. It therefore transfers their approximation error bounds for feasible targets to the corrected class with no increase. This is intuitive because the correction only removes the infeasible component of the error which lives in $(\ker B)^\perp$, while leaving the feasible component in $\ker B$ unchanged.
\subsection{Clipping-based Corrections}
\paragraph{RAYEN.~(\cite{tordesillas2023rayen})}
\emph{RAYEN}~(\cite{tordesillas2023rayen}) imposes an input-independent convex output constraint by radially clipping a raw network's output along rays emanating from a prescribed relative-interior point. Let $C\subseteq\mathbb{R}^{m}$ be a nonempty closed convex feasible set, and let $d \coloneqq \dim\bigl(\operatorname{aff}(C)\bigr)$. If $d=0$, then $C$ is a singleton and the construction is trivial, so suppose that $d\geq 1$. Choose $c_{0}\in\operatorname{relint}(C)$ and an affine bijection $\phi:\mathbb{R}^{d}\to\operatorname{aff}(C)$ such that $\phi(\bs{0})=c_{0}$, and define $\mathcal{Z}\coloneqq\phi^{-1}(C)\subseteq\mathbb{R}^{d}$. Since $\phi$ is an affine homeomorphism, $\mathcal{Z}$ is nonempty, closed, and convex. Moreover, $\operatorname{aff}(\mathcal{Z})=\mathbb{R}^{d}$ and $\operatorname{int}(\mathcal{Z}) = \phi^{-1}\bigl(\operatorname{relint}(C)\bigr)$, so $\bs{0}\in\operatorname{int}(\mathcal{Z})$. The original work considers the case where $C$ is represented by a combination of affine, convex quadratic, second-order-cone, and linear-matrix-inequality constraints. It assumes that the affine equality and inequality constraints are the only constraints that determine the affine hull of $C$, and constructs the intrinsic coordinates from the affine equality and inequality constraints. Since only the geometric action of the correction is relevant to the expressivity analysis we present, we abstract away from these representation-specific constructions and work directly with $\mathcal{Z}$.

For each $u\in\mathbb{R}^{d}$ with $\|u\|_{2}=1$, define 
\begin{equation}
    r_{\mathcal{Z}}(u) \coloneqq \sup\{\lambda\geq 0 : \lambda u\in \mathcal{Z}\} \in (0,\infty],
\end{equation}
where $r_{\mathcal{Z}}(u) = +\infty$ means that $\mathcal{Z}$ is unbounded in the direction of $u$, i.e., $\{\lambda u : \lambda\geq 0\} \subset \mathcal{Z}$. Given a raw network output $v\in\mathbb{R}^{d}$, RAYEN applies the pointwise
correction
\begin{equation}
    \Pi_{\mathrm{RAY}}(v) \coloneqq
    \begin{cases}
        0, & v=0,\\[1mm]
        \min\left\{\|v\|_{2},
        r_{\mathcal{Z}}\left(\dfrac{v}{\|v\|_{2}}\right)\right\}
        \dfrac{v}{\|v\|_{2}},
        & v\neq 0.
    \end{cases}
\end{equation}
Since $\mathcal{Z}$ is closed and convex, it can be said that if $v\in \mathcal{Z}$, then $\Pi_{\mathrm{RAY}}(v)=v$; otherwise, $\Pi_{\mathrm{RAY}}(v)$ is the boundary point of $\mathcal{Z}$ lying on the ray from the origin through $v$. The corresponding output in the original coordinates is $\phi\bigl(\Pi_{\mathrm{RAY}}(v)\bigr)\in C$. We are now ready to prove that RAYEN preserves universal approximation.
\begin{theorem}[Universal approximation preservation of RAYEN] \label{thm:rayen_ua}
    In the setting above, let $\mathcal{X}_{d}\coloneqq C\left(S;\mathbb{R}^{d}\right)$ and $\mathcal{X}_{m}\coloneqq C\left(S;\mathbb{R}^{m}\right)$, both equipped with supremum norms, and define
    \begin{equation}
        \mathcal{F}_{\mathcal{Z}} \coloneqq
        \left\{ f\in\mathcal{X}_{d} : f(s)\in\mathcal{Z},\ \forall s\in S\right\}, 
        \qquad 
        \mathcal{F}_{C} \coloneqq \left\{g\in\mathcal{X}_{m} : g(s)\in C,\ \forall s\in S\right\}.
    \end{equation}
    Let $\mathcal{N}\subseteq\mathcal{X}_{d}$ be dense in $\mathcal{X}_{d}$. Define $\mathcal{R}_{\mathrm{RAY}}:\mathcal{X}_{d}\to\mathcal{X}_{d}$ and the corresponding output map $\mathcal{T}_{\mathrm{RAY}}:\mathcal{X}_{d}\to\mathcal{X}_{m}$ by
    \begin{equation}
        \bigl(\mathcal{R}_{\mathrm{RAY}}h\bigr)(s) \coloneqq \Pi_{\mathrm{RAY}}\bigl(h(s)\bigr), \qquad
        \bigl(\mathcal{T}_{\mathrm{RAY}}h\bigr)(s) \coloneqq \phi\!\left(\bigl(\mathcal{R}_{\mathrm{RAY}}h\bigr)(s)\right),
    \end{equation}
    where $\phi:\mathbb{R}^{d}\to\operatorname{aff}(C)$ is an affine bijection. Then 
    \begin{equation}
        \mathcal{R}_{\mathrm{RAY}}(\mathcal{X}_{d}) \subseteq \mathcal{F}_{\mathcal{Z}}, \qquad \mathcal{F}_{\mathcal{Z}} = \closure[\mathcal{X}_{d}]{\mathcal{N}\cap\mathcal{F}_{\mathcal{Z}}} = \closure[\mathcal{X}_{d}]{\mathcal{R}_{\mathrm{RAY}}(\mathcal{N})}.
    \end{equation}
    Moreover,
    \begin{equation}
        \mathcal{T}_{\mathrm{RAY}}(\mathcal{X}_{d}) \subseteq \mathcal{F}_{C},
        \qquad
        \mathcal{F}_{C} = \closure[\mathcal{X}_{m}]{\mathcal{T}_{\mathrm{RAY}}(\mathcal{N})}.
    \end{equation}
    Hence, $\mathcal{T}_{\mathrm{RAY}}$ is hard feasible and preserves universal approximation.
\end{theorem}

\begin{proof}
    We first show that $\mathcal{R}_{\mathrm{RAY}}$ is well-defined as a map from $\mathcal{X}_{d}$ to itself. Let $\gamma_{\mathcal{Z}}(v) \coloneqq \inf\left\{t>0:v\in t\mathcal{Z}\right\}$ denote the gauge of $\mathcal{Z}$. Since $\bs{0}\in\operatorname{int}(\mathcal{Z})$ and $\mathcal{Z}$ is convex, $\gamma_{\mathcal{Z}}$ is finite and continuous on $\mathbb{R}^{d}$. The radial correction can be equivalently written as $\Pi_{\mathrm{RAY}}(v) = \frac{v}{\max\left\{1,\gamma_{\mathcal{Z}}(v)\right\}}$ for all $v\in\mathbb{R}^{d}$, and is therefore continuous. Since $\phi$ is continuous, $\mathcal{T}_{\mathrm{RAY}}$ is also well-defined.

    We next show that $\mathcal{F}_{\mathcal{Z}}$ is semi-open in $\mathcal{X}_{d}$. Since $\bs{0}\in\operatorname{int}(\mathcal{Z})$, there exists $\rho>0$ such that $B_{\mathbb{R}^{d}}(\bs{0},\rho) \subseteq \mathcal{Z}$. Fix $f\in\mathcal{F}_{\mathcal{Z}}$ and $\tau\in(0,1)$, and define $f_{\tau}\coloneqq(1-\tau)f$. We claim that $B_{\mathcal{X}_{d}}(f_{\tau},\tau\rho) \subseteq \mathcal{F}_{\mathcal{Z}}$. Let $g\in\mathcal{X}_{d}$ satisfy $\|g-f_{\tau}\|_{\infty}<\tau\rho$. For each $s\in S$, define $w(s) \coloneqq \frac{g(s)-f_{\tau}(s)}{\tau}$. Then $\|w(s)\|_{2}<\rho$, and hence $w(s)\in\mathcal{Z}$. Moreover, $g(s) = (1-\tau)f(s)+\tau w(s)$. Since both $f(s)$ and $w(s)$ belong to the convex set $\mathcal{Z}$, it follows that $g(s)\in\mathcal{Z}$. Thus, $g\in\mathcal{F}_{\mathcal{Z}}$, proving that $f_{\tau}\in \operatorname{int}_{\mathcal{X}_{d}} \bigl(\mathcal{F}_{\mathcal{Z}}\bigr)$. On the other hand, $\|f_{\tau}-f\|_{\infty} = \tau\|f\|_{\infty} \to 0$ as $\tau \downarrow 0$. Hence, $\mathcal{F}_{\mathcal{Z}} \subseteq \closure[\mathcal{X}_{d}]{\operatorname{int}_{\mathcal{X}_{d}}\bigl(\mathcal{F}_{\mathcal{Z}}\bigr)}$, so $\mathcal{F}_{\mathcal{Z}}$ is semi-open in $\mathcal{X}_{d}$.

    Furthermore, by construction, $\Pi_{\mathrm{RAY}}\left(\mathbb{R}^{d}\right) \subseteq \mathcal{Z}$ and $\Pi_{\mathrm{RAY}}(z)=z$ for all $z\in\mathcal{Z}$. Consequently, $\mathcal{R}_{\mathrm{RAY}}(\mathcal{X}_{d}) \subseteq \mathcal{F}_{\mathcal{Z}}$ and $\mathcal{R}_{\mathrm{RAY}}$ is $\mathcal{F}_{\mathcal{Z}}$-exact. We may therefore apply Theorem~\ref{thm:semi_open_exact} with $\mathcal{X}=\mathcal{Y}=\mathcal{X}_{d}$, $\mathcal{F}_{\mathcal{X}} = \mathcal{F}_{\mathcal{Z}}$, and $\mathcal{T} = \mathcal{R}_{\mathrm{RAY}}$. This yields $\mathcal{F}_{\mathcal{Z}} \subseteq \closure[\mathcal{X}_{d}]{\mathcal{N}\cap\mathcal{F}_{\mathcal{Z}}} \subseteq \closure[\mathcal{X}_{d}]{\mathcal{R}_{\mathrm{RAY}}(\mathcal{N})}$. Since $\mathcal{Z}$ is closed, $\mathcal{F}_{\mathcal{Z}}$ is closed in $\mathcal{X}_{d}$. Furthermore, $\mathcal{N}\cap\mathcal{F}_{\mathcal{Z}} \subseteq \mathcal{F}_{\mathcal{Z}}$ and $\mathcal{R}_{\mathrm{RAY}}(\mathcal{N}) \subseteq \mathcal{F}_{\mathcal{Z}}$. Taking closures and combining the inclusions give
    \begin{equation}
        \mathcal{F}_{\mathcal{Z}} = \closure[\mathcal{X}_{d}]{\mathcal{N}\cap\mathcal{F}_{\mathcal{Z}}} = \closure[\mathcal{X}_{d}]{\mathcal{R}_{\mathrm{RAY}}(\mathcal{N})}.
    \end{equation}

    It remains to transfer results to the original coordinates. Write $\phi(z)=Az + c_0$. Fix an arbitrary $g\in\mathcal{F}_{C}$. Since $\phi$ is a homeomorphism and $\mathcal{Z}$ is defined as $\phi^{-1}(C)$, the function $f\coloneqq\phi^{-1}\circ g$ belongs to $\mathcal{F}_{\mathcal{Z}}$. By the density result above, there exists a sequence $h_j\in\mathcal{N}$ such that $\mathcal{R}_{\mathrm{RAY}}h_j \to f$ in $\mathcal{X}_{d}$. Consequently,
    \begin{equation}
        \begin{aligned}
            \left\|\mathcal{T}_{\mathrm{RAY}}h_j-g\right\|_{\infty}
            &= \sup\limits_{s\in S} \left\|A\left(\bigl(\mathcal{R}_{\mathrm{RAY}}h_j\bigr)(s)-f(s)\right)\right\|_{2} \\
            &\leq \|A\|_{2} \left\|\mathcal{R}_{\mathrm{RAY}}h_j-f\right\|_{\infty}
            \to 0.
        \end{aligned}
    \end{equation}
    Thus, $\mathcal{F}_{C} \subseteq \closure[\mathcal{X}_{m}]{\mathcal{T}_{\mathrm{RAY}}(\mathcal{N})}$. Finally, $\mathcal{T}_{\mathrm{RAY}}(\mathcal{X}_{d}) \subseteq\mathcal{F}_{C}$ by construction, and $\mathcal{F}_{C}$ is closed in $\mathcal{X}_{m}$ because $C$ is closed. Hence, $\mathcal{F}_{C} = \closure[\mathcal{X}_{m}]{\mathcal{T}_{\mathrm{RAY}}(\mathcal{N})}$, completing the proof.
\end{proof}
In the original paper~\cite{tordesillas2023rayen}, the authors choose $\phi(z) = Az + c_0$ with orthonormal columns of $A$, so that $\phi$ is an affine isometric embedding. In this case, $\|\Phi f-\Phi g\|_{\infty}=\|f-g\|_{\infty}$ for $\Phi f\coloneqq\phi\circ f$, and the approximation error in the reduced coordinates in $\mathbb{R}^d$ is preserved after lifting to the original output coordinates in $\mathbb{R}^m$.

We note that the same result can be proved using Corollary~\ref{cor:hard_feas_exact_cont} instead of Theorem~\ref{thm:semi_open_exact}. Since it only requires routine arguments to prove continuity of $\mathcal{T}_{\mathrm{RAY}}$ on $\mathcal{Z}$, we leave this to the reader.

\subsection{Output Blending and Switching} \label{subsec:blending_switching}
These constructions combine the output of the raw function with a feasible alternative through blending or feasibility-dependent switching. We analyze the ideal indicator formulation of ECO here, while the output-blending construction of DecisionRuleNet~\citep{constanteflores2025enforcing} is analyzed in Appendix~\ref{app:blending_switching}.
\paragraph{ECO (ideal indicator).~(\cite{goertzen2025eco})}
\emph{ECO} learns a time-stepping map for dissipative chaotic dynamics. On a fixed spatial grid, the current state is represented by a vector $s\in S\subseteq\mathbb{R}^m$, and the raw prediction $h_\theta(s)\in\mathbb{R}^m$ represents the next state. The method couples this prediction with a quadratic energy certificate
\begin{equation}
    V(y)\coloneqq(y-w_c)^\top Q(y-w_c),
    \qquad Q=LL^\top\succ0,
    \label{eq:eco_fixed_certificate}
\end{equation}
where $L$ is the Cholesky factor of $Q$. The original architecture learns the certificate together with the dynamics, while we consider $w_c$ and $Q$ fixed throughout.

For fixed $\alpha\in(0,1)$ and $c>0$, the energy condition is
\begin{equation}
    V(y)\leq b(s),
    \qquad
    b(s)\coloneqq\alpha\max\{V(s),c\}.
    \label{eq:eco_energy_bound}
\end{equation}
This contracts the energy above level $c$ and keeps the next-state energy below $c$ whenever the current-state energy is at most $c$. It specifies the ellipsoidal feasible set $C(s)\coloneqq\{y\in\mathbb{R}^m:V(y)\leq b(s)\}$. Below, we allow any positive continuous bound $b:S\to(0,\infty)$.

The ideal indicator formulation in \citet[Section~4.2]{goertzen2025eco} leaves a feasible raw output unchanged and otherwise maps it to the boundary of $C(s)$:
\begin{equation} \label{eq:eco_ideal_actual}
    \Pi_{\mathrm{ECO}}^{\mathrm{id}}(s,y)
    \coloneqq
    \begin{cases}
        y, & V(y)\leq b(s),\\[1mm]
        w_c+\sqrt{b(s)}(L^\top)^{-1}
        \dfrac{y-w_c}{\|y-w_c\|_2},
        & V(y)>b(s).
    \end{cases}
\end{equation}
The second branch is well-defined whenever it is used and has energy exactly $b(s)$. The two branch formulas need not agree at feasible boundary points, so the correction can be discontinuous there. We establish universal approximation through semi-openness of the feasible target class.
\begin{theorem}[Universal approximation preservation of ECO] \label{thm:eco_indicator_ua}
    Let $\mathcal{X}=C(S;\mathbb{R}^m)$ and $\mathcal{Y}=B(S;\mathbb{R}^m)$, both equipped with the Euclidean supremum norm $\|\cdot\|_{\infty,2}$. For the correction $\Pi_{\mathrm{ECO}}^{\mathrm{id}}$ in~\eqref{eq:eco_ideal_actual}, define
    \begin{equation}
        (\mathcal{T}_{\mathrm{ECO}}^{\mathrm{id}}h)(s) \coloneqq \Pi_{\mathrm{ECO}}^{\mathrm{id}}(s,h(s)).
    \end{equation}
    Then $\mathcal{T}_{\mathrm{ECO}}^{\mathrm{id}}$ is hard feasible and preserves universal approximation.
\end{theorem}
\begin{proof}
The second branch is well-defined because $b(s)>0$, and its output has energy $b(s)$. Thus the operator is hard feasible and exact. The sets of feasible outputs $C(s)$ are uniformly bounded over $s\in S$ since $Q\succ0$ and $b$ is bounded, so the operator's codomain can be $B(S;\mathbb{R}^m)$. For a continuous feasible $f$, put $f_\theta=w_c+(1-\theta)(f-w_c)$, $0<\theta<1$, and $b_{\min}=\min\limits_{s\in S}b(s)>0$. Then $\|L^\top(f_\theta(s)-w_c)\|_2\leq(1-\theta)\sqrt{b(s)}$. Every $g\in\mathcal{X}$ with $\|g-f_\theta\|_\infty <\frac{\theta\sqrt{b_{\min}}}{2\|L^\top\|_2}$ therefore satisfies $V(g(s))<b(s)$ for all $s$. Hence $f_\theta$ is an interior point of the feasible function class. Since $f_\theta\to f$, that class is semi-open in $\mathcal{X}$. Theorem~\ref{thm:semi_open_exact} proves the claim.
\end{proof}
The theorem concerns the ideal indicator correction, and the finite-steepness sigmoid used for training in the original paper requires a separate analysis.
\subsection{Iterative Corrections}
\paragraph{HardNet++.}
HardNet++~\citep{goertzen2026hardnetpp} handles input-dependent equality and two-sided inequality constraints by damped local-linearization updates. In our notation, let $h_s:\mathbb{R}^m\to\mathbb{R}^{n_{\mathrm{eq}}}$ and $g_s:\mathbb{R}^m\to\mathbb{R}^{n_{\mathrm{ineq}}}$ be differentiable constraint maps, and let $b_s^l,b_s^u\in\mathbb{R}^{n_{\mathrm{ineq}}}$ satisfy $b_s^l\leq b_s^u$ componentwise. The feasible output-value set is
\begin{equation} \label{eq:hardnetpp_feasible_set}
    C(s)\coloneqq\left\{y\in\mathbb{R}^m:h_s(y)=0,\ b_s^l\leq g_s(y)\leq b_s^u\right\}.
\end{equation}
Following the original formulation, define the stacked constraint vector and signed violation residual by
\begin{equation} \label{eq:hardnetpp_constraint_residual}
    c_s(y)\coloneqq\begin{bmatrix}h_s(y)\\g_s(y)\end{bmatrix}, \qquad r_s(y)\coloneqq\begin{bmatrix}h_s(y)\\\operatorname{ReLU}(g_s(y)-b_s^u)-\operatorname{ReLU}(b_s^l-g_s(y))\end{bmatrix},
\end{equation}
where $\operatorname{ReLU}$ applies componentwise. Write $J_c(s,y)\coloneqq D_yc_s(y)$ and $V_s(y)\coloneqq\frac12\|r_s(y)\|_2^2$, so $V_s^{-1}(0)=C(s)$. For a fixed damping parameter $\varepsilon>0$, the correction starts at the raw value $y_0=y$ and performs
\begin{equation} \label{eq:hardnetpp_iteration}
    y_{k+1}=y_k-J_{c,k}^{\top}\left(J_{c,k}J_{c,k}^{\top}+\varepsilon I\right)^{-1}r_s(y_k), \qquad J_{c,k}\coloneqq J_c(s,y_k).
\end{equation}
Let $\Pi_K^{\mathrm{HN++}}(s,y)\coloneqq y_K$. We note that $J_c$ is the Jacobian of the constraint vector, not of the generally nonsmooth residual map $r_s$.
\begin{theorem}[Approximation and feasibility of HardNet++] \label{thm:hardnetpp_quantitative_ua}
    Suppose that $C(s)\neq\emptyset$ for every $s\in S$, that each $V_s$ satisfies~\eqref{eq:pg_smoothness_pl} with constants $0<\mu<\ell$ independent of $s$, and that, for some $G<\infty$,
    \begin{equation} \label{eq:hardnetpp_constraint_lipschitz}
        \|c_s(u)-c_s(v)\|_2\leq G\|u-v\|_2, \qquad \forall s\in S,\ \forall u,v\in\mathbb{R}^m.
    \end{equation}
    Fix $\varepsilon>\ell/2$ and set
    \begin{equation} \label{eq:hardnetpp_constants}
        \begin{aligned}
            c_{\varepsilon}&\coloneqq\min\left\{\frac1{\varepsilon}-\frac{\ell}{2\varepsilon^2},\frac1{\varepsilon+G^2}-\frac{\ell}{2(\varepsilon+G^2)^2}\right\}, \\
            q_{\varepsilon}&\coloneqq1-2\mu c_{\varepsilon}, \qquad A_{\varepsilon}\coloneqq\frac1{\varepsilon c_{\varepsilon}}\sqrt{\frac{\ell}{\mu}}.
        \end{aligned}
    \end{equation}
    Then the following statements hold.
    \begin{enumerate}[label=(\roman*),ref=(\roman*)]
        \item \label{thm_hardnetpp_quantitative_ua_item:i} \textbf{Pointwise guarantees.} We have $c_{\varepsilon}>0$ and $q_{\varepsilon}\in(0,1)$, and the conclusions of Theorem~\ref{thm:preconditioned_gradient_corrections} hold for $\Pi_K^{\mathrm{HN++}}$ with $q=q_{\varepsilon}$ and $A=A_{\varepsilon}$. In particular, the constants in~\eqref{eq:finite_iter_pointwise_bounds} may be chosen as $L_K=1+A_{\varepsilon}$ and $\beta_K=A_{\varepsilon}q_{\varepsilon}^{K/2}$.

        \item \label{thm_hardnetpp_quantitative_ua_item:ii} \textbf{Approximation and constraint violation bounds after finite iteration.} Take $\mathcal{X}\coloneqq C(S;\mathbb{R}^m)$ and $\mathcal{Y}\coloneqq B(S;\mathbb{R}^m)$, both equipped with the Euclidean supremum norm, and suppose that $\mathcal{F}_{\mathcal{X}}\neq\emptyset$. The induced operators $(\mathcal{T}_K^{\mathrm{HN++}}h)(s)\coloneqq\Pi_K^{\mathrm{HN++}}(s,h(s))$ are well-defined from $\mathcal{X}$ to $\mathcal{Y}$. For every $K\in\mathbb{N}$, every nonempty raw class $\mathcal{H}\subseteq\mathcal{X}$, and every $f\in\mathcal{F}_{\mathcal{X}}$,
        \begin{equation} \label{eq:hardnetpp_class_bounds}
            \begin{aligned}
                \operatorname{dist}_{\mathcal{Y}}\left(f,\mathcal{T}_K^{\mathrm{HN++}}(\mathcal{H})\right)&\leq(1+A_{\varepsilon})e_{\mathcal{H}}(f), \\
                \sup\limits_{h\in\mathcal{H}}\nu\left(\mathcal{T}_K^{\mathrm{HN++}}h\right)&\leq A_{\varepsilon}q_{\varepsilon}^{K/2}R_{\mathcal{H}},
            \end{aligned}
        \end{equation}
        where the second bound is stated for $R_{\mathcal{H}}<\infty$.

        \item \label{thm_hardnetpp_quantitative_ua_item:iii} \textbf{Limiting correction and universal approximation.} The limiting correction defines a well-defined operator $\mathcal{T}_\infty^{\mathrm{HN++}}:\mathcal{X}\to\mathcal{Y}$ satisfying
        \begin{equation} \label{eq:hardnetpp_operator_limit}
            \left\|\mathcal{T}_K^{\mathrm{HN++}}h-\mathcal{T}_\infty^{\mathrm{HN++}}h\right\|_{\infty,2}\leq A_{\varepsilon}q_{\varepsilon}^{K/2}\nu(h), \qquad h\in\mathcal{X},\ K\in\mathbb{N}.
        \end{equation}
        If $\mathcal{N}\subseteq\mathcal{X}$ is dense in $\mathcal{X}$, then
        \begin{equation} \label{eq:hardnetpp_ua}
            \begin{aligned}
                &\mathcal{F}_{\mathcal{X}}\subseteq\closure[\mathcal{Y}]{\mathcal{T}_K^{\mathrm{HN++}}(\mathcal{N})}, \qquad \forall K\in\mathbb{N}, \\
                &\mathcal{T}_\infty^{\mathrm{HN++}}(\mathcal{X})\subseteq\mathcal{F}_{\mathcal{Y}}, \\
                &\mathcal{F}_{\mathcal{X}}\subseteq\closure[\mathcal{Y}]{\mathcal{T}_\infty^{\mathrm{HN++}}(\mathcal{N})}.
            \end{aligned}
        \end{equation}
    \end{enumerate}
\end{theorem}
\begin{proof}
    We first prove item~\ref{thm_hardnetpp_quantitative_ua_item:i}. For a scalar interval $[l,u]$, the function $\frac12[\operatorname{ReLU}(t-u)-\operatorname{ReLU}(l-t)]^2$ is continuously differentiable, with derivative $\operatorname{ReLU}(t-u)-\operatorname{ReLU}(l-t)$. Applying the chain rule componentwise therefore gives $\nabla V_s(y)=J_c(s,y)^{\top}r_s(y)$. This identity holds also at active inequality boundaries, where the residual itself need not be differentiable. For any rectangular matrix $J$ and $\varepsilon>0$, $J^{\top}(JJ^{\top}+\varepsilon I)^{-1}=(J^{\top}J+\varepsilon I)^{-1}J^{\top}$. Hence~\eqref{eq:hardnetpp_iteration} is the preconditioned-gradient update
    \begin{equation} \label{eq:hardnetpp_preconditioned_form}
        y_{k+1}=y_k-B(s,y_k)\nabla V_s(y_k), \qquad B(s,u)\coloneqq\left(J_c(s,u)^{\top}J_c(s,u)+\varepsilon I_m\right)^{-1}.
    \end{equation}
    Differentiability and~\eqref{eq:hardnetpp_constraint_lipschitz} imply $\|J_c(s,u)\|_2\leq G$. Consequently,
    \begin{equation} \label{eq:hardnetpp_spectral_bounds}
        \frac1{\varepsilon+G^2}I_m\preceq B(s,u)\preceq\frac1{\varepsilon}I_m, \qquad \forall s\in S,\ \forall u\in\mathbb{R}^m.
    \end{equation}
    Thus Theorem~\ref{thm:preconditioned_gradient_corrections} applies with $a=(\varepsilon+G^2)^{-1}$ and $b=\varepsilon^{-1}$, since $\varepsilon>\ell/2$ implies $b<2/\ell$. Substitution into~\eqref{eq:pg_constants} gives precisely $c=c_{\varepsilon}$, $q=q_{\varepsilon}$, and $A=A_{\varepsilon}$.

    For item~\ref{thm_hardnetpp_quantitative_ua_item:ii}, fix $f_0\in\mathcal{F}_{\mathcal{X}}$. Conclusion of Theorem~\ref{thm:preconditioned_gradient_corrections} in item~\ref{thm_hardnetpp_quantitative_ua_item:i} gives
    \begin{equation}
        \sup\limits_{s\in S}\left\|\Pi_K^{\mathrm{HN++}}(s,h(s))-f_0(s)\right\|_2\leq(1+A_{\varepsilon})\|h-f_0\|_{\infty,2}<\infty,
    \end{equation}
    so every corrected output is bounded, and $(\mathcal{T}_K^{\mathrm{HN++}}h)(s)\coloneqq\Pi_K^{\mathrm{HN++}}(s,h(s))$ is well-defined as an operator from $\mathcal{X}$ to $\mathcal{Y}$. The inequalities in~\eqref{eq:hardnetpp_class_bounds} now follow from~\eqref{eq:finite_iter_class_bounds}, completing the proof of item~\ref{thm_hardnetpp_quantitative_ua_item:ii}.

    For item~\ref{thm_hardnetpp_quantitative_ua_item:iii}, fix $h\in\mathcal{X}$. By item~\ref{thm_hardnetpp_quantitative_ua_item:i}, for each fixed $s\in S$, the sequence $\left\{\Pi_K^{\mathrm{HN++}}(s,h(s))\right\}_{K\geq1}$ converges in $\mathbb{R}^m$ to $\Pi_\infty^{\mathrm{HN++}}(s,h(s))$. Define $\left(\mathcal{T}_\infty^{\mathrm{HN++}}h\right)(s)\coloneqq\Pi_\infty^{\mathrm{HN++}}(s,h(s))$. By continuity of the Euclidean norm,
    \begin{equation} \label{eq:hardnetpp_rel_lip}
        \begin{aligned}
            \left\|\Pi_\infty^{\mathrm{HN++}}(s,h(s))-f_0(s)\right\|_2
            &=\lim\limits_{K\to\infty}\left\|\Pi_K^{\mathrm{HN++}}(s,h(s))-f_0(s)\right\|_2 \\
            &\leq(1+A_{\varepsilon})\|h(s)-f_0(s)\|_2,
        \end{aligned}
    \end{equation}
    where the inequality follows from the second inequality in~\eqref{eq:pg_pointwise_conclusions} with $z=f_0(s)$. Taking supremum over $s\in S$ and using boundedness of $h$ and $f_0$, we obtain
    \begin{equation}
        \|\mathcal{T}_\infty^{\mathrm{HN++}}h\|_{\infty,2}\leq\|f_0\|_{\infty,2}+(1+A_{\varepsilon})\|h-f_0\|_{\infty,2}<\infty.
    \end{equation}
    Hence, $\mathcal{T}_\infty^{\mathrm{HN++}}$ is well-defined from $\mathcal{X}$ to $\mathcal{Y}=B(S;\mathbb{R}^m)$. Finally, applying~\eqref{eq:pg_limit_error} with $y=h(s)$ and taking supremum over $s\in S$ yields~\eqref{eq:hardnetpp_operator_limit}.

    Now suppose that $\mathcal{N}$ is dense in $\mathcal{X}$. Then $e_{\mathcal{N}}(f)=0$ for every $f\in\mathcal{F}_{\mathcal{X}}$, so the first inequality in~\eqref{eq:hardnetpp_class_bounds}, applied with $\mathcal{H}=\mathcal{N}$, proves the universal approximation claim for finite $K$. Moreover, Theorem~\ref{thm:preconditioned_gradient_corrections} gives $\Pi_\infty^{\mathrm{HN++}}(s,y)\in C(s)$ for every $s\in S$ and $y\in\mathbb{R}^m$, and hence $\mathcal{T}_\infty^{\mathrm{HN++}}(\mathcal{X})\subseteq\mathcal{F}_{\mathcal{Y}}$. Now~\eqref{eq:hardnetpp_rel_lip} implies that $\mathcal{T}_\infty^{\mathrm{HN++}}$ is $\mathcal{F}_{\mathcal{X}}$-relatively Lipschitz with constant $1+A_{\varepsilon}$. Corollary~\ref{cor:F_lip} therefore gives the universal approximation claim for the limiting case, completing the proof.
\end{proof}
The factor $q_{\varepsilon}$ coincides with the decay factor of $V_s$ identified in Theorem~1 of~\citet{goertzen2026hardnetpp}, with its smoothness constant denoted here by $\ell$. Theorem~\ref{thm:hardnetpp_quantitative_ua} complements this with exponential bounds on the distance to the feasible output-value sets, and a bound\textemdash{}independent of $K$\textemdash{}on the amplification of the approximation-error. In particular, the factor $1+A_{\varepsilon}$ transfers approximation bounds for arbitrary raw classes, including finite-capacity classes, uniformly over all iteration counts. When the raw neural network class is dense in $\mathcal{X}$, this yields universal approximation of $\mathcal{F}_{\mathcal{X}}$ for every finite $K$. We further establish convergence in the supremum norm, for each raw function, to a well-defined hard-feasible limiting operator that also preserves universal approximation. Thus, with the correction parameters fixed, increasing $K$ tightens the feasibility guarantee without requiring increasingly accurate raw approximants to maintain the same guaranteed approximation accuracy.

Theorem~\ref{thm:hardnetpp_quantitative_ua} is stated with $\mathcal{Y}=B(S;\mathbb{R}^m)$ because continuity of the constraint functions with respect to $s$ is not assumed. For the iteration~\eqref{eq:hardnetpp_iteration}, under the hypotheses of Theorem~\ref{thm:hardnetpp_quantitative_ua}, if $(s,y)\mapsto c_s(y)$ and $(s,y)\mapsto J_c(s,y)$ are additionally jointly continuous, and $s\mapsto b_s^l,b_s^u$ are continuous, then every finite correction maps $\mathcal{X}=C(S;\mathbb{R}^m)$ into itself. For each $h\in\mathcal{X}$, the convergence in~\eqref{eq:hardnetpp_operator_limit} is uniform over $s\in S$, so the limiting corrected output is also continuous. Hence, the conclusions of the theorem also hold with $\mathcal{Y}=\mathcal{X}$.
\paragraph{SnareNet.}
SnareNet~\citep{chu2026snarenet} combines a regularized Newton correction layer with adaptive constraint relaxation (AdaRel), a central component of its training procedure that progressively tightens the constraint bounds. We study the correction operator for the original constraint bounds, used in the final training epochs after the relaxation has been reduced to zero~\citep[Section~4.2]{chu2026snarenet}. Using the constraint maps and bounds in~\eqref{eq:hardnetpp_feasible_set}--\eqref{eq:hardnetpp_constraint_residual}, define
\begin{equation} \label{eq:snarenet_box_residual}
    Q_s\coloneqq\{0\}^{n_{\mathrm{eq}}}\times[b_s^l,b_s^u], \qquad r_s(y)=c_s(y)-P_{Q_s}\bigl(c_s(y)\bigr),
\end{equation}
where $P_{Q_s}$ denotes Euclidean projection onto $Q_s$. Thus, the projection residual in SnareNet is precisely the signed residual in~\eqref{eq:hardnetpp_constraint_residual}, with equality constraints represented by singleton intervals.

For a fixed regularization parameter $\lambda>0$, the unrelaxed update in~\citet[Equation~(7)]{chu2026snarenet} starts at $y_0=y$ and performs
\begin{equation} \label{eq:snarenet_iteration}
    y_{k+1}=y_k-\left(J_{c,k}^{\top}J_{c,k}+\lambda I_m\right)^{-1}J_{c,k}^{\top}r_s(y_k), \qquad J_{c,k}\coloneqq J_c(s,y_k).
\end{equation}
Let $\Pi_K^{\mathrm{SN}}(s,y)\coloneqq y_K$. As observed in~\citet[Section~4.3]{chu2026snarenet}, this is a preconditioned-gradient update for $V_s(y)=\frac12\|r_s(y)\|_2^2$. Moreover, for every rectangular matrix $J$ and $\lambda>0$, $\left(J^\top J+\lambda I\right)^{-1}J^\top=J^\top\left(JJ^\top+\lambda I\right)^{-1}$. Consequently, with the same constraint data and initialization, \eqref{eq:snarenet_iteration} coincides with the HardNet++ iteration~\eqref{eq:hardnetpp_iteration} when $\varepsilon=\lambda$. 

Under the hypotheses of Theorem~\ref{thm:hardnetpp_quantitative_ua} with $\varepsilon=\lambda$, all of its approximation and feasibility conclusions therefore apply to this SnareNet correction with the same constants. These include approximation bounds for arbitrary raw classes with a factor independent of $K$, exponential bounds on feasibility violation, and convergence to a hard-feasible limiting correction. For a dense raw class, universal approximation of feasible targets follows for every finite $K$ and for the limiting correction. The same approximation factor also applies to finitely terminating adaptive stopping rules by Remark~\ref{rem:adaptive_stopping}, with codomain $\mathcal Y=B(S;\mathbb{R}^m)$.

\paragraph{FSNet.}
FSNet~\citep{nguyen2026fsnet} was proposed to learn solution mappings for parametric constrained optimization problems by integrating a \emph{feasibility-seeking} step into neural network training and inference. Starting from the raw prediction, this step iteratively minimizes a squared constraint-violation objective, while the original optimization objective is evaluated at the corrected output in the training loss. We focus on this correction mechanism, which does not use the original optimization objective, and analyze its effect on approximation of arbitrary feasible target functions. Specifically, we consider the gradient-descent formulation in equations~(3)--(4) of the original paper. For each $s \in S$, let $h_s:\mathbb{R}^m\to\mathbb{R}^{n_{\mathrm{eq}}}$ and $g_s:\mathbb{R}^m\to\mathbb{R}^{n_{\mathrm{ineq}}}$ be continuously differentiable, and define
\begin{equation} \label{eq:fsnet_violation_energy}
    \begin{aligned}
        C(s)&\coloneqq
        \left\{y\in\mathbb{R}^m:
        h_s(y)=0,\ g_s(y)\leq0\right\},\\
        V_s(y)&\coloneqq
        \|h_s(y)\|_2^2+
        \|\operatorname{ReLU}(g_s(y))\|_2^2.
    \end{aligned}
\end{equation}
Thus $V_s^{-1}(0)=C(s)$. For a fixed step size $\eta>0$, the correction is
\begin{equation} \label{eq:fsnet_iteration}
    y_0=y,\qquad
    y_{k+1}=y_k-\eta\nabla V_s(y_k),\qquad
    \Pi_K^{\mathrm{FS}}(s,y)\coloneqq y_K.
\end{equation}
\begin{theorem}[Approximation and feasibility of FSNet] \label{thm:fsnet_quantitative_ua}
    Suppose that $C(s)\neq\emptyset$ for every $s\in S$ and that each $V_s$ satisfies~\eqref{eq:pg_smoothness_pl} globally on $\mathbb{R}^m$, with constants $0<\mu<\ell$ independent of $s$. Fix $0<\eta<\frac{2}{\ell}$ and set
    \begin{equation} \label{eq:fsnet_constants}
        q_\eta\coloneqq 1-2\mu\eta\left(1-\frac{\ell\eta}{2}\right),
        \qquad
        A_\eta\coloneqq \frac{1}{1-\frac{\ell\eta}{2}}\sqrt{\frac{\ell}{\mu}}.
    \end{equation}
    Then the following statements hold.
    \begin{enumerate}[label=(\roman*),ref=(\roman*)]
        \item \label{thm_fsnet_quantitative_ua_item:i}
        \textbf{Pointwise guarantees.}
        We have $q_\eta\in(0,1)$, and the conclusions of Theorem~\ref{thm:preconditioned_gradient_corrections} hold for $\Pi_K^{\mathrm{FS}}$ with $q=q_\eta$ and $A=A_\eta$. In particular, the constants in~\eqref{eq:finite_iter_pointwise_bounds} may be chosen as $L_K=1+A_\eta$ and $\beta_K=A_\eta q_\eta^{K/2}$.

        \item \label{thm_fsnet_quantitative_ua_item:ii}
        \textbf{Approximation and constraint violation bounds
        after finite iteration.}
        Take $\mathcal{X}\coloneqq C(S;\mathbb{R}^m)$ and
        $\mathcal{Y}\coloneqq B(S;\mathbb{R}^m)$, both equipped
        with the Euclidean supremum norm, and suppose that
        $\mathcal{F}_{\mathcal{X}}\neq\emptyset$. The operators
        $(\mathcal{T}_K^{\mathrm{FS}}h)(s)
        \coloneqq\Pi_K^{\mathrm{FS}}(s,h(s))$
        are well-defined from $\mathcal{X}$ to $\mathcal{Y}$.
        For every $K\in\mathbb{N}$, every nonempty raw class
        $\mathcal{H}\subseteq\mathcal{X}$, and every
        $f\in\mathcal{F}_{\mathcal{X}}$,
        \begin{equation} \label{eq:fsnet_class_bounds}
            \begin{aligned}
                \operatorname{dist}_{\mathcal{Y}}
                \left(f,\mathcal{T}_K^{\mathrm{FS}}(\mathcal{H})\right)
                &\leq(1+A_\eta)e_{\mathcal{H}}(f),\\
                \sup\limits_{h\in\mathcal{H}}
                \nu\left(\mathcal{T}_K^{\mathrm{FS}}h\right)
                &\leq A_\eta q_\eta^{K/2}R_{\mathcal{H}},
            \end{aligned}
        \end{equation}
        where the second bound is stated for
        $R_{\mathcal{H}}<\infty$.

        \item \label{thm_fsnet_quantitative_ua_item:iii}
        \textbf{Limiting correction and universal approximation.}
        In the function-space setting of
        item~\ref{thm_fsnet_quantitative_ua_item:ii},
        the pointwise limit induces a well-defined operator
        $\mathcal{T}_\infty^{\mathrm{FS}}:
        \mathcal{X}\to\mathcal{Y}$ satisfying
        \begin{equation} \label{eq:fsnet_operator_limit}
            \left\|
            \mathcal{T}_K^{\mathrm{FS}}h
            -\mathcal{T}_\infty^{\mathrm{FS}}h
            \right\|_{\infty,2}
            \leq A_\eta q_\eta^{K/2}\nu(h),
            \qquad h\in\mathcal{X},\ K\in\mathbb{N}.
        \end{equation}
        If $\mathcal{N}\subseteq\mathcal{X}$ is dense in
        $\mathcal{X}$, then
        \begin{equation} \label{eq:fsnet_ua}
            \begin{aligned}
                &\mathcal{F}_{\mathcal{X}}\subseteq
                \closure[\mathcal{Y}]
                {\mathcal{T}_K^{\mathrm{FS}}(\mathcal{N})},
                \qquad K\in\mathbb{N}\cup\{\infty\},\\
                &\mathcal{T}_\infty^{\mathrm{FS}}(\mathcal{X})
                \subseteq\mathcal{F}_{\mathcal{Y}}.
            \end{aligned}
        \end{equation}
    \end{enumerate}
\end{theorem}
\begin{proof}
    The function $t\mapsto\operatorname{ReLU}(t)^2$ is continuously differentiable with derivative $2\operatorname{ReLU}(t)$. Hence $V_s$ is continuously differentiable, including at active inequality boundaries, and
    \begin{equation}
        \nabla V_s(y) = 2D_yh_s(y)^\top h_s(y) + 2D_yg_s(y)^\top\operatorname{ReLU}(g_s(y)).
    \end{equation}
    Equation~\eqref{eq:fsnet_iteration} is therefore a preconditioned-gradient update with $B_k(s,u)=\eta I_m$. The inequalities in~\eqref{eq:pg_spectral_bounds} hold with $a=b=\eta$, and the constant $c$ in~\eqref{eq:pg_constants} becomes
    \begin{equation}
        c_\eta=\eta\left(1-\frac{\ell\eta}{2}\right)>0.
    \end{equation}
    Substituting these constants into Theorem~\ref{thm:preconditioned_gradient_corrections} proves item~\ref{thm_fsnet_quantitative_ua_item:i}.

   For every $f\in\mathcal{F}_{\mathcal{X}}$ and $h\in\mathcal{X}$, inequality~\eqref{eq:finite_iter_pointwise_bounds} in item~\ref{thm_fsnet_quantitative_ua_item:i} gives
    \begin{equation} \label{eq:fsnet_relative_bound}
        \left\|\mathcal{T}_K^{\mathrm{FS}}h-f\right\|_{\infty,2}
        \leq(1+A_\eta)\|h-f\|_{\infty,2}.
    \end{equation}
    Choosing one $f_0\in\mathcal{F}_{\mathcal{X}}$ shows that each corrected output is bounded, so $\mathcal{T}_K^{\mathrm{FS}}:\mathcal{X}\to\mathcal{Y}$ is well-defined. Then~\eqref{eq:finite_iter_class_bounds} yields item~\ref{thm_fsnet_quantitative_ua_item:ii}.

    Theorem~\ref{thm:preconditioned_gradient_corrections} further gives existence of a feasible pointwise limit $\Pi_\infty^{\mathrm{FS}}(s,y)$. Thus, taking limit $K\to\infty$ in~\eqref{eq:fsnet_relative_bound} shows that the induced operator $\mathcal{T}_\infty^{\mathrm{FS}}$ is bounded-valued and $\mathcal{F}_{\mathcal{X}}$-relatively Lipschitz with constant $1+A_\eta$. Taking supremum over $s$ in~\eqref{eq:pg_limit_error} proves~\eqref{eq:fsnet_operator_limit}. If $\mathcal{N}$ is dense in $\mathcal{X}$,~\eqref{eq:fsnet_class_bounds} gives universal approximation for finite $K$, and Corollary~\ref{cor:F_lip} gives it for the limiting operator. This proves item~\ref{thm_fsnet_quantitative_ua_item:iii}.
\end{proof}
For the step size $\eta=1/\ell$ used in Theorem~1 of~\citet{nguyen2026fsnet}, the constants simplify to
\begin{equation} \label{eq:fsnet_original_stepsize}
    q_\eta=1-\frac{\mu}{\ell},\qquad
    L_K=1+2\sqrt{\frac{\ell}{\mu}},\qquad
    \beta_K=2\sqrt{\frac{\ell}{\mu}}
    \left(1-\frac{\mu}{\ell}\right)^{K/2}.
\end{equation}
The decay factor $q_\eta$ is with respect to the initial distance to the feasible sets, and it coincides with the energy-decay factor in the theorem of the original paper.

As for HardNet++,~\eqref{eq:fsnet_relative_bound} holds uniformly in $K$ for the same raw approximant. Thus increasing the iteration count tightens the feasibility bound while the required approximation accuracy of the raw class remains independent of $K$.

\medskip
\noindent\emph{Adaptive stopping.}
The practical procedure described by~\citet{nguyen2026fsnet} allows tolerance-based termination, so the number of correction steps may depend on both the input and the raw prediction. In the function-space setting of Theorem~\ref{thm:fsnet_quantitative_ua}, set $\Pi_0^{\mathrm{FS}}(s,y)=y$ and let $\kappa:S\times\mathbb{R}^m\to\{0,1,\ldots\}$ be any stopping rule that returns a finite index for every $(s,y)$. Define
\begin{equation} \label{eq:fsnet_adaptive_operator}
    \bigl(\widehat{\mathcal{T}}_\kappa h\bigr)(s) \coloneqq \Pi_{\kappa(s,h(s))}^{\mathrm{FS}}(s,h(s)).
\end{equation}
Taking supremum over $s$ on the inequality~\eqref{eq:fsnet_relative_bound} with $K=\kappa(s,h(s))$, which also holds trivially at $K=0$, gives
\begin{equation} \label{eq:fsnet_adaptive_relative_bound}
    \left\|\widehat{\mathcal{T}}_\kappa h-f\right\|_{\infty,2}
    \leq (1+A_\eta)\|h-f\|_{\infty,2},
    \qquad h\in\mathcal{X},\quad f\in\mathcal{F}_{\mathcal{X}}.
\end{equation}
Since $\mathcal{F}_{\mathcal{X}}\neq\emptyset$, this implies that every corrected output is bounded, so $\widehat{\mathcal{T}}_\kappa:\mathcal{X}\to\mathcal{Y}$ is well-defined with $\mathcal{Y}=B(S;\mathbb{R}^m)$. Taking infimum over any nonempty raw class $\mathcal{H}\subseteq\mathcal{X}$ yields
\begin{equation} \label{eq:fsnet_adaptive_class_bound}
    \operatorname{dist}_{\mathcal{Y}} \left(f,\widehat{\mathcal{T}}_\kappa(\mathcal{H})\right) \leq (1+A_\eta)e_{\mathcal{H}}(f), \qquad f\in\mathcal{F}_{\mathcal{X}},
\end{equation}
so any dense raw class retains universal approximation of $\mathcal{F}_{\mathcal{X}}$ in the $\mathcal{Y}$-topology. Neither continuity of $\kappa$ nor a common upper bound on the stopping indices is required for these approximation conclusions. The feasibility bound in~\eqref{eq:fsnet_class_bounds} likewise remains valid with $K=\kappa(s,y)$.

For the fixed-iteration operators $\mathcal{T}_K^{\mathrm{FS}}$ and their limit $\mathcal{T}_\infty^{\mathrm{FS}}$, the conclusions of Theorem~\ref{thm:fsnet_quantitative_ua} also hold with $\mathcal{Y}=\mathcal{X}$ if $(s,y)\mapsto\nabla V_s(y)$ is jointly continuous. So every fixed-iteration correction preserves continuity, and~\eqref{eq:fsnet_operator_limit} gives uniform convergence for each raw function. However, we note that adaptive stopping can introduce discontinuities in the corrected output as a function of $s$, so taking $\mathcal{Y}=\mathcal{X}$ requires a separate verification.

\medskip
\noindent\emph{Convex violation objectives.}
If each $V_s$ is additionally convex, one can take the approximation factor $L_K=1$. Under the setting of Theorem~\ref{thm:preconditioned_gradient_corrections}, $\nabla V_s(z)=0$ for $z\in C(s)$ and co-coercivity of the gradient of a convex function give
\begin{equation}
    \begin{aligned}
        \|y-\eta\nabla V_s(y)-z\|_2^2
        &\leq\|y-z\|_2^2
        -\eta\left(\frac{2}{\ell}-\eta\right)
        \|\nabla V_s(y)\|_2^2\\
        &\leq\|y-z\|_2^2.
    \end{aligned}
\end{equation}
Iteration yields $\left\|\Pi_K^{\mathrm{FS}}(s,y)-z\right\|_2\leq\|y-z\|_2$, and therefore
\begin{equation}
    \operatorname{dist}_{\mathcal{Y}} \left(f,\mathcal{T}_K^{\mathrm{FS}}(\mathcal{H})\right) \leq e_{\mathcal{H}}(f).
\end{equation}
This conclusion does not require the Polyak--\L{}ojasiewicz condition. The same conclusion applies to the adaptively stopped operator defined in~\eqref{eq:fsnet_adaptive_operator}. Under the hypotheses of Theorem~\ref{thm:fsnet_quantitative_ua}, the violation factor can also be sharpened to $\beta_K=\min\left\{1,A_\eta q_\eta^{K/2}\right\}$.

\section{Rigidity Results on Hard-Feasible Local Operators} \label{sec:rigidity}
We now examine the limits of local correction beyond pointwise output-value constraints. For the constraint classes considered below, we establish a rigidity result that every germ-local correction operator that is hard-feasible on all of $C(S;\mathbb{R}^m)$ is a constant map, i.e., it returns the same feasible function for every raw function. Its restriction to any raw neural network class therefore cannot approximate distinct feasible targets. Retaining both hard feasibility and expressivity in these settings requires restricting the raw domain on which feasibility is enforced or using a nonlocal correction.

The underlying mechanism is the ability to combine local behaviors independently on relatively open sets with disjoint closures. The space \(C(S;\mathbb{R}^m)\) has this property, expressed by surjectivity of its joint restriction maps, and germ-locality transfers it to the operator's image. For the feasible classes considered here, any two distinct functions admit local restrictions that cannot be jointly realized by a feasible function, forcing the image to be a singleton. We first formalize this mechanism as a general criterion, then apply it to equicontinuous feasible classes and shape constraints, including monotonicity and convexity. We also illustrate how restricting the raw function class can facilitate constraint enforcement by germ-local correction while circumventing this obstruction.
\begin{lemma}\label{lem:germ_local_range_restriction}
    Let $\mathcal{X}$ and $\mathcal{Y}$ be classes of functions from $S$ to $\mathbb{R}^m$. Suppose that, for every pair of relatively open sets $U,V\subseteq S$ with disjoint closures, the joint restriction map $\operatorname{Res}^{\mathcal{X}}_{U,V}: \mathcal{X} \to \mathcal{X}\vert_U \times \mathcal{X}\vert_V$ is surjective. If $\mathcal{T}:\mathcal{X}\to\mathcal{Y}$ is germ-local, then, for every such pair $U$ and $V$, the joint restriction map $\operatorname{Res}^{\mathcal{T}(\mathcal{X})}_{U,V}: \mathcal{T}(\mathcal{X}) \to \mathcal{T}(\mathcal{X})\vert_U \times \mathcal{T}(\mathcal{X})\vert_V$ is surjective.
\end{lemma}
\begin{proof}
    Fix relatively open sets $U,V\subseteq S$ with disjoint closures and $q, r \in \mathcal{T}(\mathcal{X})$. There exist $f,g\in\mathcal{X}$ satisfying $\mathcal{T}(f)=q$ and $\mathcal{T}(g)=r$. By surjectivity of $\operatorname{Res}^{\mathcal{X}}_{U,V}$, there exists $h\in\mathcal{X}$ such that $h\vert_U=f\vert_U$ and $h\vert_V=g\vert_V$. Since $U$ and $V$ are relatively open, germ-locality gives $\mathcal{T}(h)\vert_U = \mathcal{T}(f)\vert_U = q\vert_U$ and $\mathcal{T}(h)\vert_V = \mathcal{T}(g)\vert_V = r\vert_V$. Since $\mathcal{T}(h)\in\mathcal{T}(\mathcal{X})$, it follows that $(q\vert_U,r\vert_V) \in \operatorname{Im}\Bigl(\res[\mathcal{T}(\mathcal{X})]{U}{V}\Bigr)$. This completes the proof.
\end{proof}
\begin{theorem}\label{thm:restriction_map_rigidity}
    Let $\mathcal{X}$ and $\mathcal{Y}$ be classes of functions from $S$ to $\mathbb{R}^m$. Suppose that, for every pair of relatively open sets $U,V\subseteq S$ with disjoint closures, $\res[\mathcal{X}]{U}{V}$ is surjective. Let $\mathcal F_{\mathcal{Y}} \subseteq \mathcal{Y}$ be nonempty. Suppose that, for every pair of distinct functions $q,r\in\mathcal F_{\mathcal{Y}}$, there exist relatively open sets $U,V\subseteq S$ with disjoint closures such that $\bigl(q\vert_U,r\vert_V\bigr) \notin \operatorname{Im} \Bigl(\res[\mathcal{F}_{\mathcal{Y}}]{U}{V}\Bigr)$. Then every germ-local operator $\mathcal{T}:\mathcal{X} \to \mathcal{Y}$ that is hard-feasible with respect to $\mathcal F_{\mathcal{Y}}$ is constant as an operator: there exists $q_\star\in\mathcal{F}_{\mathcal{Y}}$ such that $\mathcal{T}(f)=q_\star$ for all $f\in \mathcal{X}$.
\end{theorem}
\begin{proof}
    Let $\mathcal{T}:\mathcal{X}\to\mathcal{Y}$ be germ-local and hard-feasible with respect to $\mathcal F_{\mathcal Y}$. Suppose, for contradiction, that there exist $f,g\in\mathcal{X}$ such that $q\coloneqq\mathcal{T}(f)$ and $r\coloneqq\mathcal{T}(g)$ are distinct. By hard feasibility, $q,r\in\mathcal F_{\mathcal Y}$. Hence, by assumption, there exist relatively open sets $U,V\subseteq S$ with disjoint closures such that $\bigl(q\vert_U,r\vert_V\bigr)\notin\operatorname{Im}\Bigl(\res[\mathcal F_{\mathcal Y}]{U}{V}\Bigr)$. On the other hand, Lemma~\ref{lem:germ_local_range_restriction} implies that $\res[\mathcal{T}(\mathcal{X})]{U}{V}$ is surjective. Since $q,r\in\mathcal{T}(\mathcal{X})$, we have $q\vert_U\in\mathcal{T}(\mathcal{X})\vert_U$ and $r\vert_V\in\mathcal{T}(\mathcal{X})\vert_V$. Therefore, there exists $p\in\mathcal{T}(\mathcal{X})$ such that $p\vert_U=q\vert_U$ and $p\vert_V=r\vert_V$. Hard feasibility gives $p\in\mathcal F_{\mathcal Y}$, and thus $\bigl(q\vert_U,r\vert_V\bigr)\in\operatorname{Im}\Bigl(\res[\mathcal F_{\mathcal Y}]{U}{V}\Bigr)$, which is a contradiction. Therefore, $\mathcal{T}$ is constant as an operator.
\end{proof}
\begin{remark}\label{rem:restriction_surjectivity_examples}
    For every pair of relatively open sets $U,V\subseteq S$ with disjoint closures, the joint restriction maps $\res[C(S;\mathbb{R}^m)]{U}{V}$ and $\res[B(S;\mathbb{R}^m)]{U}{V}$ are surjective. The former can be shown by Urysohn's lemma because $S$ is a normal topological space, and the latter is trivial. Moreover, the feasible class $\mathcal{F}_{\mathcal{Y}}$ in Theorem~\ref{thm:closed_pointwise_existence} also has surjective joint restriction maps. Since feasibility is imposed independently at each input and $\mathcal{Y}=B(S;\mathbb{R}^m)$, any two feasible restrictions on $U$ and $V$ can be combined pointwise and completed outside $U\cup V$ using any fixed function in $\mathcal{F}_{\mathcal{Y}}$.
\end{remark}
Since pointwise-locality implies germ-locality, Theorem~\ref{thm:restriction_map_rigidity} also applies to pointwise-local operators. We now apply it to several constraint classes, starting with equicontinuous feasible classes.
\subsection{Equicontinuous Feasible Classes} \label{subsec:equicontinuous_feasible_classes}
\begin{theorem} \label{thm:equicontinuous_trivial}
    Suppose that the input domain $S$ has no isolated points, and let $\mathcal{F}\subset C(S;\mathbb{R}^m)$ be nonempty and equicontinuous. Suppose that an operator $\mathcal{T}:C(S;\mathbb{R}^m)\to C(S;\mathbb{R}^m)$ is germ-local and hard feasible with respect to $\mathcal{F}$. Then $\mathcal{T}$ is constant as an operator.
\end{theorem}
\begin{proof}
    By Remark~\ref{rem:restriction_surjectivity_examples}, $\res[C(S;\mathbb{R}^m)]{U}{V}$ is surjective for every pair of relatively open sets $U,V\subseteq S$ with disjoint closures. We verify the remaining assumption of Theorem~\ref{thm:restriction_map_rigidity}. Fix distinct functions $q,r\in\mathcal{F}$. Then there exists $x\in S$ such that $\delta\coloneqq\|q(x)-r(x)\|>0$. By equicontinuity, there exists a relatively open neighborhood $W$ of $x$ such that
    \begin{equation}
        \|p(y)-p(x)\|<\frac{\delta}{3}, \qquad \forall p\in\mathcal{F},\ \forall y\in W.
    \end{equation}
    Since $S$ has no isolated points, choose $y\in W\setminus\{x\}$. In particular,
    \begin{equation}
        \|r(y)-q(x)\| \geq \|r(x)-q(x)\|-\|r(x)-r(y)\| > \frac{2\delta}{3}.
    \end{equation}
    Choose relatively open neighborhoods $U$ of $x$ and $V$ of $y$ with disjoint closures. Suppose, for contradiction, that $\bigl(q\vert_U,r\vert_V\bigr) \in \operatorname{Im}\Bigl(\res[\mathcal{F}]{U}{V}\Bigr)$. Then there exists $p\in\mathcal{F}$ such that $p\vert_U=q\vert_U$ and $p\vert_V=r\vert_V$. Hence,
    \begin{equation}
        \|p(y)-p(x)\|
        =
        \|r(y)-q(x)\|
        >
        \frac{2\delta}{3}.
    \end{equation}
    However, since $y\in W$, equicontinuity gives $\|p(y)-p(x)\| < \frac{\delta}{3}$, which is a contradiction. Therefore, $\bigl(q\vert_U,r\vert_V\bigr) \notin \operatorname{Im}\Bigl(\res[\mathcal{F}]{U}{V}\Bigr)$. Then Theorem~\ref{thm:restriction_map_rigidity} completes the proof.
\end{proof}
A class of functions satisfying a common Lipschitz bound is equicontinuous, yielding the following immediate consequence.
\begin{theorem}[Lipschitz continuity constraints] \label{thm:lipschitz_trivial}
    For an input domain $S$ with no isolated points and $L\geq 0$, define
    \begin{equation}
        \mathcal{F}_L \coloneqq \left\{f\in C(S;\mathbb{R}^m) : \|f(x)-f(y)\|\leq L\|x-y\|,\ \forall x,y\in S\right\}.
    \end{equation}
    Suppose $\mathcal{T}:C(S;\mathbb{R}^m)\to C(S;\mathbb{R}^m)$ is germ-local and hard feasible with respect to $\mathcal{F}_L$. Then $\mathcal{T}$ is constant as an operator.
\end{theorem}
Theorem~\ref{thm:lipschitz_trivial} rules out any nonconstant germ-local correction that enforces a prescribed Lipschitz bound on the entire $C(S;\mathbb{R}^m)$. An alternative is to encode the bound directly into the network parameterization, as in \citet{wang2023direct}, although universal approximation guarantees for this particular parameterization remain unresolved.

Other constraints that lead to equicontinuous feasible classes include ODE constraints. We consider a slightly more general case of parametrized ODEs, where the solution is a function of both time and parameters while equicontinuity should be interpreted only with respect to time.
\begin{theorem}[Parametrized ODE constraints]\label{thm:parametrized_ode_trivial}
    Let $I=[0,T]$ with $T>0$, let $P\subset\mathbb{R}^d$ and $K\subset\mathbb{R}^m$ be compact, and let $F:I\times K\times P\to\mathbb{R}^m$ be uniformly bounded: $\sup\limits_{(t,z,p)\in I \times K \times P}\|F(t,z,p)\|<M$. Define
    \begin{equation}
        \mathcal{F}_{\mathrm{ODE}}
        \coloneqq
        \left\{
            z\in B(I\times P;K):
            z(\cdot,p)\in AC(I;K)
            \text{ and }
            \dot z(t,p)=F(t,z(t,p),p)
            \text{ a.e. }t,
            \ \forall p\in P
        \right\},
    \end{equation}
    and suppose that $\mathcal{F}_{\mathrm{ODE}}$ is nonempty. Then every germ-local operator $\mathcal{T}:C(I\times P;\mathbb{R}^m)\to B(I\times P;\mathbb{R}^m)$ that is hard-feasible with respect to $\mathcal{F}_{\mathrm{ODE}}$ is constant as an operator.
\end{theorem}
\begin{proof}
    For each $p\in P$, the family $\left\{z(\cdot,p): z\in\mathcal{F}_{\mathrm{ODE}}\right\}$ is $M$-Lipschitz on $I$, where the constant $M$ is uniform over $p\in P$. Fix distinct $q,r\in\mathcal{F}_{\mathrm{ODE}}$. Then there exists $(t_0,p_0)\in I\times P$ such that $q(t_0,p_0)\neq r(t_0,p_0)$. Applying the arguments of the proof of Theorem~\ref{thm:equicontinuous_trivial} along $I\times\{p_0\}$, using two nearby points $x = (t_0,p_0)$ and $y = (s,p_0)$, shows that there exist relatively open sets $U,V\subseteq I\times P$ with disjoint closures such that $\bigl(q\vert_U,r\vert_V\bigr) \notin \operatorname{Im}\Bigl(\res[\mathcal{F}_{\mathrm{ODE}}]{U}{V}\Bigr)$. Theorem~\ref{thm:restriction_map_rigidity} then completes the proof.
\end{proof}

PDE constraints can often lead to equicontinuous feasible classes as well, when the solution class admits a uniform modulus of continuity.
\begin{remark}[Uniform modulus of continuity and PDE constraints]\label{rem:uniform_modulus_pde}
    Let $S$ have no isolated points. A convenient sufficient condition for Theorem~\ref{thm:equicontinuous_trivial} is that a nonempty feasible class $\mathcal{F}\subseteq C(S;\mathbb{R}^m)$ admits a common modulus of continuity. Namely, suppose that there exists a function $\omega:[0,\infty)\to[0,\infty)$ satisfying $\omega(r)\to0$ as $r\downarrow0$ and
    \begin{equation}
        \left\|q(x)-q(y)\right\|
        \leq
        \omega\left(\|x-y\|\right),
        \qquad
        \forall q\in\mathcal{F},\ \forall x,y\in S.
    \end{equation}
    Then $\mathcal{F}$ is equicontinuous, and hence every germ-local operator $\mathcal{T}:C(S;\mathbb{R}^m)\to C(S;\mathbb{R}^m)$ that is hard-feasible with respect to $\mathcal{F}$ is constant as an operator.

    Classical quantitative regularity estimates provide such common moduli for many classes of scalar second-order PDEs, as well as for systems for which analogous estimates are available. Under uniform structural assumptions and uniform bounds on the solutions and PDE data, Schauder estimates for equations with H\"older-continuous coefficients and data \citep{Schauder1934,Friedman1958Boundary}, De Giorgi--Nash--Moser estimates for divergence-form elliptic and parabolic equations with bounded measurable coefficients \citep{DeGiorgi1957,Nash1958,Moser1960,Moser1964}, and Krylov--Safonov estimates for nondivergence-form elliptic and parabolic equations with measurable coefficients \citep{KrylovSafonov1981,Safonov1983} yield uniform interior H\"older estimates. More precisely, on every compact subdomain $K\Subset\Omega$, these estimates typically provide constants $\alpha\in(0,1)$ and $C_K<\infty$, independent of the individual solution, such that
    \begin{equation}
        \left\|q(x)-q(y)\right\|
        \leq
        C_K\|x-y\|^\alpha,
        \qquad
        \forall q\in\mathcal{F},\ \forall x,y\in K.
    \end{equation}
    Thus, any solution family satisfying the corresponding uniform structural and data bounds is equicontinuous on $K$, and Theorem~\ref{thm:equicontinuous_trivial} applies with $S=K$. Equicontinuity up to the boundary additionally requires the corresponding boundary estimates and uniform assumptions on the domain and boundary data. For parabolic equations, the analogous estimates are commonly stated with respect to the parabolic metric and likewise yield a common modulus of continuity on compact space--time subdomains.
\end{remark}
\subsection{Shape Constraints} \label{subsec:shape_constraints}
Equicontinuity provides a sufficient condition for rigidity, but it is not necessary. Shape constraints such as monotonicity and convexity do not impose a common modulus of continuity on their feasible classes. Nevertheless, they constrain how function values at different inputs can coexist, so local restrictions of distinct feasible functions need not admit a common feasible extension. We show that this incompatibility also forces germ-local corrections that are hard-feasible on the entire continuous raw class to be constant. We then discuss the architectural implications of these results and illustrate how restricting the raw function class can circumvent this obstruction while retaining an expressive local correction.
\begin{theorem}[Monotonicity constraints]\label{thm:monotonicity_trivial}
    Let $S=\prod\limits_{i=1}^n[a_i,b_i]\subset\mathbb{R}^n$, where $a_i<b_i$ for every $i\in\{1,\ldots,n\}$, and equip $S$ with the componentwise order
    \begin{equation}
        x\preceq y \quad\Longleftrightarrow\quad x_i\leq y_i, \qquad \forall i\in\{1,\ldots,n\}.
    \end{equation}
    Define the feasible class of coordinatewise nondecreasing functions by
    \begin{equation}
        \mathcal{F}_{\mathrm{mon}} \coloneqq \left\{ q\in C(S;\mathbb{R}): q(x)\leq q(y), \quad \forall x,y\in S \text{ satisfying }x\preceq y \right\}.
    \end{equation}
    Then every germ-local operator $\mathcal{T}:C(S;\mathbb{R})\to C(S;\mathbb{R})$ that is hard-feasible with respect to $\mathcal{F}_{\mathrm{mon}}$ is constant as an operator.
\end{theorem}
\begin{proof}
    By Remark~\ref{rem:restriction_surjectivity_examples}, $\res[C(S;\mathbb{R})]{U}{V}$ is surjective for every pair of relatively open sets $U,V\subseteq S$ with disjoint closures. Fix distinct functions $q,r\in\mathcal{F}_{\mathrm{mon}}$. Since $\operatorname{int}(S)$ is dense in $S$, there exists $x\in\operatorname{int}(S)$ such that $q(x)\neq r(x)$. Without loss of generality, suppose that $q(x)>r(x)$, and choose $y\succ x$ sufficiently close to $x$ such that $r(y)<q(x)$. Then choose relatively open neighborhoods $U$ of $x$ and $V$ of $y$ with disjoint closures. Any $p\in\mathcal{F}_{\mathrm{mon}}$ satisfying $p\vert_U=q\vert_U$ and $p\vert_V=r\vert_V$ would violate monotonicity at $x$ and $y$. Hence, $\bigl(q\vert_U,r\vert_V\bigr) \notin \operatorname{Im}\Bigl(\res[\mathcal{F}_{\mathrm{mon}}]{U}{V}\Bigr)$. Theorem~\ref{thm:restriction_map_rigidity} then completes the proof.
\end{proof}
\begin{theorem}[Convexity constraints]\label{thm:convexity_trivial}
    Let $S\subseteq\mathbb{R}^n$ be a compact convex set satisfying $\dim(\aff{S})\geq 1$, and define
    \begin{equation}
        \mathcal{F}_{\mathrm{cvx}} \coloneqq \left\{ q\in C(S;\mathbb{R}): q\bigl((1-\lambda)x+\lambda y\bigr) \leq (1-\lambda)q(x)+\lambda q(y), \quad \forall x,y\in S,\ \forall\lambda\in[0,1] \right\}.
    \end{equation}
    Then every germ-local operator $\mathcal{T}:C(S;\mathbb{R})\to C(S;\mathbb{R})$ that is hard-feasible with respect to $\mathcal{F}_{\mathrm{cvx}}$ is constant as an operator.
\end{theorem}
\begin{proof}
    By Remark~\ref{rem:restriction_surjectivity_examples}, $\res[C(S;\mathbb{R})]{U}{V}$ is surjective for every pair of relatively open sets $U,V\subseteq S$ with disjoint closures. We verify the remaining assumption of Theorem~\ref{thm:restriction_map_rigidity}. Fix distinct functions $q,r\in\mathcal{F}_{\mathrm{cvx}}$. Since $\relint{S}$ is dense in $S$ and $q-r$ is continuous, there exists $x\in\relint{S}$ such that $q(x)\neq r(x)$.

    Without loss of generality, suppose that $q(x)>r(x)$. Choose a nonzero vector $v\in\operatorname{span}(S-S)$. Since $x\in\relint{S}$, for every sufficiently small $t>0$, the points $x^{-}\coloneqq x-tv$ and $x^{+}\coloneqq x+tv$ belong to $S$. By continuity of $r$, $t>0$ can be chosen sufficiently small such that $\frac{r(x^{-})+r(x^{+})}{2} < q(x)$. Choose relatively open neighborhoods $U_0$, $U_{-}$, and $U_{+}$ of $x$, $x^{-}$, and $x^{+}$, respectively, with pairwise disjoint closures, and define $U\coloneqq U_0$ and $V\coloneqq U_{-}\cup U_{+}$. Suppose, for contradiction, that $\bigl(q\vert_U,r\vert_V\bigr) \in \operatorname{Im}\Bigl(\res[\mathcal{F}_{\mathrm{cvx}}]{U}{V}\Bigr)$. Then there exists $p\in\mathcal{F}_{\mathrm{cvx}}$ such that $p\vert_U=q\vert_U$ and $p\vert_V=r\vert_V$. Since $x=(x^{-}+x^{+})/2$, convexity of $p$ gives
    \begin{equation}
        q(x) = p(x) \leq \frac{p(x^{-})+p(x^{+})}{2} = \frac{r(x^{-})+r(x^{+})}{2} < q(x),
    \end{equation}
    which is a contradiction. Thus, there exist relatively open sets $U,V\subseteq S$ with disjoint closures such that $\bigl(q\vert_U,r\vert_V\bigr) \notin \operatorname{Im}\Bigl(\res[\mathcal{F}_{\mathrm{cvx}}]{U}{V}\Bigr)$. Theorem~\ref{thm:restriction_map_rigidity} then completes the proof.
\end{proof}
Theorems~\ref{thm:monotonicity_trivial} and~\ref{thm:convexity_trivial}, together with Theorem~\ref{thm:lipschitz_trivial}, rule out expressive constraint enforcement through germ-local corrections that are hard-feasible on the entire $C(S;\mathbb{R})$, regardless of the expressive power of the backbone. This provides an a posteriori structural explanation for why existing approaches have encoded these constraints directly into network parameterizations. For example, \citet{wang2023direct} directly parameterize Lipschitz-bounded networks, while \citet{runje2023constrained} and \citet{amos2017input} enforce monotonicity and convexity, respectively, through restrictions on network weights and activation functions. 

However, direct parameterization is not the only way to circumvent this obstruction. One may instead restrict the raw function class while retaining a local correction, or employ a nonlocal correction on the unrestricted raw class. Importantly, restricting the raw class need not require encoding the desired constraint itself into the backbone. To illustrate this possibility, return to the box domain $S$ in Theorem~\ref{thm:monotonicity_trivial}. For a fixed $L>0$, consider the raw function class
\begin{equation}
    \mathcal{X}_L \coloneqq \left\{ h\in C(S;\mathbb{R}): |h(x)-h(y)|\leq L\|x-y\|_1,\ \forall x,y\in S \right\},
\end{equation}
and define the pointwise-local correction
\begin{equation}
    \left(\mathcal{T}_L h\right)(x) \coloneqq h(x)+L\sum_{i=1}^{n}x_i, \qquad h\in\mathcal{X}_L.
\end{equation}
For any $x\preceq y$, the Lipschitz bound gives
\begin{equation}
    \left(\mathcal{T}_L h\right)(y) - \left(\mathcal{T}_L h\right)(x) \geq -L\|y-x\|_1 + L\sum_{i=1}^{n}(y_i-x_i)=0.
\end{equation}
Thus, $\mathcal{T}_L$ enforces monotonicity on $\mathcal{X}_L$. This is the residual-connection construction of~\citet{nolte2023expressive} recast as correction operator form.

The restriction on the raw function class does not prevent approximation of the intended monotone Lipschitz target class, as we show now. First, it is easy to see that $\mathcal{T}_L(\mathcal{X}_L) = \mathcal{F}_{\mathrm{mon}}\cap\mathcal{X}_{2L}$. For any $f\in\mathcal{F}_{\mathrm{mon}}\cap\mathcal{X}_{2L}$, the function $h_f(x)\coloneqq f(x)-L\sum\limits_{i=1}^n x_i$ belongs to $\mathcal{X}_L$, as follows from monotonicity and the $2L$-Lipschitz bound along coordinatewise segments. Since $\mathcal{T}_L(h_f)=f$ and $\|\mathcal{T}_L(h)-f\|_\infty = \|h-h_f\|_\infty$, any raw neural network class $\mathcal{N}_L\subseteq\mathcal{X}_L$ that is dense in $\mathcal{X}_L$ yields universal approximation of $\mathcal{F}_{\mathrm{mon}}\cap\mathcal{X}_{2L}$ after correction. Suitable norm-constrained GroupSort networks provide such a raw approximation class~\citep{anil2019sorting}.

Viewed through Theorem~\ref{thm:restriction_map_rigidity}, this construction circumvents the rigidity obstruction because the joint-restriction maps of the Lipschitz-constrained raw class $\mathcal{X}_L$ are not surjective, unlike $C(S;\mathbb{R})$. The independent combination of local behaviors underlying Theorem~\ref{thm:restriction_map_rigidity} is therefore no longer available.

It is noteworthy that the auxiliary Lipschitz constraint does not itself imply monotonicity. Rather, it limits the possible decrease of the raw function so that the local correction can compensate for it. This illustrates a broader design possibility. \emph{An auxiliary restriction different from the target constraint may enable expressive local enforcement by excluding incompatible local behaviors while preserving sufficiently rich preimages of feasible targets.}
\section{Conclusion} \label{sec:conclusion}
We have developed a unified theory of when approximation and constraint enforcement can be assigned to separate modules without losing the ability to approximate feasible targets. By treating correction as an operator between function spaces, we obtain reusable conditions for transferring raw approximation guarantees to corrected models and establish new guarantees for existing architectures. 

For iterative corrections, our analysis separates progress toward feasibility from the amplification of approximation error. Under the stated assumptions for preconditioned-gradient updates, the amplification remains bounded independently of the iteration count while violation bounds decay exponentially. Consequently, additional correction steps can tighten the feasibility guarantee while maintaining a prescribed approximation accuracy with a single raw approximant and an iteration-independent sufficient parameter budget.

The rigidity results establish a fundamental limitation of local constraint enforcement for several constraint classes. For these constraints, any germ-local correction that enforces hard feasibility on the entire $C(S;\mathbb{R}^m)$ must map every raw function to the same function. Increasing backbone capacity cannot overcome this loss of expressivity.

Beyond establishing this impossibility, our results also provide guidance for architectural design. Revisiting the monotonicity construction of \citet{nolte2023expressive}, we illustrate how an auxiliary Lipschitz restriction on the raw function class enables pointwise-local correction for enforcing monotonicity while retaining universal approximation. This example suggests a broader design possibility: suitably restricting the raw function class through properties other than the target constraint may enable expressive local constraint enforcement.

A natural next question is to characterize more generally which auxiliary restrictions on the raw function class admit local corrections with both hard feasibility and universal approximation. The iterative analysis also motivates extending iteration-independent error control beyond the global smoothness and Polyak--\L{}ojasiewicz conditions used here. Connecting these approximation guarantees to correction cost and parameter optimization would provide a fuller account of the computational resources needed to learn and evaluate constrained models.

\appendix

\numberwithin{proposition}{section}
\numberwithin{lemma}{section}
\numberwithin{corollary}{section}
\numberwithin{equation}{section}
\section{Expressivity of Additional Architectures}\label{app:additional_ua_verifications}

We analyze the remaining architectures in Tables~\ref{tab:noniterative_methods}
and~\ref{tab:iterative_methods}. We measure error against continuous feasible
targets on the compact domain $S$ using the supremum norm induced by the
Euclidean norm. We write $B(S;\mathbb R^m)$ for the space of bounded
functions from $S$ to $\mathbb R^m$.

\subsection{Projection-based Corrections} \label{app:projection_corrections}

\paragraph{HardNet.}
The proof of Theorem~8 of \citet{min2024} gives a pointwise error factor
of $1+2\kappa_2(A_s)$ for HardNet-Aff. Splitting the error into the
kernel and row space of $A_s$ improves this factor to $\kappa_2(A_s)$.
Assume that $s\mapsto A_s$ is continuous and that, for each $s\in S$,
$A_s$ has full row rank and $C(s)=\{y:l_s\le A_sy\le u_s\}$ is nonempty.
The correction in Equation~(5) of \citet{min2024} is
\[
  \Pi_{\mathrm{Aff}}(s,y)
  =y+A_s^\dagger\bigl(P_{[l_s,u_s]}(A_sy)-A_sy\bigr).
\]
Since $A_sA_s^\dagger=I$, the output belongs to $C(s)$, and the
correction fixes every $z\in C(s)$. Set $e=y-z$ and let
$R_s=A_s^\dagger A_s$ be the orthogonal projector onto the row space.
In the decomposition
\[
  \Pi_{\mathrm{Aff}}(s,y)-z
  =(I-R_s)e+A_s^\dagger\bigl(P_{[l_s,u_s]}(A_sy)-A_sz\bigr),
\]
the two terms are orthogonal. Box projection is nonexpansive and
$A_se=A_sR_se$, so
\[
  \|\Pi_{\mathrm{Aff}}(s,y)-z\|_2^2
  \le \|(I-R_s)e\|_2^2+\kappa_2(A_s)^2\|R_se\|_2^2
  \le \kappa_2(A_s)^2\|e\|_2^2,
  \qquad \kappa_2(A_s)=\|A_s\|_2\|A_s^\dagger\|_2.
\]
The smallest singular value of $A_s$ has a positive minimum on $S$,
so $L=\sup_s\kappa_2(A_s)<\infty$. For HardNet-Cvx, the Euclidean
projection onto each nonempty closed convex set $C(s)$ gives $L=1$.
In either case, a continuous feasible target $f_0$ gives
$\|\mathcal Th\|_\infty\le\|f_0\|_\infty+L\|h-f_0\|_\infty$.
Theorem~\ref{thm:pointwise_verification} with codomain
$B(S;\mathbb R^m)$ therefore yields uniform approximation of every
continuous feasible target by corrected outputs from any dense raw
class in $C(S;\mathbb R^m)$.

\paragraph{Learning Stable Deep Dynamics.}
The dynamics model of \citet[Equation~(10)]{manek2019learning} projects
a nominal vector field onto a halfspace determined by a Lyapunov
function $V$. Let $0\in S\subset\mathbb R^m$, let $V$ be continuously
differentiable on a neighborhood of $S$, with $V(0)=0$ and $V(x)>0$
for $x\ne0$ in $S$, and fix $\alpha>0$. To impose the equilibrium
condition, take the nominal fields in
$\mathcal X_0=\{h\in C(S;\mathbb R^m):h(0)=0\}$. Set $C(0)=\{0\}$ and
\[
  C(x)=\{v:\nabla V(x)^\top v\le-\alpha V(x)\},\qquad x\ne0.
\]
Assume there is an $f_0\in\mathcal X_0$ with $f_0(x)\in C(x)$ for all
$x$. Then $\nabla V(x)\ne0$ at every $x\ne0$ in $S$.
For example, the convex certificate in Equation~(12) of
\citet{manek2019learning} satisfies $\nabla V(x)^\top x\ge V(x)$, so
$f_0(x)=-\alpha x$ is feasible.

Define $(\mathcal Th)(x)=P_{C(x)}h(x)$. Away from the origin the
halfspace projection formula is continuous in $x$ because
$\nabla V(x)\ne0$. At the origin, nonexpansiveness gives
$\|(\mathcal Th)(x)-f_0(x)\|_2\le\|h(x)-f_0(x)\|_2\to0$
as $x\to0$. Thus $\mathcal Th\in\mathcal X_0$. The same pointwise
estimate against any feasible $f\in\mathcal X_0$ gives
$\|\mathcal Th-f\|_\infty\le\|h-f\|_\infty$.
If $\mathcal N$ is dense in $C(S;\mathbb R^m)$, the fields $n-n(0)$
with $n\in\mathcal N$ are dense in $\mathcal X_0$ and are realizable
whenever the output bias can be shifted. Their projections therefore
approximate every continuous feasible field uniformly.

\paragraph{CoILS.}
CoILS evaluates the Lyapunov inequality at the feedback control $k(x)$
and subtracts the resulting correction from the nominal dynamics at
every control $u$ \citep[Equations~(6)--(8)]{min2023}. An error at
$(x,k(x))$ can therefore affect the prediction at $(x,u)$ even when
the nominal dynamics are exact at $(x,u)$.

\begin{proposition}[Exact and regularized CoILS corrections]
\label{prop:coils_ua}
Let $S=D\times U$ for compact $D\subset\mathbb R^d$ and
$U\subset\mathbb R^r$, with $0\in D$. Fix a continuous controller
$k:D\to U$, a constant $\alpha>0$, and a continuously differentiable
function $V$ on a neighborhood of $D$ with $V(0)=0$ and $V(x)>0$
on $D\setminus\{0\}$. Write $a=\nabla V$ and define
\begin{align*}
  \mathcal X_0
    &=\{h\in C(S;\mathbb R^d):h(0,k(0))=0\},\\
  \mathcal F
    &=\{f\in\mathcal X_0:a(x)^\top f(x,k(x))\le-\alpha V(x)
                                  \text{ for all }x\ne0\text{ in }D\}.
\end{align*}
Suppose $\mathcal F\ne\varnothing$, which implies $a(x)\ne0$ on
$D\setminus\{0\}$. For $\varepsilon\ge0$, put
$d_\varepsilon(x)=\max\{\|a(x)\|_2^2,\varepsilon\}$ and define
\begin{equation}
  \label{eq:coils_appendix_operator}
  (\mathcal T_\varepsilon h)(x,u)=
  \begin{cases}
    h(x,u)-a(x)\dfrac{[a(x)^\top h(x,k(x))+\alpha V(x)]_+}
                          {d_\varepsilon(x)}, & x\ne0,\\[1mm]
    h(0,u), & x=0 .
  \end{cases}
\end{equation}
For every $\varepsilon\ge0$, this operator maps $\mathcal X_0$ into itself and satisfies
\begin{equation}
  \label{eq:coils_appendix_bound}
  \|\mathcal T_\varepsilon h-f\|_\infty
  \le 2\|h-f\|_\infty,
  \qquad h\in\mathcal X_0,\quad f\in\mathcal F.
\end{equation}
Consequently, if $\mathcal N$ is dense in $C(S;\mathbb R^d)$, the
corrected outputs from the centered class
$\mathcal N_0=\{n-n(0,k(0)):n\in\mathcal N\}$ approximate every
$f\in\mathcal F$ uniformly.
\begin{enumerate}[label=(\roman*)]
  \item The exact correction ($\varepsilon=0$) satisfies
        $\mathcal T_0(\mathcal X_0)\subseteq\mathcal F$.
  \item For the regularized correction
        ($\varepsilon>0$, \citealp[Equation~(12)]{min2023}), a positive
        Lyapunov residual at $x\ne0$ remains positive whenever
        $\|a(x)\|_2^2<\varepsilon$.
\end{enumerate}
\end{proposition}

\begin{proof}
At $x\ne0$, write $R_x(v)=a(x)[a(x)^\top v+\alpha V(x)]_+/d_\varepsilon(x)$.
The positive-part function is $1$-Lipschitz and
$\|a(x)\|_2^2/d_\varepsilon(x)\le1$, so $R_x$ is $1$-Lipschitz.
It vanishes at $v=f(x,k(x))$ for every $f\in\mathcal F$. Hence
\[
  \|R_x(h(x,k(x)))\|_2\le\|h(x,k(x))-f(x,k(x))\|_2.
\]
The right-hand side tends to zero as $x\to0$ because $h$ and $f$ agree
at $(0,k(0))$ and $k$ is continuous. This proves continuity of
$\mathcal T_\varepsilon h$ at every $(0,u)$, and the formula is
continuous elsewhere. Adding the raw error at $(x,u)$ to the
right-hand side gives \eqref{eq:coils_appendix_bound}.
For $g\in\mathcal X_0$, centering an approximant $n$ to $g$ costs at
most a factor of two in the uniform error, since
$\|n(0,k(0))\|_2\le\|n-g\|_\infty$. Thus $\mathcal N_0$ is dense
in $\mathcal X_0$.

Let $r=a(x)^\top h(x,k(x))+\alpha V(x)$ denote the residual before
correction. After correction it equals $r-\|a(x)\|_2^2[r]_+/d_\varepsilon(x)$. For
$\varepsilon=0$ this is $\min\{r,0\}$. For $r>0$ and
$\|a(x)\|_2^2<\varepsilon$ it is $r(1-\|a(x)\|_2^2/\varepsilon)>0$.
\end{proof}

\paragraph{CAffNet.}
When its auxiliary network $w_\phi$ is zero, full-enumeration CAffNet
with Euclidean selection returns the Euclidean projection onto the feasible
polyhedron \citep[Equations~(2)--(6)]{zhao2026caffnet}. This subfamily
therefore satisfies the universal approximation result of
\citet[Theorem~3.5]{zhao2026caffnet} with an error factor of one.

\begin{proposition}[Euclidean projection in CAffNet]
\label{prop:caffnet_ua}
Let $A:S\to\mathbb R^{q\times m}$ and $b:S\to\mathbb R^q$ be
continuous, and let $C(s)=\{y:A(s)y\le b(s)\}$. Suppose there is a
continuous $f_0$ with $f_0(s)\in C(s)$ for all $s$. Use the full
candidate set, select by Euclidean distance, and set the auxiliary
network $w_\phi$ identically to zero. Then CAffNet returns
$\Pi_0(s,y)=P_{C(s)}y$ and
\begin{equation}
  \label{eq:caffnet_appendix_bound}
  \|\Pi_0(s,y)-z\|_2\le\|y-z\|_2,
  \qquad s\in S,\quad y\in\mathbb R^m,\quad z\in C(s).
\end{equation}
If the nominal networks are dense in $C(S;\mathbb R^m)$, this
subfamily, and hence the full CAffNet class containing it, uniformly
approximates every continuous feasible target.
\end{proposition}

\begin{proof}
With $w_\phi\equiv0$, which an affine output layer realizes, the
candidate for a nonempty set $J$ of at most $m$ constraint rows is
\[
  P_J(s,y)=y-A_J(s)^\dagger\bigl(A_J(s)y-b_J(s)\bigr).
\]
CAffNet retains a feasible $y$. Otherwise, fix $s$, suppress it in the
notation, and write $p=P_Cy$. Let $I$ be the rows active at $p$.
For every $v\in\ker A_I$, both $p+tv$ and $p-tv$ are feasible for all
sufficiently small $t>0$, since the other finitely many constraints
have positive slack. The variational inequality for $p$ gives
$(y-p)^\top v=0$, so $y-p\in\operatorname{range}(A_I^\top)$.

Choose independent rows $J\subseteq I$ spanning the row space of $A_I$.
As $y\ne p$, there are between one and $m$ such rows. Since $A_Jp=b_J$
and $y-p\in\operatorname{range}(A_J^\top)$,
\[
  P_J(y)=y-A_J^\dagger A_J(y-p)=p.
\]
Thus $p$ is a feasible candidate. It is the unique closest point to
$y$ in $C$, so the selection rule returns $p$.
Nonexpansiveness gives \eqref{eq:caffnet_appendix_bound}. Applying the
bound with $z=f_0(s)$ gives bounded corrected outputs, and taking
$z=f(s)$ for any continuous feasible $f$ gives the uniform
approximation claim by Theorem~\ref{thm:pointwise_verification}.
\end{proof}

\subsection{Clipping-based Corrections} \label{app:clipping_corrections}

\paragraph{C-DGM.}
The constraint layer of \citet[Section~3]{stoian2024realistic} enforces
a fixed finite system of weak and strict affine inequalities. In a uniform
neighborhood of each continuous feasible target, the layer agrees with
the Lipschitz clipping map obtained by treating all inequalities as weak.
An equality can be written as two weak inequalities. Given a fixed
ordering, elimination gives the interval of values at each coordinate
for which the current prefix admits a feasible continuation. The layer
clips the proposed coordinate to these bounds in exact arithmetic. If
the value lands on an open endpoint, a fixed rule moves it into the
interval by a positive, uniformly bounded amount.

\begin{proposition}[Continuous feasible C-DGM approximants]
\label{prop:cdgm_target_continuity}
Let $C\subseteq\mathbb R^m$ be the nonempty feasible set of the
system above, write $\Pi$ for the constraint layer, and let
$\mathcal X=C(S;\mathbb R^m)$. Every $f\in C(S;C)$ can be approximated
uniformly by continuous feasible corrected generators from any dense
nominal class $\mathcal N\subseteq\mathcal X$.

The output $\mathcal Th=\Pi\circ h$ is bounded and feasible for
every $h\in\mathcal X$. There is an $L_0<\infty$ such that for each
$f\in C(S;C)$ there is a $\delta_f>0$ with
\begin{equation}
  \label{eq:cdgm_target_bound}
  \|h-f\|_\infty<\delta_f
  \quad\Longrightarrow\quad
  \mathcal Th\in C(S;C),\qquad
  \|\mathcal Th-f\|_\infty\le L_0\|h-f\|_\infty .
\end{equation}
\end{proposition}

\begin{proof}
Each corrected prefix admits a feasible continuation, so the final
vector belongs to $C$. A feasible vector passes through unchanged
\citep[Theorems~3.3 and~3.5]{stoian2024realistic}. Every finite
endpoint is a minimum or maximum of finitely many affine functions
of the preceding coordinates. These functions and the bounded
perturbations take bounded sets to bounded sets at each step, so
$\mathcal Th$ is bounded.

Let $\Pi_0$ be the layer obtained by replacing each strict inequality
with its weak counterpart and omitting all endpoint perturbations.
Elimination gives the same affine expressions for the endpoints.
The resulting clipping map has a finite global Lipschitz constant
$L_0$, since it is a finite composition of affine maps, minima, and
maxima. We claim that $\Pi(y)=\Pi_0(y)$ whenever $\Pi_0(y)\in C$.
Indeed, at the first perturbation the two computations agree on all
earlier coordinates, and the corresponding coordinate of $\Pi_0(y)$
lies on an open endpoint. It would then violate a strict inequality
derived by elimination from the original system, contrary to
$\Pi_0(y)\in C$.

Fix $f\in C(S;C)$. Since $\Pi_0$ fixes $f(s)$ for every $s$,
$\|\Pi_0\circ h-f\|_\infty\le L_0\|h-f\|_\infty$. For each strict
inequality $a_j^\top y+b_j>0$, compactness gives
$\min_{s\in S}(a_j^\top f(s)+b_j)>0$. Thus for $h$ sufficiently close
to $f$, all the strict inequalities hold at $\Pi_0(h(s))$ uniformly
in $s$. The weak inequalities hold by construction. Thus
$\mathcal Th=\Pi_0\circ h\in C(S;C)$ and \eqref{eq:cdgm_target_bound}
follows. Taking $n_j\in\mathcal N$ with $n_j\to f$ proves the density claim.
\end{proof}

\subsection{Output Blending and Switching} \label{app:blending_switching}
\paragraph{DecisionRuleNet.}
DecisionRuleNet projects its prediction onto the equalities and blends it
with a fixed feasible rule $a$ using a weight computed at each input
\citep[Sections~3.2--3.3]{constanteflores2025enforcing}. Even when $a$
lies on an inequality boundary, a separate strictly feasible continuous
function $q$ suffices for universal approximation from a dense raw class.
Convex combinations with $q$ approximate each feasible target by functions
with positive slack. Theorem~1 of
\citet{constanteflores2025enforcing} allows the safe rule and a constant
blending weight to depend on the target, assuming that the convex hull
of the safe outputs is dense in the feasible set at each input.

Let $C(s)=\{y\in\mathbb R^m:G(s)y=g(s),\ H(s)y\le b(s)\}$, with
continuous coefficients and $G(s)$ of full row rank. DecisionRuleNet first
projects $y$ orthogonally onto the equalities, giving
\[
    P_E(s,y)=y-G(s)^\top(G(s)G(s)^\top)^{-1}(G(s)y-g(s)).
\]
With no equalities, $P_E(s,y)=y$. Inequalities satisfied by every point of
the affine space $G(s)y=g(s)$ at every $s$ can be omitted. Fix a continuous safe rule
$a$ with $a(s)\in C(s)$. For $v=P_E(s,y)$, let
$r_i=H_i(s)v-b_i(s)$ and $d_i=b_i(s)-H_i(s)a(s)$. The smallest weight
that brings the blend into $C(s)$ is
\begin{equation}
    \alpha(s,y)=\max\left(\{0\}\cup
              \left\{\frac{r_i}{r_i+d_i}:r_i>0\right\}\right),\qquad
    \Pi_{\mathrm{DRN}}(s,y)=(1-\alpha(s,y))v+\alpha(s,y)a(s).
    \label{eq:decisionrule_actual_blend}
\end{equation}

The blend can be discontinuous at a feasible point when the safe rule lies
on the boundary. For the half-plane $C=\{(y_1,y_2):y_2\le 0\}$ and
$a=(0,0)$, it sends $(1,\epsilon)$ to $a$ for every $\epsilon>0$, while
fixing $(1,0)$. We use the density of feasible approximants after the
equality projection, as in Theorem~\ref{thm:semi_open_exact}.

\begin{proposition}[Approximation with a fixed safe rule]
\label{prop:decisionrule_equality_space}
Let $\mathcal X=C(S;\mathbb R^m)$, $\mathcal Y=B(S;\mathbb R^m)$, and
$\mathcal N\subseteq\mathcal X$ be dense. Define
\[
    \mathcal E=\{h\in\mathcal X:G(s)h(s)=g(s)\text{ for all }s\},\qquad
    \mathcal F=\{f\in\mathcal X:f(s)\in C(s)\text{ for all }s\}.
\]
The operator $(\mathcal T_{\mathrm{DRN}}h)(s)=\Pi_{\mathrm{DRN}}(s,h(s))$
maps $\mathcal X$ into $\mathcal Y$, is hard feasible, and fixes every
$f\in\mathcal F$. If $\mathcal F$ is semi-open in $\mathcal E$ with
its supremum-norm topology, then every $f\in\mathcal F$ is a uniform
limit of projected networks that already satisfy the inequalities. Consequently,
\begin{equation}
    \mathcal F\subseteq
    \closure[\mathcal Y]{\mathcal T_{\mathrm{DRN}}(\mathcal N)}.
    \label{eq:decisionrule_ua}
\end{equation}
A sufficient condition for semi-openness is that a continuous function $q$,
which may differ from the safe rule $a$, satisfies
\begin{equation}
    G(s)q(s)=g(s),\qquad H_i(s)q(s)<b_i(s)\quad\text{for all }s,i.
    \label{eq:decisionrule_relative_slater}
\end{equation}
\end{proposition}

\begin{proof}
Both terms in the blend satisfy the equalities. For a violated row,
its residual after blending is $r_i-\alpha(r_i+d_i)\le 0$.
Both endpoints satisfy each remaining row. If $v\in C(s)$, then
$\alpha=0$, so the blend returns $v$. The projected input and $a$ are
continuous on compact $S$, hence the blend is bounded.

Write $(P_E h)(s)=P_E(s,h(s))$. For $e\in\mathcal E$,
$\|P_E h-e\|_\infty\le\|h-e\|_\infty$ by nonexpansiveness of orthogonal
projection. Thus $P_E\mathcal N$ is dense in $\mathcal E$.
If $\mathcal F$ is semi-open, every neighborhood in $\mathcal E$ of
$f\in\mathcal F$ meets the interior of $\mathcal F$ in $\mathcal E$ and therefore contains a feasible $P_E n$, $n\in\mathcal N$.
For this $n$, $\mathcal T_{\mathrm{DRN}}n=P_E n$,
proving~\eqref{eq:decisionrule_ua}.

Under~\eqref{eq:decisionrule_relative_slater}, compactness of $S$ and the
finite number of rows give a uniform positive slack at $q$ whenever
inequalities are present. For $f\in\mathcal F$ and $0<\theta<1$,
$(1-\theta)f+\theta q$ has at least $\theta$ times this slack.
Since the rows $H_i(s)$ are uniformly bounded, this function lies in the
interior of $\mathcal F$ in $\mathcal E$. Letting $\theta\downarrow0$
gives semi-openness. With no inequalities, $\mathcal F=\mathcal E$.
\end{proof}

\begin{corollary}[Error bound for a strictly feasible rule]
\label{cor:decisionrule_strict_safe}
If the fixed safe rule itself satisfies $H_i(s)a(s)\le b_i(s)-\sigma$
for all $s,i$ and some $\sigma>0$, then for $f\in\mathcal F$ and
$h\in\mathcal X$,
\begin{equation}
    \|\mathcal T_{\mathrm{DRN}}h-f\|_\infty
    \le \left(1+\frac{H_{\max}\|a-f\|_\infty}{\sigma}\right)
       \|h-f\|_\infty,
    \label{eq:decisionrule_target_bound}
\end{equation}
where $H_{\max}=\sup_{s,i}\|H_i(s)\|_2$, taken to be zero if there
are no inequalities.
\end{corollary}

\begin{proof}
Put $v=P_E h$, so $\|v-f\|_\infty\le\|h-f\|_\infty$.
Since $H_i(s)f(s)\le b_i(s)$ and $d_i\ge\sigma$,
\eqref{eq:decisionrule_actual_blend} gives $\alpha\le H_{\max}\|v-f\|_\infty/\sigma$.
Substitution in $\mathcal T_{\mathrm{DRN}}h-f=(1-\alpha)(v-f)+\alpha(a-f)$
proves the bound.
\end{proof}
\subsection{Iterative Corrections} \label{app:iterative_corrections}
For a fixed iteration count $K$, universal approximation asks whether the
corrected networks can approximate every continuous feasible target.
Hard feasibility requires every corrected output at that $K$ to satisfy
the constraints.
When \(Z_0=J_s(u)\) depends on the raw prediction, the change of variables
\(W_k=Z_k-J_s(u)\) gives the fixed initial state \(W_0=0\) used in
Section~\ref{sec:finite_iter_methods}.

\paragraph{DC3 with affine equality completion.}
DC3 predicts free coordinates $z\in\mathbb R^d$ and solves the equalities
for the remaining coordinates. If the block of coefficients for the
remaining coordinates is invertible, every solution of the affine
equalities has the form $E_s(z)=(z,B_s z+c_s)$. The tangent update in
\citet[Section~3.2]{donti2021dc3} then changes $E_s(z)$ to
$E_s(z+\Delta z)$.\footnote{\hypertarget{Hfootnote.\theHfootnote}{}For the nonlinear equality $w=z^2$, a tangent
step gives $w+2z\Delta z$, which differs from $(z+\Delta z)^2$ by $(\Delta z)^2$.}
We analyze the gradient update with zero momentum.

\begin{proposition}[Uniform error bound for affine DC3]
\label{prop:dc3_affine_ua}
Let $P$ extract the free coordinates and write
$E_s(z)=M_s z+e_s$. After substitution of $E_s(z)$, let the inequalities
be $H_s z\le r_s$. Set $Z(s)=\{z:H_s z\le r_s\}$ and $C(s)=E_s(Z(s))$.
Suppose $Z(s)\ne\emptyset$ for each $s$,
$\overline M=\sup_s\|M_s\|_2<\infty$, and
$2\sup_s\|H_s\|_2^2\le\ell$ for some $0<\ell<\infty$. For
$0<\gamma<2/\ell$, let
\begin{equation}
    V_s(z)=\|[H_s z-r_s]_+\|_2^2,\qquad
    z_0=u,\qquad z_{k+1}=z_k-\gamma\nabla V_s(z_k),\qquad
    \Psi_K(s,u)=E_s(z_K).
    \label{eq:dc3_app_iteration}
\end{equation}
For each $(s,u)$, $z_k$ converges to a point $z_\infty\in Z(s)$.
Write $\Psi_\infty(s,u)=E_s(z_\infty)$.

Suppose the class $\mathcal F$ of continuous $f$ satisfying
$f(s)\in C(s)$ for all $s$ is nonempty. For every
$h\in C(S;\mathbb R^d)$, the corrected outputs
$(\mathcal T_Kh)(s)=\Psi_K(s,h(s))$ are bounded and satisfy
\begin{equation}
    \sup_{K\in\mathbb N_0\cup\{\infty\}}
       \|\mathcal T_K h-f\|_\infty
       \le\overline M\|h-Pf\|_\infty,
       \qquad f\in\mathcal F.
    \label{eq:dc3_app_relative}
\end{equation}
Consequently, if $\mathcal N_d$ is dense in $C(S;\mathbb R^d)$,
one raw network suffices for a given target and accuracy at every
iteration count and at the limit. Equivalently,
\begin{equation}
    \inf_{n\in\mathcal N_d}
       \sup_{K\in\mathbb N_0\cup\{\infty\}}
       \|\mathcal T_K n-f\|_\infty=0,
       \qquad f\in\mathcal F.
    \label{eq:dc3_app_ua}
\end{equation}
The equalities hold at every step. The limit satisfies all the inequalities,
although a finite iterate can violate them.
\end{proposition}

\begin{proof}
The convex function $V_s$ has $\ell$-Lipschitz gradient
$\nabla V_s(z)=2H_s^\top[H_s z-r_s]_+$ and minimizer set $Z(s)$.
By co-coercivity, for every $z\in Z(s)$,
\begin{equation}
    \|z_{k+1}-z\|_2^2\le\|z_k-z\|_2^2
           -\gamma(2/\ell-\gamma)\|\nabla V_s(z_k)\|_2^2.
    \label{eq:dc3_app_fejer}
\end{equation}
The iterates are bounded and their gradients tend to zero, so each
cluster point belongs to $Z(s)$. The distance to any such point
is nonincreasing and has a subsequence tending to zero, proving
convergence. For all $K$, including $K=\infty$, the same inequality
gives $\|z_K-z\|_2\le\|u-z\|_2$ for $z\in Z(s)$.

For $f\in\mathcal F$, $Pf$ is continuous, $Pf(s)\in Z(s)$ and
$E_s(Pf(s))=f(s)$. With $u=h(s)$ and $z=Pf(s)$ the preceding bound gives
$\|E_s(z_K)-f(s)\|_2\le\overline M\|h(s)-Pf(s)\|_2$.
Taking suprema proves~\eqref{eq:dc3_app_relative}, including the
boundedness of the outputs by comparison with any fixed $f\in\mathcal F$.
Density gives~\eqref{eq:dc3_app_ua}. For the inequality $z\le0$, take
$u>0$ and $0<\gamma<1/2$. Every finite iterate
$z_K=(1-2\gamma)^K u$ remains positive.
\end{proof}

The same pointwise estimate applies if the iteration stops after any
finite number $K=\kappa(s,u)$ of steps. Thus a stopping rule preserves
the approximation bound for this update, as in Remark~\ref{rem:adaptive_stopping}.
\citet[Appendix~B]{donti2021dc3} also use momentum in their experiments,
which changes the update in~\eqref{eq:dc3_app_iteration}.

\paragraph{Rate of convergence to feasibility.}
For a rate uniform over $s$, suppose there is a common Hoffman constant
$\kappa_H>0$ such that
$\operatorname{dist}(z,Z(s))\le\kappa_H\|[H_s z-r_s]_+\|_2$
for every $s,z$. For a nearest $z_*\in Z(s)$, feasibility of $z_*$
gives
\[
    2V_s(z)\le\langle\nabla V_s(z),z-z_*\rangle
       \le \kappa_H\|\nabla V_s(z)\|_2\sqrt{V_s(z)} .
\]
It follows that $\|\nabla V_s(z)\|_2^2\ge 4V_s(z)/\kappa_H^2$.
Theorem~\ref{thm:preconditioned_gradient_corrections} applies in the free
coordinates with $0<\mu<\min\{\ell,2/\kappa_H^2\}$ and preconditioner
$\gamma I_d$. With the constants $A$ and $q\in(0,1)$ from that theorem,
applying $E_s$ gives
\[
    \operatorname{dist}(\Psi_K(s,u),C(s))
    \le \|\Psi_K(s,u)-\Psi_\infty(s,u)\|_2
    \le \overline M A q^{K/2}\operatorname{dist}(u,Z(s)).
\]

\paragraph{LMI-Net.}
For a symmetric affine matrix function \(F_s(y)=F_{0,s}+\mathscr L_s y\),
let \(C(s)=\{y:F_s(y)\succeq0\}\). LMI-Net lifts \(y\) to
\(E_s(y)=(y,F_s(y))\) and splits the constraint between the graph
\(A_s=E_s(\mathbb R^m)\) and the cone constraint
\(B=\mathbb R^m\times\mathbb S_+^r\). On
\(\mathscr H=\mathbb R^m\times\mathbb S^r\), use the Euclidean product norm
with the Frobenius norm on \(\mathbb S^r\).
For a raw prediction \(u\) and a parameter \(\sigma>0\), put
\(t=(1+2\sigma)^{-1}\) and \(\alpha=1-t\).
The two steps in Algorithm~1 of \citet{tang2026lmi} are
\begin{equation}\label{eq:lmi_app_q}
    Q_{s,u}(a,X)=P_{A_s}(ta+\alpha u,X),\qquad
    P_B(a,X)=(a,P_{\mathbb S_+^r}X).
\end{equation}
With \(P_y(a,X)=a\), the iteration and its returned value are
\begin{equation}\label{eq:lmi_app_iteration}
    Z_{k+1}=Z_k-Q_{s,u}Z_k+P_B(2Q_{s,u}Z_k-Z_k),\qquad
    \Pi_K(s,u)=P_yQ_{s,u}Z_K.
\end{equation}

\begin{proposition}[Finite and limiting LMI-Net corrections]
\label{prop:lmi_finite_limit}
Let \(\mathcal F\) be the class of continuous feasible targets and
assume \(\mathcal F\ne\emptyset\).
\begin{enumerate}[label=(\roman*)]
\item If \(Z_0=E_s(u)\) and \(\Lambda=\sup_s\|\mathscr L_s\|<\infty\), then
for every \(K\ge0\),
\begin{equation}\label{eq:lmi_app_relative}
    \|\Pi_K(s,u)-v\|_2
    \le \bigl(\sqrt{t+\Lambda^2}+(K+1)\alpha\bigr)\|u-v\|_2,
    \qquad v\in C(s).
\end{equation}
For each fixed \(K\), a dense raw class in \(C(S;\mathbb R^m)\)
therefore yields bounded corrected outputs that approximate every \(f\in\mathcal F\) uniformly.
Finite iterations fix feasible predictions and can return infeasible ones.

\item Write \(N_D\) for the convex normal cone of a set \(D\) and
\(\mathscr L_s^*\) for the adjoint with respect to the Frobenius inner product.
For each \(s,u\), let \(p=P_{C(s)}u\) and suppose there exists
\begin{equation}\label{eq:lmi_app_normal_condition}
    N\in N_{\mathbb S_+^r}(F_s(p))
    \quad\text{with}\quad \mathscr L_s^*N=\alpha(u-p).
\end{equation}
This holds, in particular, if each \(s\) admits some \(\bar y_s\) with
\(F_s(\bar y_s)\succ0\).
From any \(Z_0\in\mathscr H\), the iterates converge and
\(\Pi_K(s,u)\to P_{C(s)}u\). The limiting correction is hard feasible
and preserves universal approximation with error factor one.
\end{enumerate}
\end{proposition}

\begin{proof}
The projection onto \(A_s\) in~\eqref{eq:lmi_app_q} gives the linear
system with coefficient \(I+\mathscr L_s^*\mathscr L_s\) in
Eq.~(15) of \citet{tang2026lmi}. The Euclidean proximal objective
preceding their Eq.~(12) would give \((1+2\sigma)I+\mathscr L_s^*\mathscr L_s\)
after eliminating the matrix variable. To express the step in Eq.~(15)
as a proximal map, use the norm
\(\|(a,X)\|_H^2=t\|a\|_2^2+\|X\|_F^2\).
Set \(g(y,X)=\frac{\alpha}{2}\|y-u\|_2^2+I_{A_s}(y,X)\), where \(I_D\)
denotes the convex indicator of \(D\). In the proximal objective for \(g\),
the two terms involving \(y\) combine to
\(\tfrac12\|y-(ta+\alpha u)\|_2^2\) up to an additive constant,
since \(t+\alpha=1\). Thus \(Q_{s,u}=\operatorname{prox}^H_g\)
and \(P_B=\operatorname{prox}^H_{I_B}\).
The corresponding Douglas--Rachford map
\(D_{s,u}=\tfrac12[I+(2P_B-I)(2Q_{s,u}-I)]\) is firmly nonexpansive in
\(\|\cdot\|_H\).

For (i), changing the raw value from \(u\) to \(v\) shifts the argument
of \(P_{A_s}\) by \((\alpha(v-u),0)\). This projection is nonexpansive
in the Euclidean product norm, which dominates \(\|\cdot\|_H\).
Hence \(\|Q_{s,u}Z-Q_{s,v}Z\|_H\le\alpha\|u-v\|_2\).
The same estimate holds for \(D_{s,u}Z-D_{s,v}Z\) because \(2P_B-I\)
is nonexpansive in \(\|\cdot\|_H\).
For \(v\in C(s)\), \(E_s(v)\) is fixed by both \(Q_{s,v}\) and \(P_B\).
Starting from \(\|E_s(u)-E_s(v)\|_H\le\sqrt{t+\Lambda^2}\|u-v\|_2\),
induction therefore gives
\[
    \|Z_K-E_s(v)\|_H
    \le \bigl(\sqrt{t+\Lambda^2}+K\alpha\bigr)\|u-v\|_2 .
\]
In the final graph projection, a change \((\Delta a,\Delta X)\) in the
state changes its argument by \((t\Delta a,\Delta X)\), whose Euclidean
product norm is at most \(\|(\Delta a,\Delta X)\|_H\).
Together with the shift \(\alpha(u-v)\) in the first component this proves
\eqref{eq:lmi_app_relative}. Taking \(v=f(s)\) and the supremum over \(s\)
gives bounded corrected outputs and the claimed approximation by density.
For an example of an infeasible output, take the scalar constraint \(F_s(y)=y\)
and \(u=-1\). Then \(Z_0=(-1,-1)\), \(Z_1=(-1,0)\), and \(\Pi_1(s,u)=-1/2\).

For (ii), \(C(s)\) is closed and convex. Under the stated strict
feasibility condition the normal-cone chain rule gives
\(N_{C(s)}(p)=\mathscr L_s^*N_{\mathbb S_+^r}(F_s(p))\).
Since \(u-p\in N_{C(s)}(p)\), this implies~\eqref{eq:lmi_app_normal_condition}.
Given \(N\) as in that equation, set \(Z_*=(p,F_s(p)-N)\).
In the Euclidean product space, \((\alpha(u-p),-N)\) is orthogonal
to the direction space of \(A_s\), so \(Q_{s,u}Z_*=E_s(p)\).
Also \(P_{\mathbb S_+^r}(F_s(p)+N)=F_s(p)\).
Thus \(Z_*\) is a fixed point of \(D_{s,u}\).
For any fixed point \(W\), firm nonexpansiveness gives
\[
    \|Z_{k+1}-W\|_H^2+\|Z_{k+1}-Z_k\|_H^2\le\|Z_k-W\|_H^2.
\]
The iterates are bounded and their successive differences tend to zero.
Every cluster point is therefore fixed. Taking such a cluster point for
\(W\) proves convergence of the whole sequence, since its distance to \(W\)
is nonincreasing and tends to zero along a subsequence.
At a fixed point \(W\), the two proximal steps return the same point
\(q=Q_{s,u}W=P_B(2Q_{s,u}W-W)\). Their optimality conditions give
opposite subgradients \(W-q\) and \(q-W\) of \(g\) and \(I_B\) at \(q\)
in the weighted inner product. Hence \(q\) minimizes \(g+I_B\). Its
unique minimizer is \(E_s(p)\), since minimizing over \(A_s\cap B\)
amounts to minimizing \(\|y-u\|_2^2\) over \(C(s)\). By continuity of
\(Q_{s,u}\), the returned first components converge to \(p\).
For this limiting projection,
Theorem~\ref{thm:pointwise_verification} applies with \(L=1\),
using \(\mathcal F\ne\emptyset\) to bound the projected functions in
\(B(S;\mathbb R^m)\).
\end{proof}

\paragraph{$\Pi$net.}
$\Pi$net uses a Douglas--Rachford iteration to approximate the Euclidean
projection onto a nonempty closed convex set $C(s)$. In the splitting
of \citet{grontas2026pinet}, $C(s)$ is the image of
$\mathcal A(s)\cap\mathcal K(s)$ under the coordinate projection,
where $\mathcal A(s)$ is affine and $\mathcal K(s)$ is a product of
closed convex sets. For $\sigma>0$ and $0<\omega<2$, the condition
$\mathcal A(s)\cap\operatorname{ri}\mathcal K(s)\ne\emptyset$ ensures
that the returned coordinates converge to $P_{C(s)}u$ for each raw value $u$
\citep[Appendix~D.2]{grontas2026pinet}. As for HardNet-Cvx, the projection
satisfies Theorem~\ref{thm:pointwise_verification} with $L=1$ in
$B(S;\mathbb R^m)$ whenever a continuous feasible reference exists.
At a fixed number of iterations, even a solver whose outputs all satisfy
the constraint can miss part of the feasible set.

\begin{proposition}[A finite-step counterexample for $\Pi$net]
\label{prop:pinet_finite_counterexample}
Use the scalar constraint $0\le y\le1$. In Algorithm~1 of
\citet{grontas2026pinet}, take $\mathcal A=\mathbb R\times\{0\}$,
$\mathcal K=[0,1]\times\mathbb R$, zero initial state, $\sigma>0$,
and $0<\omega<1$. For $K\ge1$, the
returned coordinate $\Pi_K(u)=z_{K,1}$ is nonexpansive and has range
\[
    \Pi_K(\mathbb R)=[0,1-(1-\omega)^{K-1}].
\]
Thus $(\mathcal T_Kh)(s)=\Pi_K(h(s))$ maps
$\mathcal X=C(S;\mathbb R)$ into $C(S;[0,1])$, yet the constant feasible
target $f_\star\equiv1$ satisfies
\begin{equation}
    \operatorname{dist}_{\mathcal X}
       \bigl(f_\star,\mathcal T_K(\mathcal X)\bigr)
    =(1-\omega)^{K-1}>0.
    \label{eq:pinet_finite_gap}
\end{equation}
\end{proposition}

\begin{proof}
Here $\mathcal A\cap\operatorname{ri}\mathcal K=(0,1)\times\{0\}$.
The second coordinate of the splitting state stays zero. Its first
coordinate $a_k$ satisfies
\begin{equation}
    a_{k+1}(u)=(1-\omega)a_k(u)+\omega P_{[0,1]}
       \!\left(\frac{a_k(u)+2\sigma u}{1+2\sigma}\right),
    \qquad a_0(u)=0.
    \label{eq:pinet_scalar_iteration}
\end{equation}
Algorithm~1 forms $z_K$ by projecting the state at iteration $K-1$ onto
$\mathcal A$, so $z_{K,1}=a_{K-1}(u)$. Since clipping gives a value
in $[0,1]$, induction yields $0\le a_k(u)\le1-(1-\omega)^k$.
The lower endpoint is attained at $u=0$. If
$u\ge(1+2\sigma)/(2\sigma)$, clipping gives one at every step, and the
upper endpoint is attained. Clipping is nonexpansive, and induction
in~\eqref{eq:pinet_scalar_iteration} gives
$|a_k(u)-a_k(v)|\le|u-v|$. Continuity then gives the whole interval
between the endpoints. Taking a constant raw input that attains the upper
endpoint gives~\eqref{eq:pinet_finite_gap}.
\end{proof}

\paragraph{LinSATNet.}
At any fixed temperature $\tau>0$, a uniformly dense class of continuous
score functions yields uniformly dense outputs in $C(S;C)$ when the
entropy-regularized problem in \citet[Eq.~(11)]{wang2023linsatnet} is
solved exactly. Here $C$ is the projection of the marginal polytope
onto the output coordinates. For prescribed constraints, this projection
must equal their feasible set to give the guarantee in
Table~\ref{tab:iterative_methods}. In their Eq.~(12), the network supplies
the scores for the first $m$ entries of the upper row, and the remaining
scores are fixed. Density includes targets on the boundary of $C$, even
when approaching them requires unbounded scores. For example, with two
entries $(x,1-x)$ and scores $(w,b)$, the optimizer is
$x=(1+\exp((b-w)/\tau))^{-1}$ and approaches either endpoint as
$w\to\pm\infty$.

\begin{lemma}[Uniform approximation by an entropic layer]
\label{lem:linsat_entropic_lift}
Let $P\subseteq[0,1]^{m+r}$ be nonempty, compact, and convex, and set
$C=\{x:(x,a)\in P\text{ for some }a\}$. Fix $\tau>0$ and
$b\in\mathbb R^r$. Write $P_\tau(w)$ for the first $m$ coordinates
of the minimizer in
\begin{equation}
    \min_{(x,a)\in P}\!
    \left\{\tau\sum_{i=1}^m x_i\log x_i+
           \tau\sum_{j=1}^r a_j\log a_j-w^\top x-b^\top a\right\},
    \qquad 0\log0=0.
    \label{eq:linsat_entropic_output}
\end{equation}
Then $P_\tau:\mathbb R^m\to C$ is well defined and $1/\tau$-Lipschitz.
For every dense $\mathcal N\subseteq C(S;\mathbb R^m)$, the outputs
$\{P_\tau\circ n:n\in\mathcal N\}$ belong to $C(S;C)$ and are dense
there in the supremum norm.
\end{lemma}

\begin{proof}
For $x\in C$, let $R(x)$ be the minimum in
\eqref{eq:linsat_entropic_output} with $x$ fixed and $w=0$, and set
$R(x)=+\infty$ outside $C$. On $[0,1]$, $t\log t$ is $1$-strongly
convex, since its second derivative is $1/t\ge1$ for $t>0$ and it
extends continuously to zero. The joint objective is therefore
$\tau$-strongly convex and has a unique minimizer on $P$. Taking
convex combinations of minimizing pairs $(x,a)$ shows that $R$ is
$\tau$-strongly convex in $x$. By compactness of $P$ and continuity of
the objective, $R$ is lower semicontinuous and bounded on $C$.
The optimality condition for $x=P_\tau(w)$ is $w\in\partial R(x)$.
Strong monotonicity of $\partial R$ gives
$\tau\|P_\tau(w)-P_\tau(w')\|_2\le\|w-w'\|_2$.

Fix $f\in C(S;C)$. For $\epsilon>0$, define
\begin{equation}
    J_\epsilon(y)=\operatorname*{argmin}_{x\in C}
       \left\{R(x)+\frac{\|x-y\|_2^2}{2\epsilon}\right\},
    \qquad h_\epsilon(s)=\frac{f(s)-J_\epsilon(f(s))}{\epsilon}.
    \label{eq:linsat_continuous_lift}
\end{equation}
The proximal map $J_\epsilon$ is nonexpansive, so $h_\epsilon$ is
continuous. Its definition gives
$h_\epsilon(s)\in\partial R(J_\epsilon(f(s)))$ and hence
$P_\tau(h_\epsilon(s))=J_\epsilon(f(s))$. Comparing the proximal
objective at $J_\epsilon(y)$ and at $y\in C$ gives
\begin{equation}
    \|P_\tau\circ h_\epsilon-f\|_\infty
      \le\sqrt{2\epsilon\bigl(\sup_C R-\inf_C R\bigr)}
      \longrightarrow 0\qquad(\epsilon\downarrow0).
    \label{eq:linsat_lift_error}
\end{equation}
Thus every feasible target lies in the closure of the image of the
continuous operator $h\mapsto P_\tau\circ h$. The density conclusion
follows from Corollary~\ref{cor:full_domain_reference}.
\end{proof}

The conference paper presents Eq.~(11) as the optimization problem
solved by its multi-set normalization \citep[Section~3.2]{wang2023linsatnet}.
The authors' revision gives this interpretation for marginal weights
$u_{\eta,j}\in\{0,c\}$ with a common $c>0$
\citep[Section~3.2 and Appendix~C.1]{wang2024linsatnet}.

For a fixed number of iterations and general nonnegative equality
coefficients, we analyze Algorithm~2 with the shared two-row matrix in
\citet[Eqs.~(12), (13), and (16)]{wang2023linsatnet}. For equalities
$Ex=d$ in which every variable appears, the feasible matrices have rows
$(x,1-x)$ with $Ex=d$ after omission of the unused dummy column.
The authors' \href{https://github.com/Thinklab-SJTU/LinSATNet/blob/bf4a44a6b0f5aa241dfb1a623426c573378e9aa2/LinSATNet/linsat.py\#L172-L215}{\texttt{v1} implementation}
keeps a separate second row for each constraint and begins with a
marginal update. Their \href{https://github.com/Thinklab-SJTU/LinSATNet/blob/bf4a44a6b0f5aa241dfb1a623426c573378e9aa2/LinSATNet/linsat.py\#L316-L369}{default \texttt{v2} implementation}
shares the second row and normalizes columns first, with a numerical
tolerance for skipping updates and stopping early. The corollary
concerns the prescribed sequence of updates in Algorithm~2. Its proof
uses scores for which the initial matrix already satisfies every marginal.
Other scores can leave an equality unsatisfied after finitely many updates.

\begin{corollary}[Finite normalization for equalities]
\label{cor:linsat_finite_equalities}
Suppose $E\in\mathbb R_{\ge0}^{q\times m}$ has no zero rows and
$C=\{x\in[0,1]^m:Ex=d\}$ contains a point $x^\circ\in(0,1)^m$.
For scores $w\in\mathbb R^m$, temperature $\tau>0$, and fixed
second-row score $\beta\in\mathbb R$, initialize each column by
\[
    \Gamma^{(0)}_{1j}
       =\frac{\exp(w_j/\tau)}{\exp(w_j/\tau)+\exp(\beta/\tau)},\qquad
    \Gamma^{(0)}_{2j}=1-\Gamma^{(0)}_{1j}.
\]
For equality $\eta$ the marginals are
$u_\eta=E_\eta$ and $v_\eta=(d_\eta,\sum_j E_{\eta j}-d_\eta)$.
Visit the equalities cyclically. Each update consists of one row
normalization followed by one column normalization for that equality,
leaving columns with $u_{\eta,j}=0$ unchanged.
Let $P_K(w)$ be the upper row after $K$ such updates, so a full sweep
through the $q$ equalities counts as $q$ updates.
For every finite $K\ge0$ and every
dense $\mathcal N\subseteq C(S;\mathbb R^m)$,
\[
    C(S;C)\subseteq
    \closure[C(S;\mathbb R^m)]{\{P_K\circ n:n\in\mathcal N\}}.
\]
\end{corollary}

\begin{proof}
For $f\in C(S;C)$ and $0<\delta<1$, put
\[
    f_\delta=(1-\delta)f+\delta x^\circ,\qquad
    h_\delta=\beta\mathbf1+\tau\log\frac{f_\delta}{1-f_\delta},
\]
with componentwise logarithm and division. Each component of $f_\delta$
lies strictly between zero and one, so $h_\delta$ is continuous.
At these scores the initial rows are $(f_\delta,1-f_\delta)$. Since $Ef_\delta=d$,
these rows satisfy every marginal and every update leaves them unchanged.
Thus $P_K\circ h_\delta=f_\delta\to f$ uniformly.

Both components of $v_\eta$ are positive because $Ex^\circ=d$ and each
row of $E$ is nonzero. Starting from positive exponentiated scores, all
active denominators stay positive, so $P_K$ is continuous. It is
uniformly continuous on a compact neighborhood of $h(S)$ for
each $h\in C(S;\mathbb R^m)$. Thus $h\mapsto P_K\circ h$ is continuous
in the supremum norm and Corollary~\ref{cor:full_domain_reference} applies.
\end{proof}

\bibliography{Ref_Papers.bib}

\end{document}